\pdfoutput=1
\documentclass[10pt,twocolumn,letterpaper]{article}
\usepackage[pagenumbers]{cvpr}\newcommand{\bibstylename}{ieeenat_fullname}

\usepackage{amsmath,amssymb,graphicx,booktabs,multirow,array,xspace,pifont,colortbl}
\usepackage{capt-of}
\usepackage{algorithm}\usepackage{algpseudocode}  %
\algrenewcommand\algorithmicrequire{\textbf{Input:}}\algrenewcommand\alglinenumber[1]{\scriptsize #1}
\usepackage{tikz}
\usetikzlibrary{arrows.meta,positioning,calc,fit,backgrounds}
\definecolor{cvprblue}{rgb}{0.21,0.49,0.74}   %
\usepackage[pagebackref,breaklinks,colorlinks,allcolors=cvprblue]{hyperref}
\usepackage[capitalize]{cleveref}
\usepackage{placeins}\usepackage{float}   %
\crefname{section}{Sec.}{Secs.}\Crefname{section}{Section}{Sections}
\crefname{table}{Tab.}{Tabs.}\Crefname{table}{Table}{Tables}
\crefname{equation}{Eq.}{Eqs.}\Crefname{equation}{Equation}{Equations}
\crefname{algorithm}{Alg.}{Algs.}\Crefname{algorithm}{Algorithm}{Algorithms}

\newcommand{\papertitle}{\method: Iterative Refinement Guided by Line-Typed Context for Anime Paint-Bucket Colorization}  %
\newcommand{\mname}[1]{\textbf{\textsc{#1}}}  %
\newcommand{\method}{\mname{Iroha}\xspace}  %
\newcommand{\oursR}{\method}                                        %
\newcommand{\oursD}{\mname{Iroha-Aoba}\xspace}   %
\newcommand{\oursF}{\mname{Iroha-Momiji}\xspace}  %
\newcommand{\oursDh}{\mname{Aoba}\xspace}\newcommand{\oursFh}{\mname{Momiji}\xspace}       %
\newcommand{\Kone}{\textsc{K-1}\xspace}\newcommand{\Ktwo}{\textsc{K-2}\xspace}
\newcommand{\Kall}{\textsc{K-all}\xspace}\newcommand{\Adj}{\textsc{Adj}\xspace}
\newcommand{\Real}{PBC-Real\xspace}\newcommand{\Char}{PBC-3D\xspace}\newcommand{\Prod}{Production\xspace}

\definecolor{tbdcolor}{rgb}{0.78,0.12,0.12}
\newcommand{\setnum}[2]{\expandafter\gdef\csname num@#1\endcsname{#2}}
\newcommand{\num}[2][xx.x]{\ifcsname num@#2\endcsname\csname num@#2\endcsname\else\textcolor{tbdcolor}{#1}\fi}

\newif\ifshowrev\showrevfalse   %
\DeclareRobustCommand{\rev}[1]{#1}
\newcommand{\best}[1]{\rev{\textbf{#1}}}   %
\newcommand{\plusref}{\rev{+ref.}}   %
\newcommand{\creditPOT}{\textcopyright IIS-P\,/\,``Ponnomichi'' Production Committee}
\newcommand{\creditIST}{\textcopyright Junpei Inuzuka, IMAGICA INFOS/Restaurant to Another World 2 Project}
\newif\ifarxiv\arxivtrue
\newcommand{\creditPBCreal}[1]{\ The frames come from the PaintBucket-Real clip \emph{#1}~\cite{dai2024learning,dai2024paint}, a CLIP STUDIO PAINT sample animation made by Creators in Pack Inc.\ and distributed by CELSYS, Inc. \textcopyright\,Creators in Pack Inc.}
\newcommand{\creditPBCrealshort}[1]{\ Frames from the PaintBucket-Real clip \emph{#1}~\cite{dai2024learning,dai2024paint}. \textcopyright\,Creators in Pack Inc.}
\newif\ifshowcredit\showcredittrue
\newcommand{\credited}[2]{\creditedline{#1}{#2}}
\newcommand{\creditedline}[2]{\leavevmode\begingroup\sbox0{#2}\vbox{\hsize=\wd0\noindent\box0\par\nointerlineskip
  \vbox to 0pt{\vskip 1.2pt\hbox to\hsize{\hfill{\fontsize{5.5}{6}\selectfont\color{black}#1}}\vss}}\endgroup}
\newif\ifprovisional\provisionalfalse

\newcommand{\bff}{\mathbf{f}}\newcommand{\bh}{\mathbf{h}}\newcommand{\bg}{\mathbf{g}}
\newcommand{\bz}{\mathbf{z}}\newcommand{\bx}{\mathbf{x}}\newcommand{\bv}{\mathbf{v}}
\newcommand{\cC}{\mathcal{C}}\newcommand{\cL}{\mathcal{L}}\newcommand{\cN}{\mathcal{N}}
\newcommand{\VR}{V_{\!R}}\newcommand{\VT}{V_{\!T}}
\DeclareMathOperator*{\argmax}{arg\,max}
\DeclareMathOperator{\softmax}{softmax}

\definecolor{leafG}{HTML}{6CCB3F}\definecolor{leafR}{HTML}{F0532B}
\DeclareRobustCommand{\aobaicon}{\kern0.1em\tikz[baseline=-0.36em,x=0.78em,y=0.78em]{\begin{scope}[rotate=-35]
  \fill[leafG] (0,-0.5) .. controls (0.40,-0.22) and (0.34,0.24) .. (0,0.5) .. controls (-0.34,0.24) and (-0.40,-0.22) .. (0,-0.5) -- cycle;
  \draw[white,line width=0.3pt,line cap=round] (0,-0.5) -- (0,0.28);
  \draw[leafG,line width=0.45pt,line cap=round] (0,-0.5) -- (0,-0.66);\end{scope}}}
\DeclareRobustCommand{\momijiicon}{\kern0.1em\tikz[baseline=-0.25em,x=0.56em,y=0.56em]{%
  \draw[leafR,line width=0.45pt,line cap=round] (0,-0.2) -- (0.05,-0.66);
  \fill[leafR] (0.056,-0.263) -- (0.290,-0.430) -- (0.344,-0.396) -- (0.384,-0.441) -- (0.538,-0.397) -- (0.454,-0.274) -- (0.395,-0.274) -- (0.380,-0.222) -- (0.358,-0.139) -- (0.548,0.012) -- (0.552,0.094) -- (0.639,0.115) -- (0.721,0.325) -- (0.499,0.317) -- (0.449,0.242) -- (0.372,0.266) -- (0.166,0.139) -- (0.172,0.457) -- (0.100,0.513) -- (0.138,0.608) -- (0.000,0.820) -- (-0.138,0.608) -- (-0.100,0.513) -- (-0.172,0.457) -- (-0.166,0.139) -- (-0.372,0.266) -- (-0.449,0.242) -- (-0.499,0.317) -- (-0.721,0.325) -- (-0.639,0.115) -- (-0.552,0.094) -- (-0.548,0.012) -- (-0.358,-0.139) -- (-0.380,-0.222) -- (-0.395,-0.274) -- (-0.454,-0.274) -- (-0.538,-0.397) -- (-0.384,-0.441) -- (-0.344,-0.396) -- (-0.290,-0.430) -- (-0.056,-0.263) -- cycle;}}

\setnum{abl.char.dacon.direct}{86.14}
\setnum{abl.char.dacon.full}{88.93}
\setnum{abl.char.dacon.merged}{88.50}
\setnum{abl.char.dacon.scan}{87.26}
\setnum{abl.char.dacon.star}{88.26}
\setnum{abl.char.dacon.temp}{86.88}
\setnum{abl.char.views.direct}{85.66}
\setnum{abl.char.views.full}{89.15}
\setnum{abl.char.views.merged}{88.79}
\setnum{abl.char.views.scan}{87.28}
\setnum{abl.char.views.star}{88.63}
\setnum{abl.char.views.temp}{86.42}
\setnum{abl.contact.max}{0.82}
\setnum{abl.contact.min}{0.36}
\setnum{abl.prod.dacon.direct}{86.87}
\setnum{abl.prod.dacon.full}{93.05}
\setnum{abl.prod.dacon.merged}{90.88}
\setnum{abl.prod.dacon.star}{92.33}
\setnum{abl.prod.dacon.temp}{87.96}
\setnum{abl.prod.views.direct}{90.45}
\setnum{abl.prod.views.full}{94.66}
\setnum{abl.prod.views.merged}{93.20}
\setnum{abl.prod.views.star}{94.39}
\setnum{abl.prod.views.temp}{91.13}
\setnum{abl.real.dacon.direct}{89.21}
\setnum{abl.real.dacon.full}{91.49}
\setnum{abl.real.dacon.merged}{90.67}
\setnum{abl.real.dacon.scan}{90.59}
\setnum{abl.real.dacon.star}{91.25}
\setnum{abl.real.dacon.temp}{89.75}
\setnum{abl.real.views.direct}{90.02}
\setnum{abl.real.views.full}{92.07}
\setnum{abl.real.views.merged}{91.33}
\setnum{abl.real.views.scan}{91.26}
\setnum{abl.real.views.star}{91.94}
\setnum{abl.real.views.temp}{90.35}
\setnum{abl.round.flat}{2}
\setnum{abl.round.tol}{0.1}
\setnum{abl.round1.share.max}{89}
\setnum{abl.round1.share.min}{88}
\setnum{abl.typed.tab.max}{2.17}
\setnum{abl.typed.u.max}{9.11}
\setnum{abs.prod.kall.best}{95.1}
\setnum{anat.hand.cline.max}{40}
\setnum{anat.hand.cline.min}{19}
\setnum{anat.neigh.max}{70}
\setnum{anat.neigh.min}{55}
\setnum{bb.ma.dacon.phrase}{all twelve}
\setnum{bb.ma.dir.prod.phrase}{all four}
\setnum{bb.ma.prior.phrase}{all twelve}
\setnum{bb.v2.dacon.dir.max}{3.7}
\setnum{bb.v2.dacon.dir.min}{0.4}
\setnum{bb.v2.dacon.dir.phrase}{all twelve}
\setnum{bb.v2.dacon.upd.max}{1.9}
\setnum{bb.v2.dacon.upd.min}{0.2}
\setnum{bb.mb.adj.max}{5.1}
\setnum{bb.mb.adj.min}{1.2}
\setnum{bb.mb.best.phrase}{all twelve}
\setnum{bb.mb.dir.dacon.max}{4.5}
\setnum{bb.mb.dir.dacon.min}{1.2}
\setnum{bb.mb.dir.dacon.phrase}{all twelve}
\setnum{bb.mb.k1all.max}{6.5}
\setnum{bb.mb.k1all.min}{4.9}
\setnum{bb.mb.k2all.max}{1.3}
\setnum{bb.mb.k2all.min}{0.4}
\setnum{bb.mb.ma.max}{2.0}
\setnum{bm.char.kall.basicpbc.B}{79.46}
\setnum{bm.char.kall.basicpbc.U}{82.01}
\setnum{bm.char.kall.clip.B}{63.35}
\setnum{bm.char.kall.clip.P}{64.28}
\setnum{bm.char.kall.clip.U}{76.17}
\setnum{bm.char.kall.convnext.B}{60.87}
\setnum{bm.char.kall.convnext.P}{60.72}
\setnum{bm.char.kall.convnext.U}{74.68}
\setnum{bm.char.kall.dacon10.B}{85.66}
\setnum{bm.char.kall.dacon10.U}{88.71}
\setnum{bm.char.kall.dacon11.B}{86.53}
\setnum{bm.char.kall.dacon11.P}{86.93}
\setnum{bm.char.kall.dacon11.U}{89.18}
\setnum{bm.char.kall.dinov2.B}{74.73}
\setnum{bm.char.kall.dinov2.P}{75.06}
\setnum{bm.char.kall.dinov2.U}{83.52}
\setnum{bm.char.kall.none.D}{85.60}
\setnum{bm.char.kall.none.F}{89.07}
\setnum{bm.char.kall.none.T}{88.74}
\setnum{bm.char.kall.none.TF3}{90.84}
\setnum{bm.char.kall.sam21.B}{75.67}
\setnum{bm.char.kall.sam21.P}{77.24}
\setnum{bm.char.kall.sam21.U}{84.34}
\setnum{bm.char.kall.siglip2.B}{66.38}
\setnum{bm.char.kall.siglip2.P}{67.33}
\setnum{bm.char.kall.siglip2.U}{78.45}
\setnum{bm.real.kall.basicpbc.B}{85.85}
\setnum{bm.real.kall.basicpbc.U}{88.70}
\setnum{bm.real.kall.clip.B}{73.07}
\setnum{bm.real.kall.clip.P}{70.17}
\setnum{bm.real.kall.clip.U}{86.79}
\setnum{bm.real.kall.convnext.B}{73.66}
\setnum{bm.real.kall.convnext.P}{61.12}
\setnum{bm.real.kall.convnext.U}{85.11}
\setnum{bm.real.kall.dacon10.B}{89.13}
\setnum{bm.real.kall.dacon10.U}{91.80}
\setnum{bm.real.kall.dacon11.B}{89.72}
\setnum{bm.real.kall.dacon11.P}{89.55}
\setnum{bm.real.kall.dacon11.U}{91.91}
\setnum{bm.real.kall.dinov2.B}{82.04}
\setnum{bm.real.kall.dinov2.P}{78.37}
\setnum{bm.real.kall.dinov2.U}{89.38}
\setnum{bm.real.kall.none.D}{90.39}
\setnum{bm.real.kall.none.F}{92.35}
\setnum{bm.real.kall.none.T}{91.37}
\setnum{bm.real.kall.none.TF3}{92.78}
\setnum{bm.real.kall.sam21.B}{86.09}
\setnum{bm.real.kall.sam21.P}{85.48}
\setnum{bm.real.kall.sam21.U}{90.74}
\setnum{bm.real.kall.siglip2.B}{73.02}
\setnum{bm.real.kall.siglip2.P}{70.06}
\setnum{bm.real.kall.siglip2.U}{86.17}
\setnum{char.adj.basicpbc.B}{87.60}
\setnum{char.adj.basicpbc.U}{88.97}
\setnum{char.adj.clip.B}{64.57}
\setnum{char.adj.clip.P}{66.61}
\setnum{char.adj.clip.U}{78.20}
\setnum{char.adj.convnext.B}{64.82}
\setnum{char.adj.convnext.P}{61.90}
\setnum{char.adj.convnext.U}{77.90}
\setnum{char.adj.dacon10.B}{88.48}
\setnum{char.adj.dacon10.U}{90.34}
\setnum{char.adj.dacon11.B}{89.21}
\setnum{char.adj.dacon11.P}{89.56}
\setnum{char.adj.dacon11.U}{90.85}
\setnum{char.adj.dinov2.B}{75.82}
\setnum{char.adj.dinov2.P}{75.16}
\setnum{char.adj.dinov2.U}{84.16}
\setnum{char.adj.mean.B}{73.87}
\setnum{char.adj.mean.P}{73.92}
\setnum{char.adj.mean.U}{83.06}
\setnum{char.adj.none.D}{88.64}
\setnum{char.adj.none.F}{90.88}
\setnum{char.adj.none.T}{90.65}
\setnum{char.adj.none.TF3}{91.99}
\setnum{char.adj.none.v2T}{90.00}
\setnum{char.adj.none.v2TF3}{91.59}
\setnum{char.adj.sam21.B}{82.09}
\setnum{char.adj.sam21.P}{82.17}
\setnum{char.adj.sam21.U}{87.93}
\setnum{char.adj.siglip2.B}{66.71}
\setnum{char.adj.siglip2.P}{68.13}
\setnum{char.adj.siglip2.U}{79.33}
\setnum{char.adj.wins}{8}
\setnum{char.k1.basicpbc.B}{78.47}
\setnum{char.k1.basicpbc.U}{80.12}
\setnum{char.k1.clip.B}{57.30}
\setnum{char.k1.clip.P}{61.55}
\setnum{char.k1.clip.U}{70.63}
\setnum{char.k1.convnext.B}{56.02}
\setnum{char.k1.convnext.P}{56.07}
\setnum{char.k1.convnext.U}{69.35}
\setnum{char.k1.dacon10.B}{81.04}
\setnum{char.k1.dacon10.U}{83.62}
\setnum{char.k1.dacon11.B}{82.01}
\setnum{char.k1.dacon11.P}{83.12}
\setnum{char.k1.dacon11.U}{84.20}
\setnum{char.k1.dinov2.B}{68.72}
\setnum{char.k1.dinov2.P}{70.03}
\setnum{char.k1.dinov2.U}{77.82}
\setnum{char.k1.mean.B}{65.88}
\setnum{char.k1.mean.P}{67.96}
\setnum{char.k1.mean.U}{75.62}
\setnum{char.k1.none.D}{79.97}
\setnum{char.k1.none.F}{83.75}
\setnum{char.k1.none.T}{83.78}
\setnum{char.k1.none.TF3}{85.79}
\setnum{char.k1.none.v2T}{82.44}
\setnum{char.k1.none.v2TF3}{84.97}
\setnum{char.k1.sam21.B}{70.93}
\setnum{char.k1.sam21.P}{73.40}
\setnum{char.k1.sam21.U}{78.94}
\setnum{char.k1.siglip2.B}{60.30}
\setnum{char.k1.siglip2.P}{63.56}
\setnum{char.k1.siglip2.U}{72.80}
\setnum{char.k1.wins}{8}
\setnum{char.k2.basicpbc.B}{81.65}
\setnum{char.k2.basicpbc.U}{83.59}
\setnum{char.k2.clip.B}{59.68}
\setnum{char.k2.clip.P}{63.07}
\setnum{char.k2.clip.U}{73.75}
\setnum{char.k2.convnext.B}{58.17}
\setnum{char.k2.convnext.P}{57.83}
\setnum{char.k2.convnext.U}{72.45}
\setnum{char.k2.dacon10.B}{84.20}
\setnum{char.k2.dacon10.U}{87.28}
\setnum{char.k2.dacon11.B}{85.22}
\setnum{char.k2.dacon11.P}{86.17}
\setnum{char.k2.dacon11.U}{87.81}
\setnum{char.k2.dinov2.B}{71.20}
\setnum{char.k2.dinov2.P}{72.10}
\setnum{char.k2.dinov2.U}{81.06}
\setnum{char.k2.mean.B}{68.47}
\setnum{char.k2.mean.P}{70.15}
\setnum{char.k2.mean.U}{78.95}
\setnum{char.k2.none.D}{84.04}
\setnum{char.k2.none.F}{87.64}
\setnum{char.k2.none.T}{87.23}
\setnum{char.k2.none.TF3}{89.38}
\setnum{char.k2.none.v2T}{85.95}
\setnum{char.k2.none.v2TF3}{88.68}
\setnum{char.k2.sam21.B}{74.15}
\setnum{char.k2.sam21.P}{76.67}
\setnum{char.k2.sam21.U}{82.89}
\setnum{char.k2.siglip2.B}{62.38}
\setnum{char.k2.siglip2.P}{65.05}
\setnum{char.k2.siglip2.U}{75.74}
\setnum{char.k2.wins}{8}
\setnum{char.kall.basicpbc.B}{78.57}
\setnum{char.kall.basicpbc.U}{81.25}
\setnum{char.kall.clip.B}{60.69}
\setnum{char.kall.clip.P}{62.33}
\setnum{char.kall.clip.U}{74.65}
\setnum{char.kall.convnext.B}{58.85}
\setnum{char.kall.convnext.P}{57.95}
\setnum{char.kall.convnext.U}{73.33}
\setnum{char.kall.dacon10.B}{85.18}
\setnum{char.kall.dacon10.U}{88.41}
\setnum{char.kall.dacon11.B}{86.14}
\setnum{char.kall.dacon11.P}{86.40}
\setnum{char.kall.dacon11.U}{88.93}
\setnum{char.kall.dinov2.B}{72.16}
\setnum{char.kall.dinov2.P}{72.32}
\setnum{char.kall.dinov2.U}{82.11}
\setnum{char.kall.mean.B}{69.35}
\setnum{char.kall.mean.P}{69.98}
\setnum{char.kall.mean.U}{79.95}
\setnum{char.kall.none.D}{85.66}
\setnum{char.kall.none.F}{89.15}
\setnum{char.kall.none.T}{88.46}
\setnum{char.kall.none.TF3}{90.67}
\setnum{char.kall.none.v2T}{87.25}
\setnum{char.kall.none.v2TF3}{89.99}
\setnum{char.kall.sam21.B}{74.94}
\setnum{char.kall.sam21.P}{76.25}
\setnum{char.kall.sam21.U}{84.01}
\setnum{char.kall.siglip2.B}{63.33}
\setnum{char.kall.siglip2.P}{64.61}
\setnum{char.kall.siglip2.U}{76.69}
\setnum{char.kall.wins}{8}
\setnum{dist.peca.far.max}{4.44}
\setnum{dist.peca.far.min}{3.29}
\setnum{fix.runs}{24}
\setnum{fix.six.p.cline.phrase}{31--33}
\setnum{fix.six.u.cline.phrase}{76--78}
\setnum{fix.u.black.mean.phrase}{42--55}
\setnum{fix.u.cline.mean.approx}{72}
\setnum{fix.u.cline.mean.phrase}{71--72}
\setnum{fix.u.other.mean.phrase}{35--49}
\setnum{ft.char3.char}{1.52}
\setnum{ft.char3.prod}{0.40}
\setnum{ft.char3.real}{0.45}
\setnum{ft.studio.aoba.max}{0.68}
\setnum{ft.studio.aoba.min}{0.35}
\setnum{ft.studio.pa.max}{0.33}
\setnum{ft.studio.pa.min}{0.10}
\setnum{ft.view3.char}{0.31}
\setnum{ft.view3.real}{0.12}
\setnum{kf.dacon.k2all.phrase}{all three}
\setnum{kf.err.b.max}{26}
\setnum{kf.err.b.min}{12}
\setnum{kf.err.u.max}{36}
\setnum{kf.err.u.min}{19}
\setnum{kf.k1all.u.max}{6.4}
\setnum{kf.k1all.u.min}{4.0}
\setnum{lim3.small}{37}
\setnum{lim3.uncovered}{3}
\setnum{m31.fpc.max}{20}
\setnum{m31.fpc.min}{10}
\setnum{m31.kpc.max}{5}
\setnum{m31.kpc.min}{3}
\setnum{met.char.basicpbc.B.bg}{98.52}
\setnum{met.char.basicpbc.B.fg}{94.81}
\setnum{met.char.basicpbc.B.pix}{98.05}
\setnum{met.char.basicpbc.B.thr}{83.37}
\setnum{met.char.basicpbc.U.bg}{98.69}
\setnum{met.char.basicpbc.U.fg}{95.69}
\setnum{met.char.basicpbc.U.pix}{98.32}
\setnum{met.char.basicpbc.U.thr}{85.66}
\setnum{met.char.clip.B.bg}{97.95}
\setnum{met.char.clip.B.fg}{91.85}
\setnum{met.char.clip.B.pix}{96.93}
\setnum{met.char.clip.B.thr}{67.31}
\setnum{met.char.clip.P.bg}{97.30}
\setnum{met.char.clip.P.fg}{89.76}
\setnum{met.char.clip.P.pix}{95.87}
\setnum{met.char.clip.P.thr}{67.19}
\setnum{met.char.clip.U.bg}{98.45}
\setnum{met.char.clip.U.fg}{95.36}
\setnum{met.char.clip.U.pix}{98.07}
\setnum{met.char.clip.U.thr}{80.20}
\setnum{met.char.convnext.B.bg}{97.37}
\setnum{met.char.convnext.B.fg}{86.12}
\setnum{met.char.convnext.B.pix}{95.09}
\setnum{met.char.convnext.B.thr}{63.44}
\setnum{met.char.convnext.P.bg}{97.10}
\setnum{met.char.convnext.P.fg}{82.67}
\setnum{met.char.convnext.P.pix}{93.90}
\setnum{met.char.convnext.P.thr}{61.28}
\setnum{met.char.convnext.U.bg}{97.76}
\setnum{met.char.convnext.U.fg}{93.72}
\setnum{met.char.convnext.U.pix}{97.21}
\setnum{met.char.convnext.U.thr}{78.18}
\setnum{met.char.dacon10.B.bg}{99.21}
\setnum{met.char.dacon10.B.fg}{98.03}
\setnum{met.char.dacon10.B.pix}{99.14}
\setnum{met.char.dacon10.B.thr}{88.99}
\setnum{met.char.dacon10.U.bg}{99.21}
\setnum{met.char.dacon10.U.fg}{98.75}
\setnum{met.char.dacon10.U.pix}{99.37}
\setnum{met.char.dacon10.U.thr}{91.77}
\setnum{met.char.dacon11.B.bg}{99.22}
\setnum{met.char.dacon11.B.fg}{98.28}
\setnum{met.char.dacon11.B.pix}{99.21}
\setnum{met.char.dacon11.B.thr}{89.91}
\setnum{met.char.dacon11.P.bg}{99.10}
\setnum{met.char.dacon11.P.fg}{98.32}
\setnum{met.char.dacon11.P.pix}{99.16}
\setnum{met.char.dacon11.P.thr}{90.11}
\setnum{met.char.dacon11.U.bg}{99.21}
\setnum{met.char.dacon11.U.fg}{98.90}
\setnum{met.char.dacon11.U.pix}{99.40}
\setnum{met.char.dacon11.U.thr}{92.21}
\setnum{met.char.dinov2.B.bg}{98.79}
\setnum{met.char.dinov2.B.fg}{96.87}
\setnum{met.char.dinov2.B.pix}{98.63}
\setnum{met.char.dinov2.B.thr}{78.65}
\setnum{met.char.dinov2.P.bg}{98.84}
\setnum{met.char.dinov2.P.fg}{96.06}
\setnum{met.char.dinov2.P.pix}{98.46}
\setnum{met.char.dinov2.P.thr}{77.94}
\setnum{met.char.dinov2.U.bg}{98.99}
\setnum{met.char.dinov2.U.fg}{98.27}
\setnum{met.char.dinov2.U.pix}{99.10}
\setnum{met.char.dinov2.U.thr}{87.28}
\setnum{met.char.none.D.bg}{98.98}
\setnum{met.char.none.D.fg}{98.34}
\setnum{met.char.none.D.pix}{99.11}
\setnum{met.char.none.D.thr}{89.98}
\setnum{met.char.none.F.bg}{99.07}
\setnum{met.char.none.F.fg}{98.92}
\setnum{met.char.none.F.pix}{99.33}
\setnum{met.char.none.F.thr}{92.37}
\setnum{met.char.none.T.bg}{99.21}
\setnum{met.char.none.T.fg}{98.84}
\setnum{met.char.none.T.pix}{99.37}
\setnum{met.char.none.T.thr}{92.24}
\setnum{met.char.none.TF3.bg}{99.30}
\setnum{met.char.none.TF3.fg}{99.23}
\setnum{met.char.none.TF3.pix}{99.54}
\setnum{met.char.none.TF3.thr}{93.85}
\setnum{met.char.sam21.B.bg}{98.29}
\setnum{met.char.sam21.B.fg}{94.01}
\setnum{met.char.sam21.B.pix}{97.51}
\setnum{met.char.sam21.B.thr}{79.82}
\setnum{met.char.sam21.P.bg}{98.16}
\setnum{met.char.sam21.P.fg}{93.48}
\setnum{met.char.sam21.P.pix}{97.22}
\setnum{met.char.sam21.P.thr}{80.81}
\setnum{met.char.sam21.U.bg}{98.74}
\setnum{met.char.sam21.U.fg}{97.05}
\setnum{met.char.sam21.U.pix}{98.58}
\setnum{met.char.sam21.U.thr}{87.98}
\setnum{met.char.siglip2.B.bg}{98.07}
\setnum{met.char.siglip2.B.fg}{93.82}
\setnum{met.char.siglip2.B.pix}{97.45}
\setnum{met.char.siglip2.B.thr}{70.03}
\setnum{met.char.siglip2.P.bg}{97.42}
\setnum{met.char.siglip2.P.fg}{93.29}
\setnum{met.char.siglip2.P.pix}{96.76}
\setnum{met.char.siglip2.P.thr}{69.97}
\setnum{met.char.siglip2.U.bg}{98.48}
\setnum{met.char.siglip2.U.fg}{96.61}
\setnum{met.char.siglip2.U.pix}{98.40}
\setnum{met.char.siglip2.U.thr}{82.36}
\setnum{met.real.basicpbc.B.bg}{98.97}
\setnum{met.real.basicpbc.B.fg}{95.36}
\setnum{met.real.basicpbc.B.pix}{98.22}
\setnum{met.real.basicpbc.B.thr}{88.86}
\setnum{met.real.basicpbc.U.bg}{99.35}
\setnum{met.real.basicpbc.U.fg}{96.43}
\setnum{met.real.basicpbc.U.pix}{98.56}
\setnum{met.real.basicpbc.U.thr}{91.70}
\setnum{met.real.clip.B.bg}{98.53}
\setnum{met.real.clip.B.fg}{92.40}
\setnum{met.real.clip.B.pix}{97.14}
\setnum{met.real.clip.B.thr}{75.89}
\setnum{met.real.clip.P.bg}{98.23}
\setnum{met.real.clip.P.fg}{90.95}
\setnum{met.real.clip.P.pix}{96.36}
\setnum{met.real.clip.P.thr}{72.44}
\setnum{met.real.clip.U.bg}{98.87}
\setnum{met.real.clip.U.fg}{97.42}
\setnum{met.real.clip.U.pix}{98.49}
\setnum{met.real.clip.U.thr}{90.09}
\setnum{met.real.convnext.B.bg}{98.55}
\setnum{met.real.convnext.B.fg}{88.57}
\setnum{met.real.convnext.B.pix}{96.12}
\setnum{met.real.convnext.B.thr}{76.14}
\setnum{met.real.convnext.P.bg}{99.27}
\setnum{met.real.convnext.P.fg}{72.18}
\setnum{met.real.convnext.P.pix}{92.43}
\setnum{met.real.convnext.P.thr}{62.05}
\setnum{met.real.convnext.U.bg}{98.79}
\setnum{met.real.convnext.U.fg}{96.01}
\setnum{met.real.convnext.U.pix}{98.04}
\setnum{met.real.convnext.U.thr}{88.23}
\setnum{met.real.dacon10.B.bg}{99.91}
\setnum{met.real.dacon10.B.fg}{97.79}
\setnum{met.real.dacon10.B.pix}{99.31}
\setnum{met.real.dacon10.B.thr}{91.81}
\setnum{met.real.dacon10.U.bg}{99.92}
\setnum{met.real.dacon10.U.fg}{98.88}
\setnum{met.real.dacon10.U.pix}{99.66}
\setnum{met.real.dacon10.U.thr}{94.53}
\setnum{met.real.dacon11.B.bg}{98.93}
\setnum{met.real.dacon11.B.fg}{98.24}
\setnum{met.real.dacon11.B.pix}{98.74}
\setnum{met.real.dacon11.B.thr}{92.45}
\setnum{met.real.dacon11.P.bg}{99.88}
\setnum{met.real.dacon11.P.fg}{98.31}
\setnum{met.real.dacon11.P.pix}{99.49}
\setnum{met.real.dacon11.P.thr}{92.41}
\setnum{met.real.dacon11.U.bg}{98.87}
\setnum{met.real.dacon11.U.fg}{99.00}
\setnum{met.real.dacon11.U.pix}{98.84}
\setnum{met.real.dacon11.U.thr}{94.70}
\setnum{met.real.dinov2.B.bg}{99.87}
\setnum{met.real.dinov2.B.fg}{96.62}
\setnum{met.real.dinov2.B.pix}{98.99}
\setnum{met.real.dinov2.B.thr}{84.90}
\setnum{met.real.dinov2.P.bg}{98.87}
\setnum{met.real.dinov2.P.fg}{94.08}
\setnum{met.real.dinov2.P.pix}{97.47}
\setnum{met.real.dinov2.P.thr}{80.43}
\setnum{met.real.dinov2.U.bg}{98.91}
\setnum{met.real.dinov2.U.fg}{98.42}
\setnum{met.real.dinov2.U.pix}{98.75}
\setnum{met.real.dinov2.U.thr}{92.42}
\setnum{met.real.none.D.bg}{99.81}
\setnum{met.real.none.D.fg}{97.99}
\setnum{met.real.none.D.pix}{99.34}
\setnum{met.real.none.D.thr}{93.12}
\setnum{met.real.none.F.bg}{99.84}
\setnum{met.real.none.F.fg}{98.78}
\setnum{met.real.none.F.pix}{99.63}
\setnum{met.real.none.F.thr}{94.98}
\setnum{met.real.none.T.bg}{99.91}
\setnum{met.real.none.T.fg}{98.33}
\setnum{met.real.none.T.pix}{99.45}
\setnum{met.real.none.T.thr}{93.97}
\setnum{met.real.none.TF3.bg}{99.92}
\setnum{met.real.none.TF3.fg}{98.99}
\setnum{met.real.none.TF3.pix}{99.73}
\setnum{met.real.none.TF3.thr}{95.32}
\setnum{met.real.sam21.B.bg}{98.86}
\setnum{met.real.sam21.B.fg}{96.44}
\setnum{met.real.sam21.B.pix}{98.27}
\setnum{met.real.sam21.B.thr}{88.93}
\setnum{met.real.sam21.P.bg}{99.84}
\setnum{met.real.sam21.P.fg}{95.59}
\setnum{met.real.sam21.P.pix}{98.25}
\setnum{met.real.sam21.P.thr}{88.12}
\setnum{met.real.sam21.U.bg}{98.92}
\setnum{met.real.sam21.U.fg}{98.53}
\setnum{met.real.sam21.U.pix}{98.81}
\setnum{met.real.sam21.U.thr}{93.84}
\setnum{met.real.siglip2.B.bg}{98.70}
\setnum{met.real.siglip2.B.fg}{93.27}
\setnum{met.real.siglip2.B.pix}{97.33}
\setnum{met.real.siglip2.B.thr}{75.85}
\setnum{met.real.siglip2.P.bg}{98.44}
\setnum{met.real.siglip2.P.fg}{91.23}
\setnum{met.real.siglip2.P.pix}{96.46}
\setnum{met.real.siglip2.P.thr}{71.95}
\setnum{met.real.siglip2.U.bg}{98.80}
\setnum{met.real.siglip2.U.fg}{97.38}
\setnum{met.real.siglip2.U.pix}{98.50}
\setnum{met.real.siglip2.U.thr}{89.50}
\setnum{p2.all.aoba.dir}{89.88}
\setnum{p2.all.aoba.upd}{93.74}
\setnum{p2.all.basicpbc.B}{81.90}
\setnum{p2.all.basicpbc.U}{87.50}
\setnum{p2.all.clip.B}{59.36}
\setnum{p2.all.clip.P}{56.96}
\setnum{p2.all.clip.U}{79.98}
\setnum{p2.all.convnext.B}{61.63}
\setnum{p2.all.convnext.P}{49.67}
\setnum{p2.all.convnext.U}{78.18}
\setnum{p2.all.dacon10.B}{84.95}
\setnum{p2.all.dacon10.U}{90.96}
\setnum{p2.all.dacon11.B}{86.38}
\setnum{p2.all.dacon11.P}{85.16}
\setnum{p2.all.dacon11.U}{91.56}
\setnum{p2.all.dinov2.B}{70.88}
\setnum{p2.all.dinov2.P}{64.90}
\setnum{p2.all.dinov2.U}{84.84}
\setnum{p2.all.frames}{1{,}113}
\setnum{p2.all.regions}{194{,}548}
\setnum{p2.all.sam21.B}{78.39}
\setnum{p2.all.sam21.P}{75.50}
\setnum{p2.all.sam21.U}{88.81}
\setnum{p2.all.seqs}{130}
\setnum{p2.all.siglip2.B}{57.58}
\setnum{p2.all.siglip2.P}{55.81}
\setnum{p2.all.siglip2.U}{78.75}
\setnum{p2.all.v3char.dir}{90.71}
\setnum{p2.all.v3char.upd}{94.05}
\setnum{p2.gain.max}{21.17}
\setnum{p2.gain.min}{5.18}
\setnum{p2.peca.n}{six}
\setnum{p2.top.margin}{7.67}
\setnum{p2.wins}{eight}
\setnum{pair.cells}{six}
\setnum{pair.peca.absmax}{1.2}
\setnum{pair.rise.max}{10.3}
\setnum{pair.rise.min}{3.8}
\setnum{peca.paper.ff.real.dacon11.B}{65.82}
\setnum{peca.paper.ff.real.dacon11.P}{67.64}
\setnum{peca.paper.ff.real.sam21.B}{55.63}
\setnum{peca.paper.ff.real.sam21.P}{60.41}
\setnum{peca.repro.maxdiff}{0.35}
\setnum{peca.runner.ff.real.dinov2.B}{58.19}
\setnum{peca.runner.ff.real.dinov2.P}{59.05}
\setnum{peca.runner.ff.real.sam21.B}{57.54}
\setnum{peca.runner.ff.real.sam21.P}{62.17}
\setnum{pp.char.main.gain.dacon11}{2.79}
\setnum{pp.gain.max.r1}{24.6}
\setnum{pp.gain.median}{8.9}
\setnum{pp.gain.min.r1}{1.4}
\setnum{pp.peca.lead.median}{12.9}
\setnum{pp.peca.lead.phrase}{all 72}
\setnum{pp.prod.main.gain.dacon11}{6.18}
\setnum{pp.real.main.gain.dacon11}{2.28}
\setnum{pp.sam21.dacon.phrase}{all four}
\setnum{pp.wins.phrase}{all 96}
\setnum{prod.adj.basicpbc.B}{89.91}
\setnum{prod.adj.basicpbc.U}{92.62}
\setnum{prod.adj.clip.B}{58.81}
\setnum{prod.adj.clip.P}{55.34}
\setnum{prod.adj.clip.U}{81.50}
\setnum{prod.adj.convnext.B}{60.10}
\setnum{prod.adj.convnext.P}{46.26}
\setnum{prod.adj.convnext.U}{77.91}
\setnum{prod.adj.dacon10.B}{88.37}
\setnum{prod.adj.dacon10.U}{93.62}
\setnum{prod.adj.dacon11.B}{89.95}
\setnum{prod.adj.dacon11.P}{89.18}
\setnum{prod.adj.dacon11.U}{94.29}
\setnum{prod.adj.dinov2.B}{68.71}
\setnum{prod.adj.dinov2.P}{63.77}
\setnum{prod.adj.dinov2.U}{85.05}
\setnum{prod.adj.mean.B}{68.56}
\setnum{prod.adj.mean.P}{63.88}
\setnum{prod.adj.mean.U}{84.68}
\setnum{prod.adj.none.D}{92.72}
\setnum{prod.adj.none.F}{95.44}
\setnum{prod.adj.none.T}{93.25}
\setnum{prod.adj.none.TF3}{95.79}
\setnum{prod.adj.none.TF3mix}{95.89}
\setnum{prod.adj.none.Tmix}{93.51}
\setnum{prod.adj.none.v2T}{92.74}
\setnum{prod.adj.none.v2TF3}{95.57}
\setnum{prod.adj.sam21.B}{78.64}
\setnum{prod.adj.sam21.P}{75.54}
\setnum{prod.adj.sam21.U}{90.47}
\setnum{prod.adj.siglip2.B}{55.16}
\setnum{prod.adj.siglip2.P}{53.19}
\setnum{prod.adj.siglip2.U}{78.86}
\setnum{prod.adj.wins}{8}
\setnum{prod.k1.basicpbc.B}{79.90}
\setnum{prod.k1.basicpbc.U}{82.95}
\setnum{prod.k1.clip.B}{51.12}
\setnum{prod.k1.clip.P}{51.31}
\setnum{prod.k1.clip.U}{73.99}
\setnum{prod.k1.convnext.B}{51.06}
\setnum{prod.k1.convnext.P}{42.15}
\setnum{prod.k1.convnext.U}{70.10}
\setnum{prod.k1.dacon10.B}{79.54}
\setnum{prod.k1.dacon10.U}{87.19}
\setnum{prod.k1.dacon11.B}{81.31}
\setnum{prod.k1.dacon11.P}{82.32}
\setnum{prod.k1.dacon11.U}{87.75}
\setnum{prod.k1.dinov2.B}{60.41}
\setnum{prod.k1.dinov2.P}{59.32}
\setnum{prod.k1.dinov2.U}{78.52}
\setnum{prod.k1.mean.B}{60.06}
\setnum{prod.k1.mean.P}{58.77}
\setnum{prod.k1.mean.U}{77.56}
\setnum{prod.k1.none.D}{84.34}
\setnum{prod.k1.none.F}{89.40}
\setnum{prod.k1.none.T}{85.54}
\setnum{prod.k1.none.TF3}{90.08}
\setnum{prod.k1.none.TF3mix}{90.41}
\setnum{prod.k1.none.Tmix}{86.33}
\setnum{prod.k1.none.v2T}{84.65}
\setnum{prod.k1.none.v2TF3}{89.68}
\setnum{prod.k1.sam21.B}{68.24}
\setnum{prod.k1.sam21.P}{68.16}
\setnum{prod.k1.sam21.U}{83.04}
\setnum{prod.k1.siglip2.B}{48.22}
\setnum{prod.k1.siglip2.P}{49.38}
\setnum{prod.k1.siglip2.U}{71.98}
\setnum{prod.k1.wins}{8}
\setnum{prod.k2.basicpbc.B}{84.68}
\setnum{prod.k2.basicpbc.U}{88.61}
\setnum{prod.k2.clip.B}{54.79}
\setnum{prod.k2.clip.P}{52.72}
\setnum{prod.k2.clip.U}{78.50}
\setnum{prod.k2.convnext.B}{54.62}
\setnum{prod.k2.convnext.P}{44.04}
\setnum{prod.k2.convnext.U}{73.79}
\setnum{prod.k2.dacon10.B}{84.28}
\setnum{prod.k2.dacon10.U}{91.45}
\setnum{prod.k2.dacon11.B}{86.02}
\setnum{prod.k2.dacon11.P}{86.18}
\setnum{prod.k2.dacon11.U}{92.12}
\setnum{prod.k2.dinov2.B}{64.22}
\setnum{prod.k2.dinov2.P}{61.35}
\setnum{prod.k2.dinov2.U}{82.71}
\setnum{prod.k2.mean.B}{64.03}
\setnum{prod.k2.mean.P}{61.14}
\setnum{prod.k2.mean.U}{81.80}
\setnum{prod.k2.none.D}{89.38}
\setnum{prod.k2.none.F}{93.73}
\setnum{prod.k2.none.T}{90.23}
\setnum{prod.k2.none.TF3}{94.21}
\setnum{prod.k2.none.TF3mix}{94.37}
\setnum{prod.k2.none.Tmix}{90.85}
\setnum{prod.k2.none.v2T}{89.50}
\setnum{prod.k2.none.v2TF3}{93.91}
\setnum{prod.k2.sam21.B}{72.85}
\setnum{prod.k2.sam21.P}{71.67}
\setnum{prod.k2.sam21.U}{87.46}
\setnum{prod.k2.siglip2.B}{51.66}
\setnum{prod.k2.siglip2.P}{50.88}
\setnum{prod.k2.siglip2.U}{76.22}
\setnum{prod.k2.wins}{8}
\setnum{prod.kall.basicpbc.B}{81.95}
\setnum{prod.kall.basicpbc.U}{87.61}
\setnum{prod.kall.clip.B}{55.43}
\setnum{prod.kall.clip.P}{51.96}
\setnum{prod.kall.clip.U}{78.97}
\setnum{prod.kall.convnext.B}{54.84}
\setnum{prod.kall.convnext.P}{44.15}
\setnum{prod.kall.convnext.U}{74.04}
\setnum{prod.kall.dacon10.B}{85.01}
\setnum{prod.kall.dacon10.U}{92.33}
\setnum{prod.kall.dacon11.B}{86.87}
\setnum{prod.kall.dacon11.P}{85.47}
\setnum{prod.kall.dacon11.U}{93.05}
\setnum{prod.kall.dinov2.B}{64.78}
\setnum{prod.kall.dinov2.P}{60.99}
\setnum{prod.kall.dinov2.U}{83.27}
\setnum{prod.kall.mean.B}{64.56}
\setnum{prod.kall.mean.P}{60.55}
\setnum{prod.kall.mean.U}{82.32}
\setnum{prod.kall.none.D}{90.45}
\setnum{prod.kall.none.F}{94.66}
\setnum{prod.kall.none.T}{91.33}
\setnum{prod.kall.none.TF3}{95.06}
\setnum{prod.kall.none.TF3mix}{95.21}
\setnum{prod.kall.none.Tmix}{91.85}
\setnum{prod.kall.none.v2T}{90.55}
\setnum{prod.kall.none.v2TF3}{94.80}
\setnum{prod.kall.sam21.B}{73.34}
\setnum{prod.kall.sam21.P}{70.56}
\setnum{prod.kall.sam21.U}{88.09}
\setnum{prod.kall.siglip2.B}{52.12}
\setnum{prod.kall.siglip2.P}{50.16}
\setnum{prod.kall.siglip2.U}{76.49}
\setnum{prod.kall.wins}{8}
\setnum{real.adj.basicpbc.B}{89.33}
\setnum{real.adj.basicpbc.U}{91.07}
\setnum{real.adj.clip.B}{74.46}
\setnum{real.adj.clip.P}{70.19}
\setnum{real.adj.clip.U}{87.29}
\setnum{real.adj.convnext.B}{76.30}
\setnum{real.adj.convnext.P}{59.74}
\setnum{real.adj.convnext.U}{86.45}
\setnum{real.adj.dacon10.B}{90.85}
\setnum{real.adj.dacon10.U}{92.71}
\setnum{real.adj.dacon11.B}{91.31}
\setnum{real.adj.dacon11.P}{91.13}
\setnum{real.adj.dacon11.U}{92.86}
\setnum{real.adj.dinov2.B}{82.69}
\setnum{real.adj.dinov2.P}{77.33}
\setnum{real.adj.dinov2.U}{89.81}
\setnum{real.adj.mean.B}{80.87}
\setnum{real.adj.mean.P}{75.76}
\setnum{real.adj.mean.U}{89.21}
\setnum{real.adj.none.D}{91.76}
\setnum{real.adj.none.F}{93.22}
\setnum{real.adj.none.T}{92.49}
\setnum{real.adj.none.TF3}{93.71}
\setnum{real.adj.none.v2T}{92.14}
\setnum{real.adj.none.v2TF3}{93.70}
\setnum{real.adj.sam21.B}{87.58}
\setnum{real.adj.sam21.P}{87.14}
\setnum{real.adj.sam21.U}{91.97}
\setnum{real.adj.siglip2.B}{72.87}
\setnum{real.adj.siglip2.P}{69.02}
\setnum{real.adj.siglip2.U}{86.87}
\setnum{real.adj.wins}{8}
\setnum{real.ff.clip.B}{47.97}
\setnum{real.ff.clip.P}{51.86}
\setnum{real.ff.clip.U}{61.08}
\setnum{real.ff.convnext.B}{45.79}
\setnum{real.ff.convnext.P}{44.91}
\setnum{real.ff.convnext.U}{57.22}
\setnum{real.ff.dacon11.B}{65.78}
\setnum{real.ff.dacon11.P}{67.25}
\setnum{real.ff.dacon11.U}{70.99}
\setnum{real.ff.dinov2.B}{58.20}
\setnum{real.ff.dinov2.P}{59.04}
\setnum{real.ff.dinov2.U}{66.95}
\setnum{real.ff.sam21.B}{57.50}
\setnum{real.ff.sam21.P}{62.16}
\setnum{real.ff.sam21.U}{65.33}
\setnum{real.ff.siglip2.B}{48.85}
\setnum{real.ff.siglip2.P}{49.61}
\setnum{real.ff.siglip2.U}{61.78}
\setnum{real.k1.basicpbc.B}{79.88}
\setnum{real.k1.basicpbc.U}{81.76}
\setnum{real.k1.clip.B}{63.65}
\setnum{real.k1.clip.P}{62.65}
\setnum{real.k1.clip.U}{79.11}
\setnum{real.k1.convnext.B}{66.78}
\setnum{real.k1.convnext.P}{53.61}
\setnum{real.k1.convnext.U}{77.58}
\setnum{real.k1.dacon10.B}{81.81}
\setnum{real.k1.dacon10.U}{85.35}
\setnum{real.k1.dacon11.B}{82.60}
\setnum{real.k1.dacon11.P}{83.23}
\setnum{real.k1.dacon11.U}{85.64}
\setnum{real.k1.dinov2.B}{74.23}
\setnum{real.k1.dinov2.P}{70.69}
\setnum{real.k1.dinov2.U}{82.60}
\setnum{real.k1.mean.B}{71.38}
\setnum{real.k1.mean.P}{68.48}
\setnum{real.k1.mean.U}{81.11}
\setnum{real.k1.none.D}{82.43}
\setnum{real.k1.none.F}{85.02}
\setnum{real.k1.none.T}{83.89}
\setnum{real.k1.none.TF3}{86.00}
\setnum{real.k1.none.v2T}{83.69}
\setnum{real.k1.none.v2TF3}{85.83}
\setnum{real.k1.sam21.B}{78.32}
\setnum{real.k1.sam21.P}{78.76}
\setnum{real.k1.sam21.U}{83.67}
\setnum{real.k1.siglip2.B}{62.68}
\setnum{real.k1.siglip2.P}{61.93}
\setnum{real.k1.siglip2.U}{78.05}
\setnum{real.k1.wins}{8}
\setnum{real.k2.basicpbc.B}{86.44}
\setnum{real.k2.basicpbc.U}{88.26}
\setnum{real.k2.clip.B}{69.95}
\setnum{real.k2.clip.P}{67.01}
\setnum{real.k2.clip.U}{85.96}
\setnum{real.k2.convnext.B}{72.34}
\setnum{real.k2.convnext.P}{56.86}
\setnum{real.k2.convnext.U}{84.06}
\setnum{real.k2.dacon10.B}{88.18}
\setnum{real.k2.dacon10.U}{91.27}
\setnum{real.k2.dacon11.B}{88.90}
\setnum{real.k2.dacon11.P}{89.02}
\setnum{real.k2.dacon11.U}{91.41}
\setnum{real.k2.dinov2.B}{79.80}
\setnum{real.k2.dinov2.P}{75.83}
\setnum{real.k2.dinov2.U}{88.32}
\setnum{real.k2.mean.B}{77.53}
\setnum{real.k2.mean.P}{73.23}
\setnum{real.k2.mean.U}{87.37}
\setnum{real.k2.none.D}{89.63}
\setnum{real.k2.none.F}{91.64}
\setnum{real.k2.none.T}{90.46}
\setnum{real.k2.none.TF3}{92.16}
\setnum{real.k2.none.v2T}{90.05}
\setnum{real.k2.none.v2TF3}{92.15}
\setnum{real.k2.sam21.B}{84.49}
\setnum{real.k2.sam21.P}{84.30}
\setnum{real.k2.sam21.U}{89.94}
\setnum{real.k2.siglip2.B}{69.67}
\setnum{real.k2.siglip2.P}{66.33}
\setnum{real.k2.siglip2.U}{84.52}
\setnum{real.k2.wins}{8}
\setnum{real.kall.basicpbc.B}{85.26}
\setnum{real.kall.basicpbc.U}{88.06}
\setnum{real.kall.clip.B}{70.37}
\setnum{real.kall.clip.P}{67.58}
\setnum{real.kall.clip.U}{85.96}
\setnum{real.kall.convnext.B}{72.32}
\setnum{real.kall.convnext.P}{57.86}
\setnum{real.kall.convnext.U}{84.37}
\setnum{real.kall.dacon10.B}{88.39}
\setnum{real.kall.dacon10.U}{91.31}
\setnum{real.kall.dacon11.B}{89.21}
\setnum{real.kall.dacon11.P}{88.81}
\setnum{real.kall.dacon11.U}{91.49}
\setnum{real.kall.dinov2.B}{80.18}
\setnum{real.kall.dinov2.P}{75.89}
\setnum{real.kall.dinov2.U}{88.46}
\setnum{real.kall.mean.B}{77.83}
\setnum{real.kall.mean.P}{73.54}
\setnum{real.kall.mean.U}{87.61}
\setnum{real.kall.none.D}{90.02}
\setnum{real.kall.none.F}{92.07}
\setnum{real.kall.none.T}{90.91}
\setnum{real.kall.none.TF3}{92.52}
\setnum{real.kall.none.v2T}{90.46}
\setnum{real.kall.none.v2TF3}{92.34}
\setnum{real.kall.sam21.B}{84.87}
\setnum{real.kall.sam21.P}{84.26}
\setnum{real.kall.sam21.U}{90.26}
\setnum{real.kall.siglip2.B}{70.01}
\setnum{real.kall.siglip2.P}{66.85}
\setnum{real.kall.siglip2.U}{85.11}
\setnum{real.kall.wins}{8}
\setnum{sup.anat.chance.max}{23.5}
\setnum{sup.anat.chance.min}{16.8}
\setnum{sup.anat.chancec.max}{15.9}
\setnum{sup.anat.chancec.min}{10.5}
\setnum{sup.anat.char.basicpbc.chance}{23.4}
\setnum{sup.anat.char.basicpbc.cline}{9.0}
\setnum{sup.anat.char.basicpbc.touch}{62.5}
\setnum{sup.anat.char.clip.chance}{22.0}
\setnum{sup.anat.char.clip.cline}{13.4}
\setnum{sup.anat.char.clip.touch}{67.1}
\setnum{sup.anat.char.convnext.chance}{23.0}
\setnum{sup.anat.char.convnext.cline}{12.5}
\setnum{sup.anat.char.convnext.touch}{62.5}
\setnum{sup.anat.char.dacon10.chance}{22.7}
\setnum{sup.anat.char.dacon10.cline}{7.3}
\setnum{sup.anat.char.dacon10.touch}{61.9}
\setnum{sup.anat.char.dacon11.chance}{22.7}
\setnum{sup.anat.char.dacon11.cline}{7.5}
\setnum{sup.anat.char.dacon11.touch}{63.8}
\setnum{sup.anat.char.dinov2.chance}{22.0}
\setnum{sup.anat.char.dinov2.cline}{15.6}
\setnum{sup.anat.char.dinov2.touch}{68.9}
\setnum{sup.anat.char.sam21.chance}{21.8}
\setnum{sup.anat.char.sam21.cline}{12.5}
\setnum{sup.anat.char.sam21.touch}{55.0}
\setnum{sup.anat.char.siglip2.chance}{22.3}
\setnum{sup.anat.char.siglip2.cline}{13.6}
\setnum{sup.anat.char.siglip2.touch}{68.5}
\setnum{sup.anat.prod.basicpbc.chance}{17.3}
\setnum{sup.anat.prod.basicpbc.cline}{40.3}
\setnum{sup.anat.prod.basicpbc.touch}{68.0}
\setnum{sup.anat.prod.clip.chance}{17.3}
\setnum{sup.anat.prod.clip.cline}{33.2}
\setnum{sup.anat.prod.clip.touch}{67.7}
\setnum{sup.anat.prod.convnext.chance}{17.9}
\setnum{sup.anat.prod.convnext.cline}{32.6}
\setnum{sup.anat.prod.convnext.touch}{61.2}
\setnum{sup.anat.prod.dacon10.chance}{17.1}
\setnum{sup.anat.prod.dacon10.cline}{36.2}
\setnum{sup.anat.prod.dacon10.touch}{64.6}
\setnum{sup.anat.prod.dacon11.chance}{16.8}
\setnum{sup.anat.prod.dacon11.cline}{34.5}
\setnum{sup.anat.prod.dacon11.touch}{66.8}
\setnum{sup.anat.prod.dinov2.chance}{17.1}
\setnum{sup.anat.prod.dinov2.cline}{33.2}
\setnum{sup.anat.prod.dinov2.touch}{69.4}
\setnum{sup.anat.prod.sam21.chance}{17.0}
\setnum{sup.anat.prod.sam21.cline}{34.1}
\setnum{sup.anat.prod.sam21.touch}{70.2}
\setnum{sup.anat.prod.siglip2.chance}{17.5}
\setnum{sup.anat.prod.siglip2.cline}{33.7}
\setnum{sup.anat.prod.siglip2.touch}{65.3}
\setnum{sup.anat.ratio.max}{4.1}
\setnum{sup.anat.ratio.min}{2.5}
\setnum{sup.anat.real.basicpbc.chance}{23.5}
\setnum{sup.anat.real.basicpbc.cline}{26.5}
\setnum{sup.anat.real.basicpbc.touch}{62.5}
\setnum{sup.anat.real.clip.chance}{22.2}
\setnum{sup.anat.real.clip.cline}{26.1}
\setnum{sup.anat.real.clip.touch}{69.1}
\setnum{sup.anat.real.convnext.chance}{23.3}
\setnum{sup.anat.real.convnext.cline}{28.3}
\setnum{sup.anat.real.convnext.touch}{66.8}
\setnum{sup.anat.real.dacon10.chance}{21.7}
\setnum{sup.anat.real.dacon10.cline}{21.5}
\setnum{sup.anat.real.dacon10.touch}{59.3}
\setnum{sup.anat.real.dacon11.chance}{21.3}
\setnum{sup.anat.real.dacon11.cline}{19.1}
\setnum{sup.anat.real.dacon11.touch}{59.5}
\setnum{sup.anat.real.dinov2.chance}{21.9}
\setnum{sup.anat.real.dinov2.cline}{26.8}
\setnum{sup.anat.real.dinov2.touch}{69.9}
\setnum{sup.anat.real.sam21.chance}{21.0}
\setnum{sup.anat.real.sam21.cline}{23.3}
\setnum{sup.anat.real.sam21.touch}{61.3}
\setnum{sup.anat.real.siglip2.chance}{22.6}
\setnum{sup.anat.real.siglip2.cline}{29.0}
\setnum{sup.anat.real.siglip2.touch}{68.4}
\setnum{sup.anat.touch.max}{70.2}
\setnum{sup.anat.touch.min}{55.0}
\setnum{sup.dist.clip.ours.0}{17.75}
\setnum{sup.dist.clip.ours.1}{18.57}
\setnum{sup.dist.clip.ours.2}{14.79}
\setnum{sup.dist.clip.ours.3}{13.64}
\setnum{sup.dist.clip.ours.4}{9.00}
\setnum{sup.dist.clip.peca.0}{0.55}
\setnum{sup.dist.clip.peca.1}{3.09}
\setnum{sup.dist.clip.peca.2}{3.41}
\setnum{sup.dist.clip.peca.3}{6.26}
\setnum{sup.dist.clip.peca.4}{5.71}
\setnum{sup.dist.convnext.ours.0}{11.37}
\setnum{sup.dist.convnext.ours.1}{12.07}
\setnum{sup.dist.convnext.ours.2}{14.00}
\setnum{sup.dist.convnext.ours.3}{11.84}
\setnum{sup.dist.convnext.ours.4}{10.26}
\setnum{sup.dist.convnext.peca.0}{$-$11.76}
\setnum{sup.dist.convnext.peca.1}{$-$5.93}
\setnum{sup.dist.convnext.peca.2}{0.51}
\setnum{sup.dist.convnext.peca.3}{4.80}
\setnum{sup.dist.convnext.peca.4}{5.13}
\setnum{sup.dist.dacon11.ours.0}{3.41}
\setnum{sup.dist.dacon11.ours.1}{4.28}
\setnum{sup.dist.dacon11.ours.2}{6.25}
\setnum{sup.dist.dacon11.ours.3}{6.56}
\setnum{sup.dist.dacon11.ours.4}{4.31}
\setnum{sup.dist.dacon11.peca.0}{$-$0.16}
\setnum{sup.dist.dacon11.peca.1}{0.62}
\setnum{sup.dist.dacon11.peca.2}{1.62}
\setnum{sup.dist.dacon11.peca.3}{2.09}
\setnum{sup.dist.dacon11.peca.4}{$-$0.63}
\setnum{sup.dist.dinov2.ours.0}{10.27}
\setnum{sup.dist.dinov2.ours.1}{8.61}
\setnum{sup.dist.dinov2.ours.2}{10.39}
\setnum{sup.dist.dinov2.ours.3}{10.69}
\setnum{sup.dist.dinov2.ours.4}{10.21}
\setnum{sup.dist.dinov2.peca.0}{$-$2.47}
\setnum{sup.dist.dinov2.peca.1}{$-$1.29}
\setnum{sup.dist.dinov2.peca.2}{0.71}
\setnum{sup.dist.dinov2.peca.3}{1.76}
\setnum{sup.dist.dinov2.peca.4}{2.32}
\setnum{sup.dist.n.0}{20}
\setnum{sup.dist.n.1}{20}
\setnum{sup.dist.n.2}{55}
\setnum{sup.dist.n.3}{53}
\setnum{sup.dist.n.4}{32}
\setnum{sup.dist.ours.cells}{30}
\setnum{sup.dist.ours.max}{18.57}
\setnum{sup.dist.ours.min}{3.41}
\setnum{sup.dist.peca.neg1}{four}
\setnum{sup.dist.sam21.ours.0}{7.20}
\setnum{sup.dist.sam21.ours.1}{7.07}
\setnum{sup.dist.sam21.ours.2}{8.96}
\setnum{sup.dist.sam21.ours.3}{7.38}
\setnum{sup.dist.sam21.ours.4}{8.95}
\setnum{sup.dist.sam21.peca.0}{0.33}
\setnum{sup.dist.sam21.peca.1}{0.72}
\setnum{sup.dist.sam21.peca.2}{4.42}
\setnum{sup.dist.sam21.peca.3}{7.53}
\setnum{sup.dist.sam21.peca.4}{5.03}
\setnum{sup.dist.siglip2.ours.0}{16.76}
\setnum{sup.dist.siglip2.ours.1}{16.81}
\setnum{sup.dist.siglip2.ours.2}{15.62}
\setnum{sup.dist.siglip2.ours.3}{13.33}
\setnum{sup.dist.siglip2.ours.4}{11.76}
\setnum{sup.dist.siglip2.peca.0}{$-$0.33}
\setnum{sup.dist.siglip2.peca.1}{2.63}
\setnum{sup.dist.siglip2.peca.2}{3.27}
\setnum{sup.dist.siglip2.peca.3}{4.23}
\setnum{sup.dist.siglip2.peca.4}{2.18}
\setnum{sup.fix.char.basicpbc.u.black}{13.1}
\setnum{sup.fix.char.basicpbc.u.cline}{43.2}
\setnum{sup.fix.char.basicpbc.u.new}{1{,}170}
\setnum{sup.fix.char.basicpbc.u.other}{16.6}
\setnum{sup.fix.char.clip.p.black}{30.7}
\setnum{sup.fix.char.clip.p.cline}{33.7}
\setnum{sup.fix.char.clip.p.new}{16{,}262}
\setnum{sup.fix.char.clip.p.other}{32.3}
\setnum{sup.fix.char.clip.u.black}{52.0}
\setnum{sup.fix.char.clip.u.cline}{82.2}
\setnum{sup.fix.char.clip.u.new}{8{,}760}
\setnum{sup.fix.char.clip.u.other}{38.3}
\setnum{sup.fix.char.convnext.p.black}{30.6}
\setnum{sup.fix.char.convnext.p.cline}{26.4}
\setnum{sup.fix.char.convnext.p.new}{20{,}996}
\setnum{sup.fix.char.convnext.p.other}{33.8}
\setnum{sup.fix.char.convnext.u.black}{50.6}
\setnum{sup.fix.char.convnext.u.cline}{77.0}
\setnum{sup.fix.char.convnext.u.new}{9{,}282}
\setnum{sup.fix.char.convnext.u.other}{43.8}
\setnum{sup.fix.char.dacon10.u.black}{37.4}
\setnum{sup.fix.char.dacon10.u.cline}{64.0}
\setnum{sup.fix.char.dacon10.u.new}{3{,}152}
\setnum{sup.fix.char.dacon10.u.other}{30.2}
\setnum{sup.fix.char.dacon11.p.black}{26.7}
\setnum{sup.fix.char.dacon11.p.cline}{29.1}
\setnum{sup.fix.char.dacon11.p.new}{5{,}640}
\setnum{sup.fix.char.dacon11.p.other}{32.2}
\setnum{sup.fix.char.dacon11.u.black}{36.3}
\setnum{sup.fix.char.dacon11.u.cline}{66.7}
\setnum{sup.fix.char.dacon11.u.new}{3{,}228}
\setnum{sup.fix.char.dacon11.u.other}{30.0}
\setnum{sup.fix.char.dinov2.p.black}{30.6}
\setnum{sup.fix.char.dinov2.p.cline}{31.6}
\setnum{sup.fix.char.dinov2.p.new}{13{,}177}
\setnum{sup.fix.char.dinov2.p.other}{34.2}
\setnum{sup.fix.char.dinov2.u.black}{49.6}
\setnum{sup.fix.char.dinov2.u.cline}{80.0}
\setnum{sup.fix.char.dinov2.u.new}{5{,}870}
\setnum{sup.fix.char.dinov2.u.other}{39.5}
\setnum{sup.fix.char.sam21.p.black}{31.9}
\setnum{sup.fix.char.sam21.p.cline}{43.2}
\setnum{sup.fix.char.sam21.p.new}{11{,}114}
\setnum{sup.fix.char.sam21.p.other}{36.1}
\setnum{sup.fix.char.sam21.u.black}{47.8}
\setnum{sup.fix.char.sam21.u.cline}{81.0}
\setnum{sup.fix.char.sam21.u.new}{3{,}939}
\setnum{sup.fix.char.sam21.u.other}{40.1}
\setnum{sup.fix.char.siglip2.p.black}{29.1}
\setnum{sup.fix.char.siglip2.p.cline}{31.0}
\setnum{sup.fix.char.siglip2.p.new}{14{,}853}
\setnum{sup.fix.char.siglip2.p.other}{32.1}
\setnum{sup.fix.char.siglip2.u.black}{52.4}
\setnum{sup.fix.char.siglip2.u.cline}{81.5}
\setnum{sup.fix.char.siglip2.u.new}{7{,}986}
\setnum{sup.fix.char.siglip2.u.other}{38.8}
\setnum{sup.fix.char.u.black.mean}{42}
\setnum{sup.fix.char.u.cline.mean}{72}
\setnum{sup.fix.char.u.other.mean}{35}
\setnum{sup.fix.new.ratio.max}{6.2}
\setnum{sup.fix.new.ratio.min}{1.7}
\setnum{sup.fix.new.runs}{18}
\setnum{sup.fix.p.max}{43.2}
\setnum{sup.fix.p.min}{20.9}
\setnum{sup.fix.pbc.cline.max}{47.9}
\setnum{sup.fix.pbc.cline.min}{43.2}
\setnum{sup.fix.prod.basicpbc.u.black}{25.9}
\setnum{sup.fix.prod.basicpbc.u.cline}{47.9}
\setnum{sup.fix.prod.basicpbc.u.new}{666}
\setnum{sup.fix.prod.basicpbc.u.other}{35.6}
\setnum{sup.fix.prod.clip.p.black}{24.5}
\setnum{sup.fix.prod.clip.p.cline}{28.0}
\setnum{sup.fix.prod.clip.p.new}{14{,}468}
\setnum{sup.fix.prod.clip.p.other}{22.9}
\setnum{sup.fix.prod.clip.u.black}{61.8}
\setnum{sup.fix.prod.clip.u.cline}{78.0}
\setnum{sup.fix.prod.clip.u.new}{4{,}242}
\setnum{sup.fix.prod.clip.u.other}{52.3}
\setnum{sup.fix.prod.convnext.p.black}{26.2}
\setnum{sup.fix.prod.convnext.p.cline}{28.7}
\setnum{sup.fix.prod.convnext.p.new}{21{,}754}
\setnum{sup.fix.prod.convnext.p.other}{21.0}
\setnum{sup.fix.prod.convnext.u.black}{57.1}
\setnum{sup.fix.prod.convnext.u.cline}{71.4}
\setnum{sup.fix.prod.convnext.u.new}{5{,}638}
\setnum{sup.fix.prod.convnext.u.other}{44.5}
\setnum{sup.fix.prod.dacon10.u.black}{54.1}
\setnum{sup.fix.prod.dacon10.u.cline}{74.7}
\setnum{sup.fix.prod.dacon10.u.new}{1{,}394}
\setnum{sup.fix.prod.dacon10.u.other}{52.0}
\setnum{sup.fix.prod.dacon11.p.black}{31.0}
\setnum{sup.fix.prod.dacon11.p.cline}{36.3}
\setnum{sup.fix.prod.dacon11.p.new}{5{,}565}
\setnum{sup.fix.prod.dacon11.p.other}{30.0}
\setnum{sup.fix.prod.dacon11.u.black}{53.3}
\setnum{sup.fix.prod.dacon11.u.cline}{75.3}
\setnum{sup.fix.prod.dacon11.u.new}{1{,}332}
\setnum{sup.fix.prod.dacon11.u.other}{49.8}
\setnum{sup.fix.prod.dinov2.p.black}{30.4}
\setnum{sup.fix.prod.dinov2.p.cline}{29.7}
\setnum{sup.fix.prod.dinov2.p.new}{13{,}914}
\setnum{sup.fix.prod.dinov2.p.other}{25.9}
\setnum{sup.fix.prod.dinov2.u.black}{61.7}
\setnum{sup.fix.prod.dinov2.u.cline}{75.5}
\setnum{sup.fix.prod.dinov2.u.new}{3{,}615}
\setnum{sup.fix.prod.dinov2.u.other}{55.0}
\setnum{sup.fix.prod.sam21.p.black}{31.4}
\setnum{sup.fix.prod.sam21.p.cline}{33.5}
\setnum{sup.fix.prod.sam21.p.new}{11{,}096}
\setnum{sup.fix.prod.sam21.p.other}{29.6}
\setnum{sup.fix.prod.sam21.u.black}{63.0}
\setnum{sup.fix.prod.sam21.u.cline}{80.1}
\setnum{sup.fix.prod.sam21.u.new}{2{,}452}
\setnum{sup.fix.prod.sam21.u.other}{54.6}
\setnum{sup.fix.prod.siglip2.p.black}{25.6}
\setnum{sup.fix.prod.siglip2.p.cline}{28.5}
\setnum{sup.fix.prod.siglip2.p.new}{14{,}184}
\setnum{sup.fix.prod.siglip2.p.other}{23.9}
\setnum{sup.fix.prod.siglip2.u.black}{60.2}
\setnum{sup.fix.prod.siglip2.u.cline}{76.4}
\setnum{sup.fix.prod.siglip2.u.new}{4{,}437}
\setnum{sup.fix.prod.siglip2.u.other}{50.0}
\setnum{sup.fix.prod.u.black.mean}{55}
\setnum{sup.fix.prod.u.cline.mean}{72}
\setnum{sup.fix.prod.u.other.mean}{49}
\setnum{sup.fix.real.basicpbc.u.black}{18.2}
\setnum{sup.fix.real.basicpbc.u.cline}{43.9}
\setnum{sup.fix.real.basicpbc.u.new}{71}
\setnum{sup.fix.real.basicpbc.u.other}{19.1}
\setnum{sup.fix.real.clip.p.black}{28.5}
\setnum{sup.fix.real.clip.p.cline}{33.8}
\setnum{sup.fix.real.clip.p.new}{1{,}503}
\setnum{sup.fix.real.clip.p.other}{31.9}
\setnum{sup.fix.real.clip.u.black}{62.0}
\setnum{sup.fix.real.clip.u.cline}{84.4}
\setnum{sup.fix.real.clip.u.new}{376}
\setnum{sup.fix.real.clip.u.other}{50.9}
\setnum{sup.fix.real.convnext.p.black}{30.2}
\setnum{sup.fix.real.convnext.p.cline}{30.1}
\setnum{sup.fix.real.convnext.p.new}{2{,}914}
\setnum{sup.fix.real.convnext.p.other}{31.4}
\setnum{sup.fix.real.convnext.u.black}{55.0}
\setnum{sup.fix.real.convnext.u.cline}{80.8}
\setnum{sup.fix.real.convnext.u.new}{470}
\setnum{sup.fix.real.convnext.u.other}{46.0}
\setnum{sup.fix.real.dacon10.u.black}{36.4}
\setnum{sup.fix.real.dacon10.u.cline}{66.0}
\setnum{sup.fix.real.dacon10.u.new}{168}
\setnum{sup.fix.real.dacon10.u.other}{27.5}
\setnum{sup.fix.real.dacon11.p.black}{21.2}
\setnum{sup.fix.real.dacon11.p.cline}{30.8}
\setnum{sup.fix.real.dacon11.p.new}{354}
\setnum{sup.fix.real.dacon11.p.other}{20.9}
\setnum{sup.fix.real.dacon11.u.black}{35.0}
\setnum{sup.fix.real.dacon11.u.cline}{63.5}
\setnum{sup.fix.real.dacon11.u.new}{176}
\setnum{sup.fix.real.dacon11.u.other}{24.5}
\setnum{sup.fix.real.dinov2.p.black}{31.4}
\setnum{sup.fix.real.dinov2.p.cline}{29.2}
\setnum{sup.fix.real.dinov2.p.new}{1{,}340}
\setnum{sup.fix.real.dinov2.p.other}{33.1}
\setnum{sup.fix.real.dinov2.u.black}{55.7}
\setnum{sup.fix.real.dinov2.u.cline}{77.8}
\setnum{sup.fix.real.dinov2.u.new}{333}
\setnum{sup.fix.real.dinov2.u.other}{39.5}
\setnum{sup.fix.real.sam21.p.black}{28.9}
\setnum{sup.fix.real.sam21.p.cline}{38.2}
\setnum{sup.fix.real.sam21.p.new}{666}
\setnum{sup.fix.real.sam21.p.other}{29.8}
\setnum{sup.fix.real.sam21.u.black}{45.0}
\setnum{sup.fix.real.sam21.u.cline}{70.2}
\setnum{sup.fix.real.sam21.u.new}{182}
\setnum{sup.fix.real.sam21.u.other}{35.9}
\setnum{sup.fix.real.siglip2.p.black}{29.6}
\setnum{sup.fix.real.siglip2.p.cline}{33.7}
\setnum{sup.fix.real.siglip2.p.new}{1{,}608}
\setnum{sup.fix.real.siglip2.p.other}{33.4}
\setnum{sup.fix.real.siglip2.u.black}{60.6}
\setnum{sup.fix.real.siglip2.u.cline}{83.3}
\setnum{sup.fix.real.siglip2.u.new}{401}
\setnum{sup.fix.real.siglip2.u.other}{47.1}
\setnum{sup.fix.real.u.black.mean}{46}
\setnum{sup.fix.real.u.cline.mean}{71}
\setnum{sup.fix.real.u.other.mean}{36}
\setnum{sup.fix.u.black.max}{63.0}
\setnum{sup.fix.u.black.min}{13.1}
\setnum{sup.fix.u.cline.max}{84.4}
\setnum{sup.fix.u.cline.min}{43.2}
\setnum{sup.fix.u.other.max}{55.0}
\setnum{sup.fix.u.other.min}{16.6}
\setnum{sup.fix.u7.cline.max}{84.4}
\setnum{sup.fix.u7.cline.min}{63.5}
\setnum{sup.ft.ctl.dir.max}{1.90}
\setnum{sup.ft.ctl.dir.min}{0.78}
\setnum{sup.ft.ctl.upd.max}{1.36}
\setnum{sup.ft.ctl.upd.min}{0.33}
\setnum{sup.ft.v3char.char.k2.dir}{87.23}
\setnum{sup.ft.v3char.char.k2.upd3}{89.38}
\setnum{sup.ft.v3char.char.kall.dir}{88.46}
\setnum{sup.ft.v3char.char.kall.upd3}{90.67}
\setnum{sup.ft.v3char.real.k2.dir}{90.46}
\setnum{sup.ft.v3char.real.k2.upd3}{92.16}
\setnum{sup.ft.v3char.real.kall.dir}{90.91}
\setnum{sup.ft.v3char.real.kall.upd3}{92.52}
\setnum{sup.ft.v3char.step}{2{,}500}
\setnum{sup.ft.v3frozen.char.k2.dir}{84.04}
\setnum{sup.ft.v3frozen.char.k2.upd}{87.64}
\setnum{sup.ft.v3frozen.char.kall.dir}{85.66}
\setnum{sup.ft.v3frozen.char.kall.upd}{89.15}
\setnum{sup.ft.v3frozen.real.k2.dir}{89.63}
\setnum{sup.ft.v3frozen.real.k2.upd}{91.64}
\setnum{sup.ft.v3frozen.real.kall.dir}{90.02}
\setnum{sup.ft.v3frozen.real.kall.upd}{92.07}
\setnum{sup.ft.v3frozen3.char.k2.dir}{85.33}
\setnum{sup.ft.v3frozen3.char.k2.upd}{88.02}
\setnum{sup.ft.v3frozen3.char.kall.dir}{86.65}
\setnum{sup.ft.v3frozen3.char.kall.upd}{89.46}
\setnum{sup.ft.v3frozen3.real.k2.dir}{89.68}
\setnum{sup.ft.v3frozen3.real.k2.upd}{91.82}
\setnum{sup.ft.v3frozen3.real.kall.dir}{90.09}
\setnum{sup.ft.v3frozen3.real.kall.upd}{92.19}
\setnum{sup.repro.paper.x.dacon11}{0.04}
\setnum{sup.repro.paper.x.sam21}{1.87}
\setnum{sup.repro.runner.maxdiff}{0.04}
\setnum{sup.sens.char.def}{87.64}
\setnum{sup.sens.char.ls.hi}{87.56}
\setnum{sup.sens.char.ls.lo}{87.02}
\setnum{sup.sens.char.lt.hi}{87.61}
\setnum{sup.sens.char.lt.lo}{87.52}
\setnum{sup.sens.char.r.hi}{87.67}
\setnum{sup.sens.char.r.lo}{87.60}
\setnum{sup.sens.char.tau.hi}{87.66}
\setnum{sup.sens.char.tau.lo}{87.49}
\setnum{sup.sens.ls.lo.max}{0.87}
\setnum{sup.sens.ls.lo.min}{0.47}
\setnum{sup.sens.max.r}{0.05}
\setnum{sup.sens.max.rest}{0.17}
\setnum{sup.sens.prod.def}{93.73}
\setnum{sup.sens.prod.ls.hi}{93.87}
\setnum{sup.sens.prod.ls.lo}{92.86}
\setnum{sup.sens.prod.lt.hi}{93.57}
\setnum{sup.sens.prod.lt.lo}{93.69}
\setnum{sup.sens.prod.r.hi}{93.77}
\setnum{sup.sens.prod.r.lo}{93.68}
\setnum{sup.sens.prod.tau.hi}{93.56}
\setnum{sup.sens.prod.tau.lo}{93.63}
\setnum{sup.sens.real.def}{91.64}
\setnum{sup.sens.real.ls.hi}{91.64}
\setnum{sup.sens.real.ls.lo}{91.17}
\setnum{sup.sens.real.lt.hi}{91.57}
\setnum{sup.sens.real.lt.lo}{91.69}
\setnum{sup.sens.real.r.hi}{91.61}
\setnum{sup.sens.real.r.lo}{91.66}
\setnum{sup.sens.real.tau.hi}{91.72}
\setnum{sup.sens.real.tau.lo}{91.60}
\setnum{sup.size.all.B0}{86.02}
\setnum{sup.size.all.U}{92.12}
\setnum{sup.size.gain.s1}{11.94}
\setnum{sup.size.gain.s5}{1.63}
\setnum{sup.size.s1.B0}{69.15}
\setnum{sup.size.s1.U}{81.09}
\setnum{sup.size.s1.reg}{13.0}
\setnum{sup.size.s2.B0}{78.52}
\setnum{sup.size.s2.U}{88.29}
\setnum{sup.size.s2.reg}{23.1}
\setnum{sup.size.s3.B0}{89.57}
\setnum{sup.size.s3.U}{94.34}
\setnum{sup.size.s3.reg}{34.6}
\setnum{sup.size.s4.B0}{95.00}
\setnum{sup.size.s4.U}{97.32}
\setnum{sup.size.s4.reg}{22.6}
\setnum{sup.size.s5.B0}{96.18}
\setnum{sup.size.s5.U}{97.81}
\setnum{sup.size.s5.reg}{6.7}
\setnum{sup.size.small.reg}{36}
\setnum{sup.stat.char.clips}{150}
\setnum{sup.stat.char.con.black}{85.5}
\setnum{sup.stat.char.con.blue}{4.2}
\setnum{sup.stat.char.con.color}{14.5}
\setnum{sup.stat.char.con.other}{6.7}
\setnum{sup.stat.char.con.red}{3.6}
\setnum{sup.stat.char.frames}{3{,}000}
\setnum{sup.stat.char.ink.black}{95.1}
\setnum{sup.stat.char.ink.blue}{1.5}
\setnum{sup.stat.char.ink.other}{2.2}
\setnum{sup.stat.char.ink.red}{1.2}
\setnum{sup.stat.char.regions}{151{,}505}
\setnum{sup.stat.char.regmed}{55}
\setnum{sup.stat.char.small}{24.1}
\setnum{sup.stat.char.targets}{2{,}250}
\setnum{sup.stat.prod.clips}{83}
\setnum{sup.stat.prod.con.black}{69.9}
\setnum{sup.stat.prod.con.blue}{20.1}
\setnum{sup.stat.prod.con.color}{30.1}
\setnum{sup.stat.prod.con.other}{0.1}
\setnum{sup.stat.prod.con.red}{9.9}
\setnum{sup.stat.prod.frames}{1{,}109}
\setnum{sup.stat.prod.ink.black}{80.8}
\setnum{sup.stat.prod.ink.blue}{11.8}
\setnum{sup.stat.prod.ink.other}{1.6}
\setnum{sup.stat.prod.ink.red}{5.8}
\setnum{sup.stat.prod.regions}{99{,}660}
\setnum{sup.stat.prod.regmed}{131}
\setnum{sup.stat.prod.small}{13.0}
\setnum{sup.stat.prod.targets}{797}
\setnum{sup.stat.real.clips}{20}
\setnum{sup.stat.real.con.black}{68.3}
\setnum{sup.stat.real.con.blue}{24.7}
\setnum{sup.stat.real.con.color}{31.7}
\setnum{sup.stat.real.con.other}{0.7}
\setnum{sup.stat.real.con.red}{6.2}
\setnum{sup.stat.real.frames}{200}
\setnum{sup.stat.real.ink.black}{81.0}
\setnum{sup.stat.real.ink.blue}{14.3}
\setnum{sup.stat.real.ink.other}{0.4}
\setnum{sup.stat.real.ink.red}{4.3}
\setnum{sup.stat.real.regions}{12{,}710}
\setnum{sup.stat.real.regmed}{77.5}
\setnum{sup.stat.real.small}{10.8}
\setnum{sup.stat.real.targets}{142}
\setnum{sup.time.frames}{200}
\setnum{sup.time.graph.frame}{118}
\setnum{sup.time.groups}{38}
\setnum{sup.time.ir.added}{0.17}
\setnum{sup.time.peca.added}{2.2}
\setnum{sup.time.ratio}{13}
\setnum{sup.time.read.x.group}{1.0}
\setnum{sup.time.regions.frame}{88}
\setnum{sup.time.targets}{142}
\setnum{sup.time.upd.u.group}{4.7}
\setnum{sup.time.x.target}{0.23}
\setnum{sup.train.peakgb}{4.9}
\setnum{sup.train.sstep}{1.5}
\setnum{sup.typed.pairs}{20}
\setnum{sup.typed.total.u.max}{9.91}
\setnum{sup.typed.total.u.min}{0.48}
\setnum{sup.typed.u.char.k2.convnext.m}{64.98}
\setnum{sup.typed.u.char.k2.convnext.t}{72.45}
\setnum{sup.typed.u.char.k2.dacon11.m}{87.37}
\setnum{sup.typed.u.char.k2.dacon11.t}{87.81}
\setnum{sup.typed.u.char.k2.dinov2.m}{77.38}
\setnum{sup.typed.u.char.k2.dinov2.t}{81.06}
\setnum{sup.typed.u.char.k2.sam21.m}{81.29}
\setnum{sup.typed.u.char.k2.sam21.t}{82.89}
\setnum{sup.typed.u.char.k2.siglip2.m}{71.13}
\setnum{sup.typed.u.char.k2.siglip2.t}{75.74}
\setnum{sup.typed.u.char.kall.convnext.m}{65.56}
\setnum{sup.typed.u.char.kall.convnext.t}{73.33}
\setnum{sup.typed.u.char.kall.dacon11.m}{88.50}
\setnum{sup.typed.u.char.kall.dacon11.t}{88.93}
\setnum{sup.typed.u.char.kall.dinov2.m}{78.26}
\setnum{sup.typed.u.char.kall.dinov2.t}{82.11}
\setnum{sup.typed.u.char.kall.sam21.m}{82.39}
\setnum{sup.typed.u.char.kall.sam21.t}{84.01}
\setnum{sup.typed.u.char.kall.siglip2.m}{71.94}
\setnum{sup.typed.u.char.kall.siglip2.t}{76.69}
\setnum{sup.typed.u.hi.max}{9.11}
\setnum{sup.typed.u.hi.min}{7.47}
\setnum{sup.typed.u.lo.max}{1.01}
\setnum{sup.typed.u.lo.min}{0.43}
\setnum{sup.typed.u.real.k2.convnext.m}{75.07}
\setnum{sup.typed.u.real.k2.convnext.t}{84.06}
\setnum{sup.typed.u.real.k2.dacon11.m}{90.40}
\setnum{sup.typed.u.real.k2.dacon11.t}{91.41}
\setnum{sup.typed.u.real.k2.dinov2.m}{84.88}
\setnum{sup.typed.u.real.k2.dinov2.t}{88.32}
\setnum{sup.typed.u.real.k2.sam21.m}{88.11}
\setnum{sup.typed.u.real.k2.sam21.t}{89.94}
\setnum{sup.typed.u.real.k2.siglip2.m}{78.30}
\setnum{sup.typed.u.real.k2.siglip2.t}{84.52}
\setnum{sup.typed.u.real.kall.convnext.m}{75.26}
\setnum{sup.typed.u.real.kall.convnext.t}{84.37}
\setnum{sup.typed.u.real.kall.dacon11.m}{90.67}
\setnum{sup.typed.u.real.kall.dacon11.t}{91.49}
\setnum{sup.typed.u.real.kall.dinov2.m}{85.17}
\setnum{sup.typed.u.real.kall.dinov2.t}{88.46}
\setnum{sup.typed.u.real.kall.sam21.m}{88.65}
\setnum{sup.typed.u.real.kall.sam21.t}{90.26}
\setnum{sup.typed.u.real.kall.siglip2.m}{78.94}
\setnum{sup.typed.u.real.kall.siglip2.t}{85.11}
\setnum{sup.views.char.k2.g.dir}{79.47}
\setnum{sup.views.char.k2.g.ref}{85.23}
\setnum{sup.views.char.k2.l.dir}{78.12}
\setnum{sup.views.char.k2.l.ref}{84.64}
\setnum{sup.views.char.kall.g.dir}{80.62}
\setnum{sup.views.char.kall.g.ref}{86.55}
\setnum{sup.views.char.kall.l.dir}{79.43}
\setnum{sup.views.char.kall.l.ref}{86.43}
\setnum{sup.views.cols}{twelve}
\setnum{sup.views.gain.dir.max}{5.04}
\setnum{sup.views.gain.dir.min}{2.38}
\setnum{sup.views.prod.k2.g.dir}{79.20}
\setnum{sup.views.prod.k2.g.ref}{89.69}
\setnum{sup.views.prod.k2.l.dir}{86.96}
\setnum{sup.views.prod.k2.l.ref}{92.84}
\setnum{sup.views.prod.kall.g.dir}{80.32}
\setnum{sup.views.prod.kall.g.ref}{90.85}
\setnum{sup.views.prod.kall.l.dir}{88.07}
\setnum{sup.views.prod.kall.l.ref}{93.98}
\setnum{sup.views.real.k2.g.dir}{86.05}
\setnum{sup.views.real.k2.g.ref}{90.23}
\setnum{sup.views.real.k2.l.dir}{86.37}
\setnum{sup.views.real.k2.l.ref}{90.44}
\setnum{sup.views.real.kall.g.dir}{86.37}
\setnum{sup.views.real.kall.g.ref}{90.54}
\setnum{sup.views.real.kall.l.dir}{86.96}
\setnum{sup.views.real.kall.l.ref}{91.10}
\setnum{teaser.regions.mean}{196}

\title{\papertitle}
\author{Zhiheng Zhang$^{1,*}$\quad Mujie Xu$^{2}$\quad Yuedong Zhang$^{1}$\quad Yuxin Zhao$^{1}$\\ Ding Xia$^{1}$\quad Akinobu Maejima$^{3}$\quad Takeo Igarashi$^{1}$\\[4pt]
{\normalsize $^{1}$The University of Tokyo\qquad $^{2}$Peking University\qquad $^{3}$OLM Digital, Inc.}\\[2pt]
{\small $^{*}$Corresponding author: \texttt{zhiheng@acm.org}}}

\begin{document}

\twocolumn[{%
\renewcommand\twocolumn[1][]{#1}%
\maketitle
\begin{center}
\credited{\creditPOT}{\includegraphics{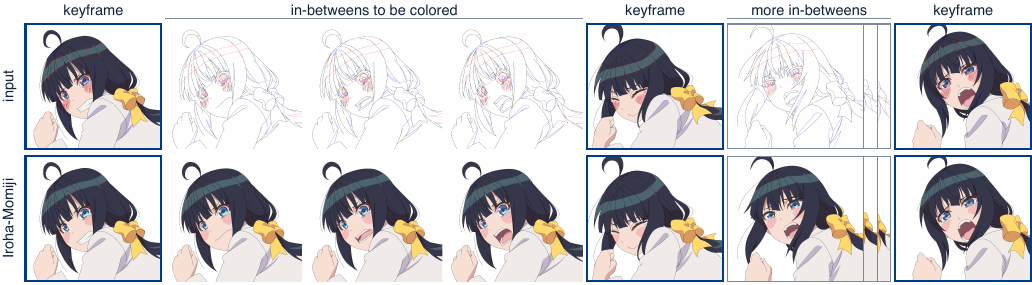}}
\captionof{figure}{\textbf{\method colors the in-betweens of a production cut from its painted keyframes.}
Shown is a cut from a title never seen in training.
Top: the input, consisting of painted keyframes (references, framed) and line-art in-betweens, where red and blue color lines mark shadows and highlights.
Bottom: the same frames with the color lines removed and the in-betweens colored by \oursF.}
\label{fig:teaser}
\end{center}
\vspace{2pt}

}]

\begin{abstract}
In cel animation production, filling every line-enclosed region of a frame with a flat palette color remains a labor-intensive manual task. Existing methods automate this line art colorization process via region matching, transferring colors from \rev{reference frames (painted keyframes)} to target frames by comparing region appearance features. However, they treat the line art merely as raw input pixels and do not explicitly leverage its neighborhood structure when deciding colors---especially across color lines, the red and blue strokes animators draw to separate highlights and shadows from base colors. To leverage this structure at inference, we introduce \textbf{\method}, a training-free refinement module for any region matcher. By recording which regions touch across each line type and linking regions across adjacent frames, \method uses line-typed neighborhood context to iteratively refine all region colors. \rev{This enables \method to color all in-betweens of a cut jointly from its painted keyframes, matching studio workflows.} In addition to this refinement, we propose new \rev{region matchers} that combine frozen global and local DINOv3 views \rev{(\oursDh)} with lightweight LoRA adaptation trained directly with the inference matching objective \rev{(\oursFh)}. Across diverse datasets and reference protocols, our approach consistently resolves cross-color-line confusions \rev{made by} existing matchers, transfers to an unseen title without retraining, and reaches a state-of-the-art \num{abs.prod.kall.best}\% region accuracy on production cuts.%
\end{abstract}

\section{Introduction}
\label{sec:intro}

In cel animation production, line art colorization is still done largely by hand: for every frame, a \rev{human} colorist fills each line-enclosed region uniformly with a flat color from a specified palette, without color mixing or bleeding~\cite{dai2024learning,tang2025generative}.
Even for a simple motion such as the cut in \cref{fig:teaser}, this means filling \num{teaser.regions.mean} regions per frame on average.
Pixel-level generative models~\cite{huang2024lvcd,meng2025anidoc} do not guarantee these requirements, so studio-compatible automation uses \textbf{paint-bucket colorization}~\cite{dai2024learning}, which assigns one palette color to each region.

\begin{figure}[t]
\centering
{\leavevmode\setbox0\hbox{\includegraphics{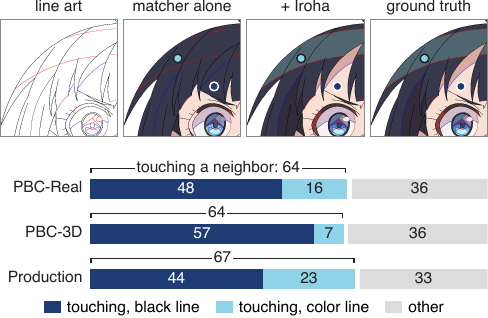}}\rlap{\copy0}\makebox[\wd0][r]{\raisebox{81.3pt}{\fontsize{5.5}{6}\selectfont\color{black}\creditPOT}}}
\caption{\textbf{Where region matchers go wrong.} Top: a production frame colored by DACoN\,v1.1 alone and with \method. Alone, the hair highlight (light dot) takes its neighbor's color across a red line, as does the forehead (dark dot) across a black line. \method corrects every region shown. Bottom: wrong regions by the source of their predicted color (\%; mean over eight matchers alone).}
\label{fig:anatomy}
\end{figure}

Existing paint-bucket methods formulate this task as region matching \rev{against} \rev{reference frames (painted keyframes): a \emph{matcher} extracts} a visual feature for each \rev{target} region and \rev{copies} the color of the most similar reference region~\cite{casey2021animation,dai2024learning,nagata2025dacon}.
\rev{These methods treat the line art as raw image pixels and do not explicitly consider each region's neighborhood structure, especially across color lines.}
\textbf{Color lines} are the red and blue lines that animators draw within a character part to separate highlights and shadows from the base color, while black lines separate the parts~\cite{dai2024paint,kono2026pixel}.
The two sides of a color line belong to the same part and look alike, yet must receive \rev{slightly} different colors.
Across eight matchers (\cref{fig:anatomy}), \mbox{\num[xx]{anat.neigh.min}--\num[xx]{anat.neigh.max}\%} of miscolored regions take the ground-truth color of a touching neighbor, and on hand-drawn frames \mbox{\num[xx]{anat.hand.cline.min}--\num[xx]{anat.hand.cline.max}\%} of these confusions happen across a color line.
We therefore define a region's \textbf{line-typed neighborhood context} as its touching neighbor \rev{colors} grouped by the type of separating line\rev{, and leverage it to refine the matching results}.

In professional animation, keyframes define the key poses of a cut and carry most of its content, and in-between frames fill in the motion.
We keep the keyframes for colorists to paint by hand and let an automated method assist with the in-betweens.
This requires passing the colors of all painted keyframes to the in-betweens, whether they are near a keyframe or far from it. Since adjacent frames share most of their regions, linking regions across adjacent frames achieves this.

We introduce \textbf{\method}, a training-free \rev{refinement} module for any region matcher.
Using the line-typed neighborhood context of a region, \method records which colors the region touches across each line type (black, red, blue, or other), taking the colors of the reference frames and the currently predicted colors on target frames.
Across adjacent frames, temporal links join regions that are mutual nearest neighbors in feature space.
Starting from the base matcher's own predictions, \method \rev{iteratively refines} all target regions together over five rounds.
In each round, a target region scores each candidate color by comparing both its visual feature and the colors in its line-typed neighborhood context with those of the reference regions, while regions joined by temporal links are encouraged to take the same color.
\method \rev{processes any number of references, including} all painted keyframes of a cut at once.

\rev{In addition to this refinement}, we also propose \rev{two region matchers} of our own.
\textbf{\rev{\oursDh}}\aobaicon{} describes each region with frozen DINOv3 features~\cite{simeoni2025dinov3} from \rev{the whole line image} and from a square crop around the region, so it needs no colorization training.
\rev{Trained on PaintBucket-Character~\cite{dai2024learning}}, \textbf{\rev{\oursFh}}\momijiicon{} adds a third, \rev{whole-image} DINOv3 feature fine-tuned with LoRA~\cite{hu2022lora} (6.8\,M trained parameters) using the same region-matching loss as inference.
\rev{Refining them with \method gives our full systems, \textbf{\oursD} and \textbf{\oursF}.}

We evaluate on \Real, \Char~\cite{dai2024learning}, and \rev{83 sequences from a production title never seen in training}, under four reference protocols and with eight matchers.
Our main contributions are:
\begin{enumerate}\setlength{\itemsep}{1pt}\setlength{\parskip}{0pt}\setlength{\topsep}{2pt}
\item \textbf{\rev{\method: a training-free refinement module guided by line-typed neighborhood context.}} \rev{Using each matcher's own features alone, \method improves all eight matchers in \num[all xx]{pp.wins.phrase} settings (by \num{pp.gain.min.r1}--\num{pp.gain.max.r1} points) and improves frames both near and far from the reference frames. Moreover, distinguishing line types raises accuracy in every tested setting (by up to \num{abl.typed.u.max} points), and \method fixes about \num[xx]{fix.u.cline.mean.approx}\% of cross-color-line errors on average.}
\item \textbf{\rev{Improved region matchers (\oursDh and \oursFh).}} \rev{Without any colorization training, \oursD exceeds the strongest existing matcher, DACoN\,v1.1~\cite{nagata2025dacon} (trained on colorization data), in \num[all xx]{bb.ma.dacon.phrase} dataset--protocol combinations. \oursFh alone also exceeds DACoN\,v1.1 in \num[all xx]{bb.mb.dir.dacon.phrase}, and \oursF achieves the highest accuracy overall, reaching a state-of-the-art \num{abs.prod.kall.best}\% region accuracy on production cuts.}
\end{enumerate}
Our code and trained \oursFh weights are provided in the supplementary materials and will be released publicly upon publication.

\begin{figure*}[t]
\centering
\credited{\creditPOT}{\includegraphics[width=\textwidth]{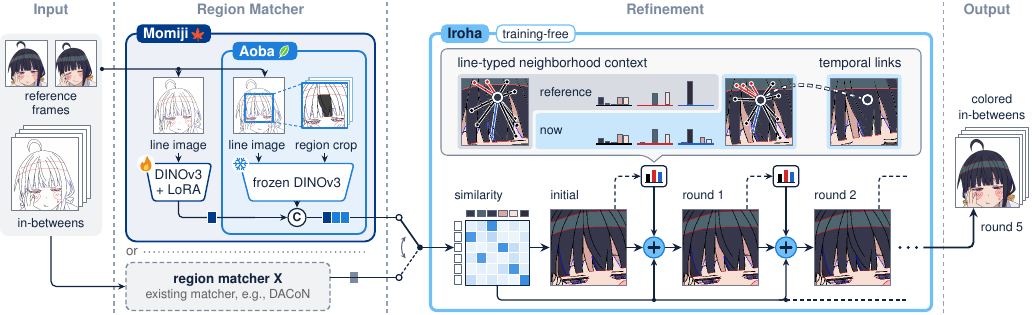}}
\caption{\textbf{Pipeline.} \method colors the in-betweens using the region features of any existing matcher X (e.g., DACoN) or of our own matchers.
\oursDh combines two frozen DINOv3 views, the whole line image and a crop around each region, and \oursFh adds a whole-image view fine-tuned with LoRA.
In the crop, the region of interest is filled in gray.
Starting from the similarity to the reference frames, \method refines all in-betweens over five rounds. The bottom row shows one in-between after zero, one, and two rounds.
Each round compares the colors now around a region, per line type, with those around a reference region (bars), and aggregates its temporal links (\cref{sec:update} and \cref{fig:m-iroha}).}
\label{fig:pipeline}
\end{figure*}

\section{Related Work}
\label{sec:related}

\paragraph{Paint-bucket colorization by region matching.}
Unlike pixel-level generative models~\cite{huang2024lvcd,liu2025manganinja,meng2025anidoc}, paint-bucket methods assign one palette color per region.
Early systems match hand-crafted descriptors greedily~\cite{qiu2003computer} or hierarchically~\cite{qiu2005enhanced}, while graph-based optimization solves correspondences jointly~\cite{liu2023shape,maejima2019graph,sato2014reference,zhu2016globally}.
Learned matchers use region transformers (AnT~\cite{casey2021animation}), optical-flow warping and inclusion matching (BasicPBC~\cite{dai2024paint,dai2024learning}), fused features of a frozen DINOv2~\cite{oquab2024dinov2} and a trained U-Net (DACoN~\cite{nagata2025dacon}), or these features aggregated over strongly bordering neighbors (TopoColor~\cite{huang2026topocolor}).
Other works classify pixels and vote per region~\cite{maejima2021anime,maejima2024continual} or match manga regions~\cite{li2026regionwise}.
In these learned matchers, even where neighbors shape a region's feature~\cite{huang2026topocolor}, each target region takes its color from its own best match, ignoring other target regions' colors.
\method instead refines all target regions jointly over five rounds using features and line-typed neighborhood contexts.

\paragraph{Color lines.}
Prior paint-bucket work merges each red or blue line into an adjacent highlight or shadow region~\cite{dai2024learning} or receives color lines only as input pixels~\cite{dai2024paint,nagata2025dacon}, where they reach the decision only through a trained encoder.
We read each line's type from the line art and record the colors a region touches through each type, weighted by boundary share.
Computed outside the encoder, this context enables training-free refinement for any matcher (\cref{sec:exp-plug}).

\paragraph{Cut propagation and \rev{refinement}.}
BasicPBC~\cite{dai2024learning} propagates colors from the previous frame alone, carrying errors forward once each frame is fixed, while other methods select or gate references~\cite{feng2025unified,huang2026topocolor} or match against all references at once~\cite{nagata2025dacon}.
The closest work, PeCA~\cite{lin2026peca}, is a training-free post-processor that soft-votes top matches over transformed reference views into palette probabilities and multiplies the probabilities of mutually nearest regions of adjacent frames in one final forward and backward sweep.
It uses neither within-frame adjacency nor line types, and it helps far from a reference but little near it (\cref{sec:exp-peca}).
\method uses the same kind of temporal links, but integrates them into every round alongside all reference frames and within-frame context, gaining at every distance from the reference.
Relaxation labeling~\cite{rosenfeld1976scene} needs fixed label compatibilities, and CRFs and label propagation~\cite{krahenbuhl2011efficient,zhou2003learning} favor equal labels on connected nodes, whereas touching colors in line art differ and depend on the character.
Following iterative classification~\cite{neville2000iterative} and Weisfeiler--Lehman refinement~\cite{shervashidze2011weisfeiler}, \method compares per-line-type neighbor colors with those of the reference regions.
To the best of our knowledge, no prior paint-bucket method uses the type of the line between two regions, and none revises the color probabilities of all regions over several rounds based on the colors currently assigned to their neighbors.

\paragraph{Adapting foundation models.}
Frozen foundation-model features capture part-level semantics on line drawings~\cite{nagata2025dacon}, but struggle to separate the two sides of a color line within the same part.
DACoN~\cite{nagata2025dacon} trains a side network beside its frozen backbone, and PeCA~\cite{lin2026peca} trains nothing.
Our \rev{region matchers} combine frozen \rev{whole-image} and region-crop DINOv3~\cite{simeoni2025dinov3} features (\oursDh) and add a third, \rev{whole-image} view adapted with LoRA~\cite{hu2022lora} (\oursFh).
Trained with the same region-matching loss as inference and a supervised contrastive loss~\cite{khosla2020supervised}, this adaptation beats DACoN's side network on the same backbone with a subset of its training data (\cref{sec:exp-ft}).

\begin{figure*}[t]
\centering
\includegraphics{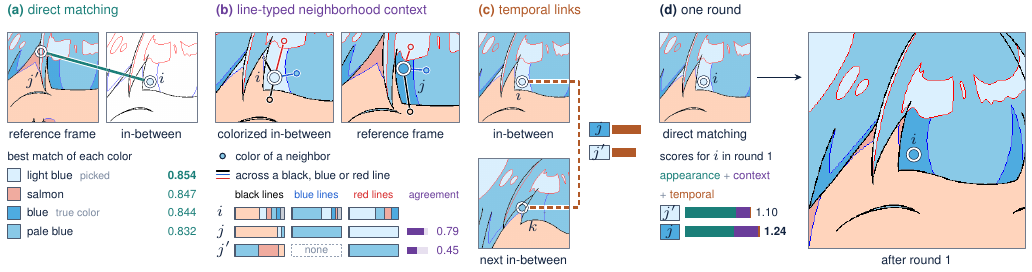}
\caption{\textbf{One round of \method on one region.} (a)~Direct matching ranks the colors by their best match and gives region $i$ the color of $j'$, \rev{its most similar reference region, whose color is wrong. The true color, that of region $j$, is a close third.} (b)~The colors $i$ touches through black, blue and red lines agree far more with those around $j$ \rev{than with those around $j'$}. (c)~The temporal link to $k$ in the next in-between adds slightly more to the color of $j$. (d)~The three parts add up, and after round 1, region $i$ takes the color of $j$.\creditPBCreal{jumpinggirl}}
\label{fig:m-iroha}
\end{figure*}

\section{Method}
\label{sec:method}

\Cref{fig:pipeline} gives the overview: \method starts from direct matching (\cref{sec:setup}) and refines the \rev{color} distribution of every target region in five rounds (\cref{sec:update}), using line-typed neighborhoods (\cref{sec:star}) and temporal links (\cref{sec:temporal}).
\oursD and \oursF apply it to the \rev{region matchers} we propose (\cref{sec:plug}).

\subsection{Setting and direct matching}
\label{sec:setup}

\rev{\method processes one cut at a time (typically \num{m31.fpc.min}--\num{m31.fpc.max} frames with \num{m31.kpc.min}--\num{m31.kpc.max} keyframes), consisting of painted keyframes (references) and target line-art frames.}
\rev{Closed lines define the reference regions $\VR$ and target regions $\VT$, and the reference colors $y_j$ form the \rev{color} palette $\cC=\{y_j: j\in\VR\}$.}
\rev{A region matcher X gives each region a feature \rev{vector} $\bx_i$, normalized into an appearance feature $\bff_i=\mathrm{normalize}(\bx_i)$.}
\rev{Similarity $A_{ij}$ between target region $i$ and reference region $j$ is the dot product of their normalized features, and the appearance score $a_i(c)$ of each color $c\in\cC$ for region $i$ is the maximum of $A_{ij}$ over reference regions $j$ with color $c$:}
\begin{equation}
A_{ij}=\bff_i^{\top}\bff_j,\qquad a_i(c)=\max_{j\in\VR:\,y_j=c}A_{ij}.
\label{eq:baseline}
\end{equation}
\emph{Direct matching} \rev{assigns region $i$ the highest-scoring color} (\cref{fig:m-iroha}a).
\rev{\method instead initializes a color probability distribution vector} $P^{(0)}_i=\softmax_{\cC}(a_i/\tau)$ \rev{for region $i$} with temperature $\tau$.

\subsection{Line-typed neighborhood context}
\label{sec:contacts}\label{sec:star}

\rev{Each line pixel has a type $\ell$ (black, red, blue, or other) given by its ink color (supplement).}
\rev{The neighborhood context records the boundary length $W^\ell_{ik}$ shared by region $i$ and each neighbor $k$ along line type $\ell$ (supplement).}
\rev{Normalizing $W^\ell_{ik}$ gives the weight $B^\ell_{ik}$ of neighbor $k$ in the neighbor color distribution $P^\ell_i$ (\emph{neighbor colors} for short), where $P_k$ is the one-hot reference color or the current target distribution:}
\begin{equation}
B^\ell_{ik}=W^\ell_{ik}\Big/\max\Bigl(1,\textstyle\sum_{k'}W^\ell_{ik'}\Bigr),\label{eq:contact}
\end{equation}
\begin{equation}
\begin{gathered}
\rev{P^\ell_i}(c)=\textstyle\sum_{k}B^\ell_{ik}\,P_k(c),\\
\bh_i=\rev{\mathrm{normalize}}\Bigl(\textstyle\bigoplus_{\ell}\sqrt{\rev{P^\ell_i}}\Bigr).
\end{gathered}
\label{eq:star}
\end{equation}
\rev{The descriptor $\bh_i$ concatenates and normalizes the square-root distributions across line types.}
\rev{If region $i$ touches no line of type $\ell$, $P^\ell_i=0$ and adds nothing to $\bh_i$.}
\rev{The dot product $\bh_i^{\top}\bh_j$ measures agreement between the neighbor color distributions of $i$ and $j$ within each line type} (\cref{fig:m-iroha}b).

\subsection{\rev{Temporal links}}
\label{sec:temporal}

\method links regions across adjacent frames so that color estimates \rev{propagate} from frame to frame.
It compares regions using unit-normalized features $\boldsymbol{\psi}_i$ standardized with reference-frame statistics (supplement).
\rev{For region $i$, mutual best matches with positive similarity $S_{ik}>0$ in adjacent frames form the set $M_i$, whose similarities are normalized into \emph{temporal link} weights $T_{ik}$ (\cref{fig:m-iroha}c):}
\begin{equation}
S_{ik}=\boldsymbol{\psi}_i^{\top}\boldsymbol{\psi}_k,\qquad
T_{ik}=\frac{S_{ik}}{\sum_{k'\in M_i}S_{ik'}},\quad k\in M_i,
\label{eq:pairs}
\end{equation}
\rev{with $T_{ik}=0$ for $k\notin M_i$.}

\subsection{\method: \rev{iterative color refinement}}
\label{sec:update}

\rev{In each round $r$, \method updates $\bh^{(r-1)}_i$ from $P^{(r-1)}$ (\cref{eq:star}) and scores each color $c$ by combining the best joint match in appearance and neighbor colors with the temporal predictions from linked regions} (\cref{fig:m-iroha}d),
\begin{equation}
\begin{split}
s^{(r)}_i(c)={}&\frac{1}{\tau}\max_{j\in\VR:\,y_j=c}\Bigl[A_{ij}+\lambda_s\,\bh^{(r-1)\top}_i\bh_j\Bigr]\\
&+\lambda_t\sum_{k}T_{ik}\,P^{(r-1)}_k(c).
\end{split}
\label{eq:update}
\end{equation}
Appearance and neighbor colors are added before the maximum, so the same reference region has to match how the target looks and what it touches.
\rev{Algorithm~\ref{alg:update}} uses the scores to \rev{refine} all target distributions together and return their final colors.
We use $(R,\tau,\lambda_s,\lambda_t)=(5,0.05,0.5,2)$, fixed on one validation cut \rev{from a separate production title, outside the test set} (supplement).

\begin{algorithm}[t]
\caption{\method: \rev{iterative refinement for one cut}}
\label{alg:update}
\small
\begin{algorithmic}[1]
\Require features $\bff$, $\boldsymbol{\psi}$; \rev{reference} colors $y$; \rev{boundary lengths} $W^\ell$
\State $A,a\gets$ \cref{eq:baseline};\quad $B^\ell\gets$ \cref{eq:contact};\quad $T\gets$ \cref{eq:pairs}
\State $P_j(c)\gets[c=y_j]$, $\bh_j\gets$ \cref{eq:star} for $j\in\VR$ \Comment{fixed}
\State $P^{(0)}_i\gets\softmax_{\cC}(a_i/\tau)$ for $i\in\VT$ \Comment{direct matching}
\For{$r=1,\dots,R$}
\State $\bh^{(r-1)}_i\gets$ \cref{eq:star} from $P^{(r-1)}$ for $i\in\VT$
\State $P^{(r)}_i\gets\softmax_{\cC}\bigl(s^{(r)}_i\bigr)$ for $i\in\VT$ by \cref{eq:update} \Comment{at once}
\EndFor
\State \Return $\hat y_i=\argmax_{c}P^{(R)}_i(c)$ for $i\in\VT$
\end{algorithmic}
\end{algorithm}

\subsection{\rev{Our region matchers}: \oursDh \& \oursFh}
\label{sec:plug}

\rev{We propose two new region matchers, \oursDh and \oursFh, built on region features from DINOv3~\cite{simeoni2025dinov3}, which is not trained on colorization data.}

\subsubsection{\texorpdfstring{\mname{Aoba}\aobaicon}{Aoba}}
\label{sec:ma}

\rev{Using a frozen DINOv3 encoder~\cite{simeoni2025dinov3}, \oursDh pools a whole-image view $\bg_i$, which places region $i$ in the context of the full line image, and a crop view $\mathbf{l}_i$ from a square crop scaled to region $i$'s bounding box and resized to a fixed size (\cref{fig:pipeline}).}
\rev{Their fusion $\bx_i=\mathrm{F}(\bg_i,\mathbf{l}_i)$ serves as the region feature of this matcher} (supplement).

\subsubsection{\texorpdfstring{\mname{Momiji}\momijiicon}{Momiji}}
\label{sec:ft}

\oursFh adds a whole-image LoRA~\cite{hu2022lora} feature $\bz_i$ trained on \rev{ground-truth region colors, giving the fused region feature $\bx_i=\mathrm{F}(\bg_i,\mathbf{l}_i,\bz_i)$} (supplement).

\begin{figure}[t]
\centering
\includegraphics{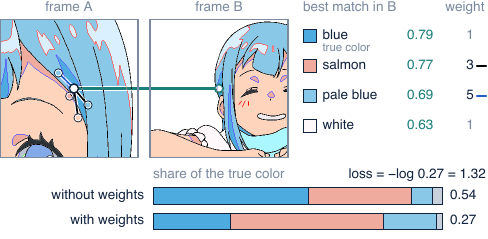}
\caption{\textbf{Region-matching loss for one query.} The query region in $A$ (ring, blue) is matched to its most similar region of each color in $B$. Competing colors of its touching neighbors get weight 3 (salmon), or 5 when red or blue lines carry at least half of the contact (pale blue). These weights lower the share of the true color from 0.54 to 0.27, increasing the training loss so the model learns to separate touching regions.\creditPBCrealshort{jumpinggirl}}
\label{fig:m-loss}
\end{figure}

\paragraph{Region-matching loss.}
\rev{During training, two frames from the same cut take turns as query and reference, with sampled region sets $A$ and $B$} (\cref{fig:m-loss}).
\rev{Let $\bz_i$ be the unit-normalized LoRA feature and $\cC_B=\{y_j: j\in B\}$ the reference palette.}
As in direct matching (\cref{eq:baseline}), \rev{the best reference match of each color gives its score} $b_i(c)=\max_{j\in B:\,y_j=c}\bz_i^{\top}\bz_j$.
Training favors matches that give the \rev{true} color $y_i$ a large share $p_i$ of the weighted matching strength across the palette, with temperature $\tau_m=0.05$\rev{:}
\begin{equation}
m_i(c)=w_i(c)\,e^{\,b_i(c)/\tau_m},\qquad
p_i=\frac{m_i(y_i)}{\sum_{c\in\cC_B}m_i(c)}.
\label{eq:strength}
\end{equation}

\paragraph{Color-line weighting.}
To penalize confusions across touching regions (\cref{fig:anatomy}), we set $w_i(c)=3$ for any competing color touching query $i$, $w_i(c)=5$ when red or blue lines carry at least half of that contact, and $w_i(c)=1$ for the true color $y_i$ and all other colors (supplement).
\rev{Upweighting these competing colors lowers $p_i$ in \cref{eq:strength}, encouraging the model to separate touching regions (\cref{fig:m-loss}).}

\paragraph{Frame-pair objective.}
\rev{For query frame $A$ and reference frame $B$, we average $-\log p_i$ over all valid queries $Q_A=\{i\in A: y_i\in\cC_B\}$ whose true color appears in the reference palette, and average both matching directions:}
\begin{equation}
\begin{gathered}
\cL_{A\to B}=-\frac{1}{|Q_A|}\sum_{i\in Q_A}\log p_i,\\
\cL_{\text{match}}=\tfrac{1}{2}\bigl(\cL_{A\to B}+\cL_{B\to A}\bigr),
\end{gathered}
\label{eq:loss}
\end{equation}
\rev{where $\cL_{B\to A}$ swaps $A$ and $B$.}
A supervised contrastive loss $\cL_{\text{supcon}}$~\cite{khosla2020supervised} further pulls same-color features together, and $\cL=\cL_{\text{match}}+0.5\,\cL_{\text{supcon}}$ trains LoRA and its pooling head (supplement).

\section{Experiments}
\label{sec:exp}

\subsection{Setup}
\label{sec:exp-setup}

\paragraph{Datasets.}
We use three datasets, all with black lines alongside red and blue lines that mark shadows and highlights.
PaintBucket-Character~\cite{dai2024learning,dai2024paint} is rendered from 3D characters, with 11{,}345 training frames of 12 characters and 3{,}000 test frames of 10 other characters.
PaintBucket-Real~\cite{dai2024learning} has 200 hand-drawn frames from 20 clips.
\Prod comes from the coloring stage of a hand-drawn production title.
We test on PaintBucket-Character's test split (\Char), PaintBucket-Real (\Real), and the 83 \Prod sequences (\num{sup.stat.prod.frames} frames).
Only \oursFh is trained, using a 1{,}800-frame subset of PaintBucket-Character's training split (the training set of DACoN; supplement), so \Prod measures transfer from 3D renders to an unseen production title.

\paragraph{Reference protocols.}
\rev{We select about one frame in four, evenly spaced and always including the first and last, as painted keyframes (references), leaving all remaining in-between frames as targets} (supplement).
Each target frame references either its single nearest keyframe (\Kone), its two bracketing keyframes (\Ktwo), or all keyframes in the sequence (\Kall).
We also evaluate DACoN's $\pm1$ protocol (\Adj)~\cite{nagata2025dacon}, where every interior frame is colored separately using its two immediately adjacent frames as references.

\paragraph{Metric.}
We report Region Accuracy (Acc, \%)~\cite{dai2024learning,nagata2025dacon}, defined as the percentage of target regions across the dataset assigned the correct ground-truth color.
Additional evaluation metrics are provided in the supplement.

\begin{table*}[t]
\centering
\footnotesize
\setlength{\tabcolsep}{8pt}
\caption{\textbf{Results under \Kall} (region accuracy, \%\rev{, best of each row per dataset in bold, overall best also underlined}). Every row is a matcher X: alone, with PeCA (released code, default settings) and with \method, all from the same region features. \rev{Last three rows}: our \rev{region matchers}, so that +\,\method is \oursD and \oursF\rev{ (DINOv3 unless noted)}. \rev{Both \oursFh rows are trained on PaintBucket-Character only, the training set of DACoN, and the DINOv2 row uses the backbone of DACoN.} ``--'': not supported by the PeCA release or not applicable. $^{\dagger}$BasicPBC outputs reference-matching probabilities rather than region features; these serve as $A_{ij}$ in \cref{eq:baseline}, and without region features, temporal links cannot be formed. $^{\ddagger}$Our adapter, following PeCA's pre-processing.}
\label{tab:main}
\begin{tabular}{@{}l ccc @{\hskip 22pt} ccc @{\hskip 22pt} ccc@{}}
\toprule
 & \multicolumn{3}{c}{\Real} & \multicolumn{3}{c}{\Char} & \multicolumn{3}{c}{\Prod} \\
\cmidrule(r{16pt}){2-4}\cmidrule(r{16pt}){5-7}\cmidrule{8-10}
Matcher X & X & +PeCA & +\method & X & +PeCA & +\method & X & +PeCA & +\method \\
\midrule
\multicolumn{10}{@{}l}{\emph{Trained for the task}}\\
DACoN v1.1 & \num{real.kall.dacon11.B} & \num{real.kall.dacon11.P} & \best{\num{real.kall.dacon11.U}} & \num{char.kall.dacon11.B} & \num{char.kall.dacon11.P} & \best{\num{char.kall.dacon11.U}} & \num{prod.kall.dacon11.B} & \num{prod.kall.dacon11.P} & \best{\num{prod.kall.dacon11.U}} \\
DACoN v1.0 & \num{real.kall.dacon10.B} & -- & \best{\num{real.kall.dacon10.U}} & \num{char.kall.dacon10.B} & -- & \best{\num{char.kall.dacon10.U}} & \num{prod.kall.dacon10.B} & -- & \best{\num{prod.kall.dacon10.U}} \\
BasicPBC$^{\dagger}$ & \num{real.kall.basicpbc.B} & -- & \best{\num{real.kall.basicpbc.U}} & \num{char.kall.basicpbc.B} & -- & \best{\num{char.kall.basicpbc.U}} & \num{prod.kall.basicpbc.B} & -- & \best{\num{prod.kall.basicpbc.U}} \\
\addlinespace[2pt]\multicolumn{10}{@{}l}{\emph{Frozen backbones, mask-pooled region features}}\\
DINOv2 ViT-L/14 & \num{real.kall.dinov2.B} & \num{real.kall.dinov2.P} & \best{\num{real.kall.dinov2.U}} & \num{char.kall.dinov2.B} & \num{char.kall.dinov2.P} & \best{\num{char.kall.dinov2.U}} & \num{prod.kall.dinov2.B} & \num{prod.kall.dinov2.P} & \best{\num{prod.kall.dinov2.U}} \\
SAM\,2.1-L & \num{real.kall.sam21.B} & \num{real.kall.sam21.P} & \best{\num{real.kall.sam21.U}} & \num{char.kall.sam21.B} & \num{char.kall.sam21.P} & \best{\num{char.kall.sam21.U}} & \num{prod.kall.sam21.B} & \num{prod.kall.sam21.P} & \best{\num{prod.kall.sam21.U}} \\
DINOv3 ConvNeXt-L & \num{real.kall.convnext.B} & \num{real.kall.convnext.P} & \best{\num{real.kall.convnext.U}} & \num{char.kall.convnext.B} & \num{char.kall.convnext.P} & \best{\num{char.kall.convnext.U}} & \num{prod.kall.convnext.B} & \num{prod.kall.convnext.P} & \best{\num{prod.kall.convnext.U}} \\
SigLIP\,2-B/16 & \num{real.kall.siglip2.B} & \num{real.kall.siglip2.P} & \best{\num{real.kall.siglip2.U}} & \num{char.kall.siglip2.B} & \num{char.kall.siglip2.P} & \best{\num{char.kall.siglip2.U}} & \num{prod.kall.siglip2.B} & \num{prod.kall.siglip2.P} & \best{\num{prod.kall.siglip2.U}} \\
CLIP ViT-L/14$^{\ddagger}$ & \num{real.kall.clip.B} & \num{real.kall.clip.P} & \best{\num{real.kall.clip.U}} & \num{char.kall.clip.B} & \num{char.kall.clip.P} & \best{\num{char.kall.clip.U}} & \num{prod.kall.clip.B} & \num{prod.kall.clip.P} & \best{\num{prod.kall.clip.U}} \\
\midrule
\multicolumn{10}{@{}l}{\emph{Proposed \rev{region matchers}}}\\
\mname{Aoba}\aobaicon{} (frozen DINOv3) & \num{real.kall.none.D} & -- & \best{\num{real.kall.none.F}} & \num{char.kall.none.D} & -- & \best{\num{char.kall.none.F}} & \num{prod.kall.none.D} & -- & \best{\num{prod.kall.none.F}} \\
\mname{Momiji}\momijiicon{} (DINOv2 + LoRA) & \num{real.kall.none.v2T} & -- & \best{\num{real.kall.none.v2TF3}} & \num{char.kall.none.v2T} & -- & \best{\num{char.kall.none.v2TF3}} & \num{prod.kall.none.v2T} & -- & \best{\num{prod.kall.none.v2TF3}} \\
\mname{Momiji}\momijiicon{} (DINOv3 + LoRA) & \num{real.kall.none.T} & -- & \underline{\best{\num{real.kall.none.TF3}}} & \num{char.kall.none.T} & -- & \underline{\best{\num{char.kall.none.TF3}}} & \num{prod.kall.none.T} & -- & \underline{\best{\num{prod.kall.none.TF3}}} \\
\bottomrule
\end{tabular}
\end{table*}

\paragraph{\rev{Baselines.}}
\rev{For refinement, we compare \method against PeCA~\cite{lin2026peca} using its official code and default hyperparameters (supplement).
For base matchers, we evaluate eight existing models X (\cref{tab:main}): three trained for paint-bucket colorization (DACoN\,v1.1/v1.0~\cite{nagata2025dacon} and BasicPBC~\cite{dai2024learning}) and five that pool region features from frozen vision backbones~\cite{oquab2024dinov2,ravi2025sam2,simeoni2025dinov3,tschannen2025siglip2,radford2021learning} following PeCA~\cite{lin2026peca}, alongside our proposed \oursDh and \oursFh \rev{region matchers} (\cref{sec:plug}).
For each matcher, region features are extracted once and shared across direct matching, PeCA, and \method refinement.}

\subsection{\texorpdfstring{\rev{RQ1: Does \method improve existing matchers?}}{RQ1: Does Iroha improve existing matchers?}}
\label{sec:exp-plug}

\paragraph{\rev{Accuracy gains.}}
\rev{\method raises the accuracy of all eight existing matchers in \num[all xx]{pp.wins.phrase} settings of three datasets and four protocols, by \mbox{\num[x.x]{pp.gain.min.r1}--\num[xx.x]{pp.gain.max.r1}} points with a median of \num[x.x]{pp.gain.median}.}
\Cref{tab:main} gives the numbers under \Kall, and \rev{a figure in the supplement} shows all settings.
\rev{DACoN\,v1.1, the strongest existing matcher, gains \num{pp.real.main.gain.dacon11} points on \Real, \num{pp.char.main.gain.dacon11} on \Char and \num{pp.prod.main.gain.dacon11} on \Prod.
The frozen backbones gain the most.
With \method, the frozen SAM\,2.1 exceeds DACoN\,v1.1 used alone on \Real and on \Prod under \num[all four]{pp.sam21.dacon.phrase} protocols.}

\paragraph{\rev{All keyframes as references.}}
\rev{With all keyframes of a sequence as references (\Kall) instead of a single reference (\Kone), X\,+\,\method gains \mbox{\num[x.x]{kf.k1all.u.min}--\num[x.x]{kf.k1all.u.max}} points and removes \mbox{\num[xx]{kf.err.u.min}--\num[xx]{kf.err.u.max}\%} of the errors it makes under \Kone, against \mbox{\num[xx]{kf.err.b.min}--\num[xx]{kf.err.b.max}\%} for X alone (mean over the eight matchers).
From \Ktwo to \Kall, the accuracy of DACoN\,v1.1\,+\,\method rises on \num[all three]{kf.dacon.k2all.phrase} datasets, whereas that of DACoN\,v1.1\,+\,PeCA falls on \Real (\num{real.k2.dacon11.P}\% to \num{real.kall.dacon11.P}\%) and on \Prod (\num{prod.k2.dacon11.P}\% to \num{prod.kall.dacon11.P}\%).}

\paragraph{\rev{Comparison with PeCA.}}
\method outperforms PeCA in \num[all xx]{pp.peca.lead.phrase} settings in which both refine the same matcher, with a median lead of \num[xx.x]{pp.peca.lead.median} points.
\method is also deterministic and adds only \num{sup.time.ir.added}\,s per target frame on one CPU thread, whereas PeCA adds \num{sup.time.peca.added}\,s on a GPU (\num[xx]{sup.time.ratio}$\times$ slower; supplement).

\paragraph{\rev{Distance to reference.}}
\label{sec:exp-peca}
The gain of PeCA depends on the distance between a target and its reference.
On PeCA's own first-frame protocol, our runs give the gains reported in its paper to within \num{peca.repro.maxdiff} points (supplement).
There its gain grows from negative at 1--2 frames away to \mbox{+\num{dist.peca.far.min}--\num{dist.peca.far.max}} points beyond five frames (\cref{fig:dist}a), whereas \method gains at every distance for each of the six matchers (by \mbox{\num{sup.dist.ours.min}--\num{sup.dist.ours.max}} points).
Because our keyframe protocols place every target within a few frames of a reference, PeCA struggles on them while \method consistently helps.

\subsection{\texorpdfstring{\rev{RQ2: Do line types and temporal links help?}}{RQ2: Do line types and temporal links help?}}
\label{sec:exp-ablation}

\begin{table}[t]
\centering
\footnotesize
\setlength{\tabcolsep}{2.6pt}
\caption{\textbf{Ablation of the \rev{refinement}} under \Kall (Acc, \%), with \rev{\oursDh} or \rev{DACoN\,v1.1} (``DACoN''). \rev{Rows 2--3: one term only.} Last row: \method with all four line types merged into one. \rev{Best per column in bold.}}
\label{tab:ablation}
\resizebox{\columnwidth}{!}{%
\begin{tabular}{@{}l cc cc cc@{}}
\toprule
 & \multicolumn{2}{c}{\Real} & \multicolumn{2}{c}{\Char} & \multicolumn{2}{c}{\rev{\Prod}} \\
\cmidrule(lr){2-3}\cmidrule(lr){4-5}\cmidrule(l){6-7}
Matcher $\rightarrow$ & \oursDh & DACoN & \oursDh & DACoN & \rev{\oursDh} & \rev{DACoN} \\
\midrule
\rev{Direct (\cref{eq:baseline})} & \num{abl.real.views.direct} & \num{abl.real.dacon.direct} & \num{abl.char.views.direct} & \num{abl.char.dacon.direct} & \rev{\num{abl.prod.views.direct}} & \rev{\num{abl.prod.dacon.direct}} \\
+ temporal links & \num{abl.real.views.temp} & \num{abl.real.dacon.temp} & \num{abl.char.views.temp} & \num{abl.char.dacon.temp} & \rev{\num{abl.prod.views.temp}} & \rev{\num{abl.prod.dacon.temp}} \\
+ neighbor colors & \num{abl.real.views.star} & \num{abl.real.dacon.star} & \num{abl.char.views.star} & \num{abl.char.dacon.star} & \rev{\num{abl.prod.views.star}} & \rev{\num{abl.prod.dacon.star}} \\
+ both (\method) & \best{\num{abl.real.views.full}} & \best{\num{abl.real.dacon.full}} & \best{\num{abl.char.views.full}} & \best{\num{abl.char.dacon.full}} & \rev{\best{\num{abl.prod.views.full}}} & \rev{\best{\num{abl.prod.dacon.full}}} \\
\midrule
\rev{Types merged} & \num{abl.real.views.merged} & \num{abl.real.dacon.merged} & \num{abl.char.views.merged} & \num{abl.char.dacon.merged} & \rev{\num{abl.prod.views.merged}} & \rev{\num{abl.prod.dacon.merged}} \\
\bottomrule
\end{tabular}}
\end{table}

\begin{figure}[t]
\centering
\begin{minipage}[c]{0.47\linewidth}\centering
\includegraphics{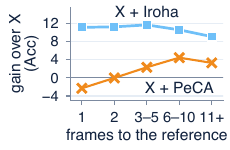}
\end{minipage}\hfill
\begin{minipage}[c]{0.51\linewidth}\centering
\includegraphics{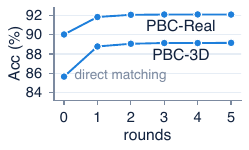}
\end{minipage}
\caption{\textbf{Behavior of \method.} (a)~Gain over X alone by distance to the reference (first-frame protocol of PeCA, \Real; mean over six matchers).
(b)~Accuracy after each round (\oursD, \Kall).}
\label{fig:dist}
\end{figure}

\rev{Most errors of a matcher are confusions between touching regions, often across a color line (\cref{fig:anatomy}).
These are the errors that \method corrects most.}

\paragraph{\rev{Corrected errors.}}
\label{sec:exp-fix}
Grouping a base matcher's errors as in \cref{fig:anatomy}, \method corrects on average \mbox{\num[xx--xx]{fix.u.cline.mean.phrase}\%} of neighbor confusions across red or blue color lines on the three datasets, \mbox{\num[xx--xx]{fix.u.black.mean.phrase}\%} of neighbor confusions across black lines, and \mbox{\num[xx--xx]{fix.u.other.mean.phrase}\%} of other errors (where the predicted color belongs to no touching neighbor).
The correction rate is highest for color-line confusions in all \num[xx]{fix.runs} runs (edge-level analysis in the supplement).
On the six matchers it supports, PeCA corrects \mbox{\num[xx--xx]{fix.six.p.cline.phrase}\%} of color-line confusions (vs.\ \mbox{\num[xx--xx]{fix.six.u.cline.phrase}\%} for \method) and, in all \num[xx]{sup.fix.new.runs} runs, turns \mbox{\num[x.x]{sup.fix.new.ratio.min}--\num[x.x]{sup.fix.new.ratio.max}$\times$} as many initially correct regions wrong as \method (supplement).

\paragraph{\rev{Line types.}}
Merging the four line types (i.e., using one combined neighbor-color distribution) lowers Acc in every configuration, by up to \num{abl.typed.tab.max} points in \cref{tab:ablation} and by up to \num{abl.typed.u.max} points for the existing matchers (supplement).

\paragraph{\rev{Temporal links and neighbor colors.}}
\method adds temporal links and neighbor colors to direct matching.
Each component alone improves over direct matching (especially neighbor colors), and combining both performs best in every column of \cref{tab:ablation}.
Accuracy rises over the first two rounds and changes by less than \num[x.x]{abl.round.tol} points thereafter (\cref{fig:dist}b).

\begin{figure*}[t]
\centering
\credited{\creditPOT}{\includegraphics[scale=1.12,trim={16.5pt 0 0 0},clip]{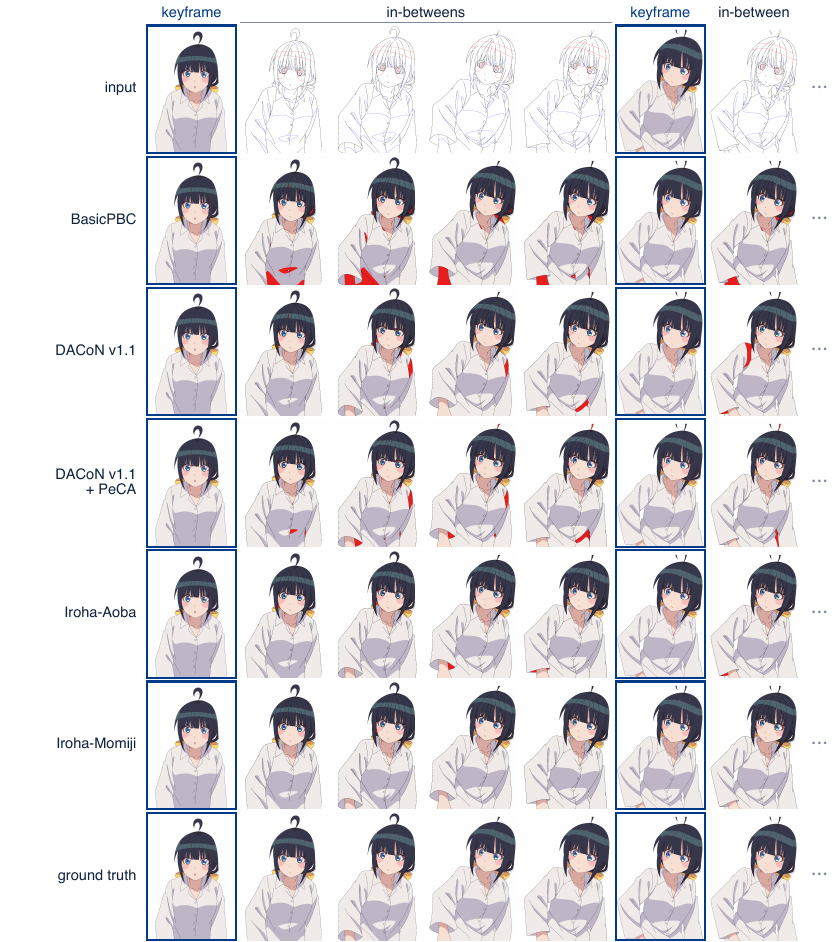}}
\caption{\textbf{Qualitative comparison on a \Prod sequence} (\Kall).
Columns: seven consecutive frames of a cut, with two reference frames (framed) and five in-betweens (the cut continues to the right).
Rows: input, three baselines, \oursD, \oursF, and ground truth.
Miscolored regions are shown in red (details in the supplement).}
\label{fig:qual}
\end{figure*}

\subsection{\texorpdfstring{\rev{RQ3: Do our region matchers help?}}{RQ3: Do our region matchers help?}}
\label{sec:exp-ft}

\paragraph{\oursDh.}
\oursD has seen no colorization data, yet it exceeds every existing matcher used alone and every X\,+\,PeCA in \num[all xx]{bb.ma.prior.phrase} dataset--protocol pairs.
On \Prod, which no existing matcher was trained on, \oursDh alone outperforms DACoN\,v1.1 under \num[all four]{bb.ma.dir.prod.phrase} protocols (\num{prod.kall.none.D}\% vs.\ \num{prod.kall.dacon11.B}\% under \Kall).

\paragraph{\oursFh.}
Used alone, \oursFh exceeds DACoN\,v1.1 in \num[all xx]{bb.mb.dir.dacon.phrase} pairs, by \mbox{\num[x.x]{bb.mb.dir.dacon.min}--\num[x.x]{bb.mb.dir.dacon.max}} points.
\oursF achieves the best accuracy in \num[all xx]{bb.mb.best.phrase}, reaching \num{real.kall.none.TF3}\% on \Real, \num{char.kall.none.TF3}\% on \Char, and \num{prod.kall.none.TF3}\% on \Prod under \Kall (\cref{tab:main}), surpassing \oursD by up to \num[x.x]{bb.mb.ma.max} points.
Under \Kall, \oursF gains \mbox{\num[x.x]{bb.mb.k1all.min}--\num[x.x]{bb.mb.k1all.max}} points over \Kone and \mbox{\num[x.x]{bb.mb.k2all.min}--\num[x.x]{bb.mb.k2all.max}} points over \Ktwo, and even exceeds every existing matcher used alone under the denser \Adj protocol by \mbox{\num[x.x]{bb.mb.adj.min}--\num[x.x]{bb.mb.adj.max}} points.

\paragraph{Same backbone, same data.}
To compare with DACoN on the same backbone, we train our recipe on DACoN's DINOv2 ViT-L/14 (\cref{tab:main}; all twelve settings in the supplement).
It exceeds DACoN\,v1.1 in \num[all xx]{bb.v2.dacon.dir.phrase} pairs, by \mbox{\num[x.x]{bb.v2.dacon.dir.min}--\num[x.x]{bb.v2.dacon.dir.max}} points in direct matching and by \mbox{\num[x.x]{bb.v2.dacon.upd.min}--\num[x.x]{bb.v2.dacon.upd.max}} points with \method.

\paragraph{Fine-tuning and transfer.}
On DINOv3, adding the third view without LoRA brings only +\num{ft.view3.real}/\num{ft.view3.char} points on \Real/\Char after refinement, whereas LoRA fine-tuning (\oursFh) brings +\num[x.xx]{ft.char3.real}/\num[x.xx]{ft.char3.char} (supplement).
On \Prod (hand-drawn, unlike the 3D-rendered training frames), fine-tuning on PaintBucket-Character alone still improves the refined result by \num[x.xx]{ft.char3.prod} points (supplement).
Studios can also include colored frames from earlier titles in training for further gains (supplement).

\subsection{Qualitative results and limitations}
\label{sec:exp-limits}

In \cref{fig:qual}, BasicPBC miscolors parts of the sleeve and lower shirt in every in-between, DACoN\,v1.1 miscolors parts of the shirt in four of the five, and PeCA additionally miscolors the hair strand on top of the head. With \oursD and \oursF, these errors disappear almost entirely, and \oursF colors the last two in-betweens without a single wrong region.

\paragraph{Limitations.}
\emph{(i)} Colors absent from the cut's references cannot be produced (\num[x]{lim3.uncovered}\% of \oursF's errors on \Prod under \Kall), and \emph{(ii)} tiny regions of at most ten pixels account for \num[xx]{lim3.small}\% of its errors.

\section{Conclusion}
\label{sec:conclusion}

\rev{Existing} region matchers for paint-bucket colorization decide every region \rev{independently}, and most of their errors are confusions with a touching region, often across a color line.
\method reads the \rev{local} structure that resolves them from the line art: which regions touch, through which type of line, and which persist over time.
It needs no training and improves eight matchers on three datasets under four reference protocols.
The proposed \rev{region matchers} take it further: \oursD, with a frozen DINOv3 that has seen no colorization data, exceeds every existing matcher used alone, and \oursF, with a LoRA-adapted one trained with the \rev{region-matching loss}, gives the best results.
\method takes all painted keyframes of a sequence at once and so fits a workflow of hand-painted keyframes, colored in-betweens and a final check.
\rev{What remains---tiny regions of a few pixels and colors absent from the references---calls for finer-grained matching and knowledge beyond the cut, such as character color design sheets.}

\section*{LLM Usage Statement}
\label{sec:llm}

All research ideas, algorithmic designs, and experimental analyses in this paper were developed by the authors. Claude Code, OpenAI Codex, and Google Gemini were used as assistive tools for code implementation, scripting, and English language editing. The authors manually verified all code, metrics, experimental results, and literature citations, and the manuscript underwent multiple rounds of human reading, rewriting, and revision. The authors take full responsibility for the paper; no LLM was used to generate or alter experimental data.

{\small
\bibliographystyle{\bibstylename}
\bibliography{refs}
}

\clearpage
\let\IrohaOldSection\section\renewcommand{\section}{\FloatBarrier\IrohaOldSection}
\setlength{\textfloatsep}{12pt plus 2pt minus 4pt}\setlength{\floatsep}{10pt plus 2pt minus 2pt}
\onecolumn

\appendix
\setcounter{figure}{0}\setcounter{table}{0}
\renewcommand{\thefigure}{S\arabic{figure}}\renewcommand{\thetable}{S\arabic{table}}
\setcounter{equation}{0}\renewcommand{\theequation}{S\arabic{equation}}\providecommand{\theHequation}{}\renewcommand{\theHequation}{S\arabic{equation}}   %
\setcounter{algorithm}{0}\renewcommand{\thealgorithm}{S\arabic{algorithm}}\providecommand{\theHalgorithm}{}\renewcommand{\theHalgorithm}{S\arabic{algorithm}}
\begin{center}{\Large\bfseries \method: Supplementary Material}\end{center}
\vspace{4pt}

\paragraph{Code and weights.}
Our code and the trained weights of \oursFh (\texttt{checkpoints/momiji\_lora.pt}) are available at \url{https://github.com/Akisui/IrohaPBC}. Its README gives the commands that reproduce the cells of the eight matchers, \oursDh, \oursFh (DINOv3), PeCA and \method in the \Real and \Char columns of \cref{tab:main}\ and in \cref{tab:full-real,tab:full-char}.

\paragraph{Contents.} This supplement expands on Secs.~3 and 4 of the main paper.
\providecommand{\supcref}[1]{\begingroup\edef\supcreflist{#1}\expandafter\cref\expandafter{\supcreflist}\endgroup}%
\begin{itemize}\renewcommand{\crefrangeconjunction}{--}%
\item \textbf{\ref{sup:data}.\ Datasets, protocols and metrics} (\cref{sec:exp-setup}): \cref{fig:protocols}, \supcref{tab:stats}.
\item \textbf{\ref{sup:impl}.\ Implementation details of \method and \oursDh} (Secs.~\ref{sec:setup}--\ref{sec:ma}): \supcref{tab:sens,tab:configs}, \cref{eq:views}.
\item \textbf{\ref{sup:ft}.\ Architecture and training of \oursFh} (\cref{sec:ft}): \cref{eq:pool,eq:weight,eq:supcon}.
\item \textbf{\ref{sup:full}.\ Comparisons across matchers, protocols and run time} (\cref{sec:exp-plug}): \cref{fig:plug}, \supcref{tab:metrics,tab:full-real,tab:full-char,tab:full-prod,tab:protocols,tab:prod2,tab:sparse,tab:dist,tab:time}.
\item \textbf{\ref{sup:analysis}.\ Line-type ablations and error analysis} (\cref{sec:exp-ablation}): \supcref{tab:typed,tab:fix,tab:anatomy,tab:size}, \cref{fig:linepair}.
\item \textbf{\ref{sup:transfer}.\ Matcher ablations and transfer} (\cref{sec:exp-ft}): \cref{tab:views,tab:ourmatchers,tab:ftfull,tab:ftprod}.
\item \textbf{\ref{sup:qual}.\ Qualitative figures} (\cref{sec:exp-limits}): drawing of \cref{fig:teaser,fig:qual}, \supcref{fig:qual-suppl,fig:qual-suppl-b,fig:qual-more-a,fig:qual-more-d,fig:qual-more-e,fig:qual-p2,fig:qual-p2b}.
\end{itemize}

\section{Datasets, protocols and metrics}
\label{sup:data}

\begin{figure*}[h]
\centering
\includegraphics{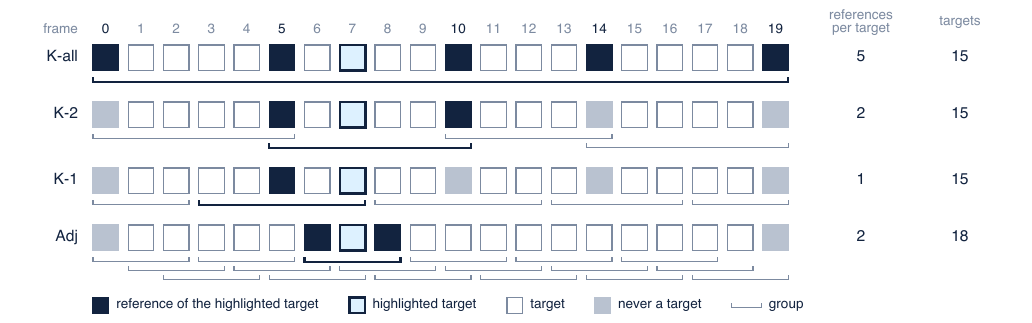}
\caption{\textbf{The four reference protocols on a clip of 20 frames} (keyframes: frames 0, 5, 10, 14 and 19).
Each row shows which frames one target (frame 7, outlined) receives as references (dark squares) and the \rev{groups} of the protocol (brackets; dark: the group of this target).
Gray squares are frames that are never targets: the other keyframes under \Kone and \Ktwo, and the first and the last frame under \Adj, where each interior frame is a target in turn and its two neighbors are its references.}
\label{fig:protocols}
\end{figure*}

\paragraph{Protocols.}
The keyframe protocols \Kone, \Ktwo and \Kall take the references of a target frame from the same keyframes of its clip, and all remaining frames are targets.
For a clip of $n$ frames the keyframes are the frames $\mathrm{round}\bigl(\mathrm{linspace}(0,n-1,k)\bigr)$ with $k=\max(2,\lceil n/4\rceil)$, where halves are rounded to the even integer.
A \rev{group} is the set of frames processed together under a protocol: under \Kall the whole clip, under \Ktwo two consecutive keyframes and the targets between them, under \Kone a keyframe and the targets that are nearer to it than to any other keyframe (the earlier keyframe in a tie), and under \Adj a target and its two neighboring frames.
\Cref{fig:protocols} shows the groups for a clip of 20 frames: the three keyframe protocols have the same 15 targets, and under \Adj every frame except the first and the last is a target, 18 in all.

\paragraph{Production data.}
\Prod consists of 83 sequences from 66 cuts of a hand-drawn production title. A sequence is one layer of a cut, and the ground truth is the studio's final paint.

\paragraph{Statistics.}
\Cref{tab:stats} describes the three test sets as our pipeline reads them.
Lines that are not black carry \num{sup.stat.real.con.color}\% of the contact weight on \Real, \num{sup.stat.char.con.color}\% on \Char and \num{sup.stat.prod.con.color}\% on \Prod.

\begin{table}[h]
\centering
\footnotesize
\setlength{\tabcolsep}{4.2pt}
\caption{\textbf{The test sets as our pipeline reads them.} Clips: sequences of frames (for \Prod, the layers of a cut). Targets: target frames under \Kone, \Ktwo and \Kall. Target regions: regions of the target frames without the outer background; per frame: median. Ink: line pixels by type. Contact weight: weight of the contact graph of \cref{sup:impl} by line type, over all frames.}
\label{tab:stats}
\begin{tabular}{@{}l rrr @{\hskip 10pt} rrr @{\hskip 10pt} rrrr @{\hskip 10pt} rrrr@{}}
\toprule
 & & & & \multicolumn{3}{c}{Target regions} & \multicolumn{4}{c}{Ink (\%)} & \multicolumn{4}{c}{Contact weight (\%)} \\
\cmidrule(r{10pt}){5-7}\cmidrule(r{10pt}){8-11}\cmidrule{12-15}
Test set & Clips & Frames & Targets & total & per frame & $\le$\,10\,px (\%) & black & red & blue & other & black & red & blue & other \\
\midrule
\Real & \num{sup.stat.real.clips} & \num{sup.stat.real.frames} & \num{sup.stat.real.targets} & \num{sup.stat.real.regions} & \num{sup.stat.real.regmed} & \num{sup.stat.real.small} & \num{sup.stat.real.ink.black} & \num{sup.stat.real.ink.red} & \num{sup.stat.real.ink.blue} & \num{sup.stat.real.ink.other} & \num{sup.stat.real.con.black} & \num{sup.stat.real.con.red} & \num{sup.stat.real.con.blue} & \num{sup.stat.real.con.other} \\
\Char & \num{sup.stat.char.clips} & \num{sup.stat.char.frames} & \num{sup.stat.char.targets} & \num{sup.stat.char.regions} & \num{sup.stat.char.regmed} & \num{sup.stat.char.small} & \num{sup.stat.char.ink.black} & \num{sup.stat.char.ink.red} & \num{sup.stat.char.ink.blue} & \num{sup.stat.char.ink.other} & \num{sup.stat.char.con.black} & \num{sup.stat.char.con.red} & \num{sup.stat.char.con.blue} & \num{sup.stat.char.con.other} \\
\Prod & \num{sup.stat.prod.clips} & \num{sup.stat.prod.frames} & \num{sup.stat.prod.targets} & \num{sup.stat.prod.regions} & \num{sup.stat.prod.regmed} & \num{sup.stat.prod.small} & \num{sup.stat.prod.ink.black} & \num{sup.stat.prod.ink.red} & \num{sup.stat.prod.ink.blue} & \num{sup.stat.prod.ink.other} & \num{sup.stat.prod.con.black} & \num{sup.stat.prod.con.red} & \num{sup.stat.prod.con.blue} & \num{sup.stat.prod.con.other} \\
\bottomrule
\end{tabular}
\end{table}

\paragraph{Training, validation and test split.}
\Prod is test-only.
A second hand-drawn production title is split by cut. Its 16 validation cuts (240 frames) are kept apart, and one of them was used to set the four constants of \oursR (\cref{sup:impl}). Its sequences outside the validation cuts form a second production test set, Production-2 (\cref{tab:prod2}).
\oursFh is fine-tuned on the training characters of PaintBucket-Character only, the training set of DACoN, and no model of \cref{tab:main} or \cref{tab:prod2} is trained on the second title.
From each of ten of the twelve training characters of PaintBucket-Character we take nine clips of 20 consecutive frames, whose first frames are evenly spaced over the frames of the character, 1{,}800 frames in all. Two further characters of the training split are held out for selecting the checkpoint.
A content-level check (hashing line art and paint) found no frame shared between the training data of the models of \cref{tab:main} and any test set, and none between Production-2 and the validation cuts of the second title.

\paragraph{Metrics.}
In paint-bucket colorization, one fill assigns a flat color to an entire enclosed region regardless of its pixel area (\cref{sec:intro}).
Region accuracy therefore measures the share of target regions that need no manual re-filling, and the miscolored regions count the regions left to correct in the final check (\cref{sec:conclusion}).
Pixel-level metrics instead weight each region by its area.
The paper reports region accuracy pooled over the target regions of a test set, without the one region per frame outside the character, so that every region has the same weight on the three datasets.
The PaintBucket benchmark~\cite{dai2024learning} computes the accuracy of each target frame, counts the area outside the character as one region, and averages over the frames.
\Cref{tab:metrics,tab:sparse} use the benchmark's definition.

\section{Implementation details of \texorpdfstring{\method\ and \oursDh}{Iroha and Aoba}}
\label{sup:impl}

\paragraph{Line types.}
Paint-bucket line art is drawn without anti-aliasing in preset RGB colors so that enclosed regions have clean boundaries~\cite{dai2024learning}.
A pixel of the line image is ink when its alpha is positive, and its type is read directly from its RGB value: black $(0,0,0)$, red $(255,0,0)$, blue $(0,0,255)$, and \emph{other} for any remaining ink color.
The rule is the same on all test sets.
The type \emph{other} makes up \num{sup.stat.real.ink.other}\%, \num{sup.stat.char.ink.other}\% and \num{sup.stat.prod.ink.other}\% of the ink on \Real, \Char and \Prod\ (\cref{tab:stats}), consisting mainly of additional preset line colors such as pure green $(0,255,0)$ and dark red $(128,0,0)$.

\paragraph{\rev{Line-typed neighborhood context.}}
\rev{The neighborhood context of \cref{sec:contacts} is computed for all regions of a frame at once and stored as a graph: an edge joins two regions that share a boundary and carries one weight $W^\ell_{ik}$ per line type.
We call it the contact graph.}
Let $r(p)$ be the region of pixel $p$ after assigning each line pixel to its nearest region (Euclidean distance transform, with ties following the transform's choice).
For every horizontally or vertically adjacent pixel pair $(p,q)$ with $r(p)\neq r(q)$ and at least one line pixel, one unit of weight is added to the pair of regions $\{r(p),r(q)\}$ and divided equally among the line types of the line pixels in $\{p,q\}$.
The region outside the character, which is not evaluated, still acts as a seed of the distance transform, so leaving it out of the contact graph never merges its neighbors.
The maximum in \cref{eq:contact} matters only for a region whose contact of type $\ell$ is below one unit: its row is not scaled up, and a row without contact stays zero. Every other row sums to one.

\paragraph{Constants of the \rev{refinement}.}
The \rev{refinement} has four constants.
The temperature $\tau$ sets how a difference in similarity becomes a difference in probability: with $\tau=0.05$, an advantage of 0.05 in cosine similarity multiplies the odds of one color against another by $e$.
The two added terms are bounded on the same scale.
The similarity of the neighbor colors of two regions (\cref{eq:star}) lies in $[0,1]$, so this term changes the score of a color by at most $\lambda_s=0.5$ in units of similarity. The temporal term is a probability, so it changes the score by at most $\lambda_t\tau=0.1$.
Each term adds its own evidence to the score of a color in \cref{eq:update}. Appearance gives the region-matching score. The neighbor colors separate reference regions that look alike by the colors around them. The temporal links add the colors of linked regions in adjacent frames.
With $R=5$ rounds, the first round yields \num[xx]{abl.round1.share.min}--\num[xx]{abl.round1.share.max}\% of the gain, and the accuracy changes by less than \num[x.x]{abl.round.tol} points after round \num[x]{abl.round.flat} (\cref{fig:dist}b).

The four values were set on one validation cut of the second production title, outside all test sets, and are shared by all matchers, datasets and protocols.
With them the \rev{refinement} improves the matcher in \num[all xx]{pp.wins.phrase} settings (\cref{sec:exp-plug}).

\paragraph{Sensitivity to the constants.}
\Cref{tab:sens} starts from these four values and changes one constant at a time, for \oursD under \Ktwo.
The accuracy is most sensitive to $\lambda_s$: halving it lowers the accuracy by \num[x.xx]{sup.sens.ls.lo.min}--\num[x.xx]{sup.sens.ls.lo.max} points on the three sets, in line with \cref{tab:ablation}, where the neighbor colors are the larger of the two terms.
Every other change of $\tau$, $\lambda_s$ or $\lambda_t$ moves it by at most \num[x.xx]{sup.sens.max.rest} points, and three or ten rounds instead of five by at most \num[x.xx]{sup.sens.max.r} points.

\begin{table}[h]
\centering
\footnotesize
\setlength{\tabcolsep}{9pt}
\caption{\textbf{Sensitivity to the constants of the refinement} (region accuracy, \%; \Ktwo). The refinement runs on \oursDh. The top row uses the values of \cref{sec:update}, $(R,\tau,\lambda_s,\lambda_t)=(5,0.05,0.5,2)$. Each further row changes one constant and keeps the other three fixed.}
\label{tab:sens}
\begin{tabular*}{0.84\linewidth}{@{}l@{\extracolsep{\fill}} ccc@{}}
\toprule
One constant changed & \Real & \Char & \Prod \\
\midrule
$\tau=0.05$,\; $\lambda_s=0.5$,\; $\lambda_t=2$,\; $R=5$ \;(as in the paper) & \num{sup.sens.real.def} & \num{sup.sens.char.def} & \num{sup.sens.prod.def} \\
\addlinespace[2pt]
$\tau=0.025$ & \num{sup.sens.real.tau.lo} & \num{sup.sens.char.tau.lo} & \num{sup.sens.prod.tau.lo} \\
$\tau=0.1$ & \num{sup.sens.real.tau.hi} & \num{sup.sens.char.tau.hi} & \num{sup.sens.prod.tau.hi} \\
\addlinespace[2pt]
$\lambda_s=0.25$ & \num{sup.sens.real.ls.lo} & \num{sup.sens.char.ls.lo} & \num{sup.sens.prod.ls.lo} \\
$\lambda_s=1$ & \num{sup.sens.real.ls.hi} & \num{sup.sens.char.ls.hi} & \num{sup.sens.prod.ls.hi} \\
\addlinespace[2pt]
$\lambda_t=1$ & \num{sup.sens.real.lt.lo} & \num{sup.sens.char.lt.lo} & \num{sup.sens.prod.lt.lo} \\
$\lambda_t=4$ & \num{sup.sens.real.lt.hi} & \num{sup.sens.char.lt.hi} & \num{sup.sens.prod.lt.hi} \\
\addlinespace[2pt]
$R=3$ & \num{sup.sens.real.r.lo} & \num{sup.sens.char.r.lo} & \num{sup.sens.prod.r.lo} \\
$R=10$ & \num{sup.sens.real.r.hi} & \num{sup.sens.char.r.hi} & \num{sup.sens.prod.r.hi} \\
\bottomrule
\end{tabular*}
\end{table}

\paragraph{\rev{Whole-image and crop views.}}
Both views use DINOv3 ViT-L/16 and take the output of the 18th of its 24 blocks.
The feature of a region is the average of the tokens weighted by $\rho_{it}$, the fraction of region $i$ that lies on patch $t$, with $\sum_t\rho_{it}=1$.
\rev{Whole-image view}: the line-art frame on a white background is up-sampled by a factor of 1.5 with bicubic interpolation and padded with white to a multiple of the patch size. The tokens are averaged over each region mask.
\rev{Crop view}: a square window centered on the bounding box of the region is cropped, with a side of twice the longer side of the box and at least 48 pixels. The region is filled with a flat gray, line pixels keep their ink color and everything else is white. The crop is resized to $448\times448$ and the tokens are averaged over the region mask.
The \rev{whole-image} view places a region in the context of the whole frame, and the up-sampling gives it 2.25 times as many tokens.
The \rev{crop} view shows the lines around a region at a scale set by the region itself, so that a small region is described at the full resolution of the encoder.
These settings are the same in all experiments.

\paragraph{Combining the views.}
The views $\bv^1_i,\dots,\bv^M_i$ of region $i$ are combined as
\begin{equation}
\mathrm{F}(\bv^1_i,\dots,\bv^M_i)=\rev{\mathrm{normalize}}\Bigl(\mathrm{Z}_R\bigl(\rev{\mathrm{normalize}}\bigl([\rev{\mathrm{normalize}}(\bv^1_i);\dots;\rev{\mathrm{normalize}}(\bv^M_i)]\bigr)\bigr)\Bigr),
\label{eq:views}
\end{equation}
where \rev{$\mathrm{normalize}$ scales a vector to unit length and} $[\,\cdot\,;\cdot\,]$ concatenates.
$\mathrm{Z}_R$ subtracts the per-coordinate mean over the reference regions of the group and divides by the per-coordinate standard deviation, floored at the larger of its 10th percentile over coordinates and $10^{-5}$.
\Cref{tab:configs} lists the features of the configurations.
For \oursR the appearance term uses the raw cosine similarity of the matcher's features $\bx_i$, so that round zero is the matcher's decision. For an existing matcher X, the temporal links of \cref{eq:pairs} use $\boldsymbol{\psi}_i=\mathrm{F}(\bx_i)$. For \oursDh and \oursFh, $\bx_i$ is already the fused feature of \cref{eq:views}, and $\boldsymbol{\psi}_i=\bx_i$.

Mutual nearest neighbors give a region at most one link to each neighboring frame.

\begin{table}[h]
\centering\small
\caption{\textbf{Features of the configurations}: appearance $\bff_i$ (\cref{eq:baseline}) and temporal links $\boldsymbol{\psi}_i$ (\cref{eq:pairs}). $\bx$: existing matcher, $\bg$, $\mathbf{l}$: frozen \rev{whole-image} and crop views, $\bz$: \rev{fine-tuned view}.}
\label{tab:configs}
\begin{tabular}{lll}
\toprule
Configuration & Appearance $\bff_i$ & Temporal links $\boldsymbol{\psi}_i$ \\
\midrule
X\,+\,\oursR & \rev{$\mathrm{normalize}(\bx_i)$} & \rev{$\mathrm{F}(\bx_i)$} \\
\oursD & $\mathrm{F}(\bg_i,\mathbf{l}_i)$ & $\mathrm{F}(\bg_i,\mathbf{l}_i)$ \\
\oursF & $\mathrm{F}(\bg_i,\mathbf{l}_i,\bz_i)$ & $\mathrm{F}(\bg_i,\mathbf{l}_i,\bz_i)$ \\
\bottomrule
\end{tabular}
\end{table}

\section{Architecture and training of \texorpdfstring{\oursFh}{Momiji}}
\label{sup:ft}

\paragraph{Note on naming.}
\mname{Aoba}\aobaicon{} means fresh green leaves and \mname{Momiji}\momijiicon{} means autumn leaves turned red with time, evoking the progression from a frozen matcher to one fine-tuned on painted frames.

\paragraph{\rev{Fine-tuned view.}}
LoRA~\cite{hu2022lora} of rank 16 ($\alpha=32$) is inserted in the attention and MLP projections of all 24 blocks of DINOv3 ViT-L/16, with 6.3\,M trainable parameters, and the pooling head adds 0.5\,M.
The fine-tuned view takes the whole frame at a long side of 1{,}920 pixels and the tokens of the last block.
Let $\boldsymbol{\phi}_t$ be the token of patch $t$ and $\bar{\boldsymbol{\phi}}_i=\sum_t\rho_{it}\boldsymbol{\phi}_t$ the area-weighted average that the frozen views use (\cref{sup:impl}).
The \rev{fine-tuned} view weights the tokens of a region by attention,
\begin{equation}
\alpha_{it}=\softmax_{t:\,\rho_{it}>0}\Bigl(\frac{(\Theta_q\bar{\boldsymbol{\phi}}_i)^{\top}\Theta_k\boldsymbol{\phi}_t}{\sqrt{d_q}}+\log\rho_{it}\Bigr),\qquad
\bz_i=\rev{\mathrm{normalize}}\Bigl(\textstyle\sum_t\alpha_{it}\boldsymbol{\phi}_t\Bigr),
\label{eq:pool}
\end{equation}
with linear maps $\Theta_q,\Theta_k\in\mathbb{R}^{256\times1024}$ without bias and $d_q=256$.
$\Theta_q$ is initialized to zero, so that training starts from the area-weighted average.

\paragraph{Losses.}
For each query region, the best reference match of each color gives its score $b_i(c)$, and the region-matching loss (\cref{eq:loss}) raises the share $p_i$ of the true color in the weighted matching strength of \cref{eq:strength}.
The weights $w_i(c)$ depend on the touching neighbors of the query region.
Let $\cN_i(c)$ be its touching neighbors of color $c$ in the query frame, $q_{ik}$ the share of the contact between $i$ and $k$ that runs through red or blue lines, and $r_i(c)=\max_{k\in\cN_i(c)}q_{ik}$ the largest of these shares. Then
\begin{equation}
w_i(c)=
\begin{cases}
1, & c=y_i\ \text{or}\ \cN_i(c)=\emptyset,\\
3, & c\neq y_i,\ \cN_i(c)\neq\emptyset,\ r_i(c)<\tfrac12,\\
5, & c\neq y_i,\ \cN_i(c)\neq\emptyset,\ r_i(c)\ge\tfrac12.
\end{cases}
\label{eq:weight}
\end{equation}
The weights are computed from all touching neighbors in the query frame before the regions of a step are sampled.
The shares $q_{ik}$ are read from contact counts by line type that are pre-computed for the training frames: red and blue contacts are added and divided by the contact of all types.
The loss is computed for the query regions whose color occurs in the other frame.
A matching direction is used only if its reference frame holds at least two colors, the loss averages over the valid directions, and a training step with no valid direction is skipped.
The supervised contrastive term~\cite{khosla2020supervised} runs over the sampled regions of both frames.
With $\Pi_i$ the other regions that have the color of $i$ and $H$ the regions for which $\Pi_i$ is not empty,
\begin{equation}
\cL_{\text{supcon}}=-\frac{1}{|H|}\sum_{i\in H}\frac{1}{|\Pi_i|}\sum_{j\in\Pi_i}\log\frac{\exp(\bz_i^{\top}\bz_j/\tau_c)}{\sum_{k\neq i}\exp(\bz_i^{\top}\bz_k/\tau_c)},
\label{eq:supcon}
\end{equation}
with $\tau_c=0.1$, and it is zero when $H$ is empty.
The region-matching loss trains only the best-matching reference region of each color. The contrastive term, which compares all regions of the two frames, gives every region a gradient.

\paragraph{Schedule.}
Frame pairs are sampled within a cut at most 19 frames apart, with at most 768 regions per step.
We train for 4{,}000 steps with AdamW~\cite{loshchilov2019decoupled} (learning rate $10^{-4}$, weight decay $0.01$, 200 warm-up steps, cosine decay, with $\tau_m=0.05$ in \cref{eq:strength} and $\tau_c=0.1$ in the contrastive term) and select the checkpoint on two held-out characters of PaintBucket-Character.
With bfloat16 and gradient checkpointing, one training step takes \num[x.x]{sup.train.sstep}\,s on one NVIDIA RTX PRO 6000 Blackwell GPU, with a peak of \num[x.x]{sup.train.peakgb}\,GB of GPU memory.
These settings are shared by all fine-tuning runs of this paper.
A distance of 19 frames is the largest within a 20-frame clip of PaintBucket-Character, so that the pairs include large motion.

\section{Comparisons across matchers, protocols and run time}%
\label{sup:full}\label{sup:peca}

\begin{figure*}[t]
\centering
\includegraphics{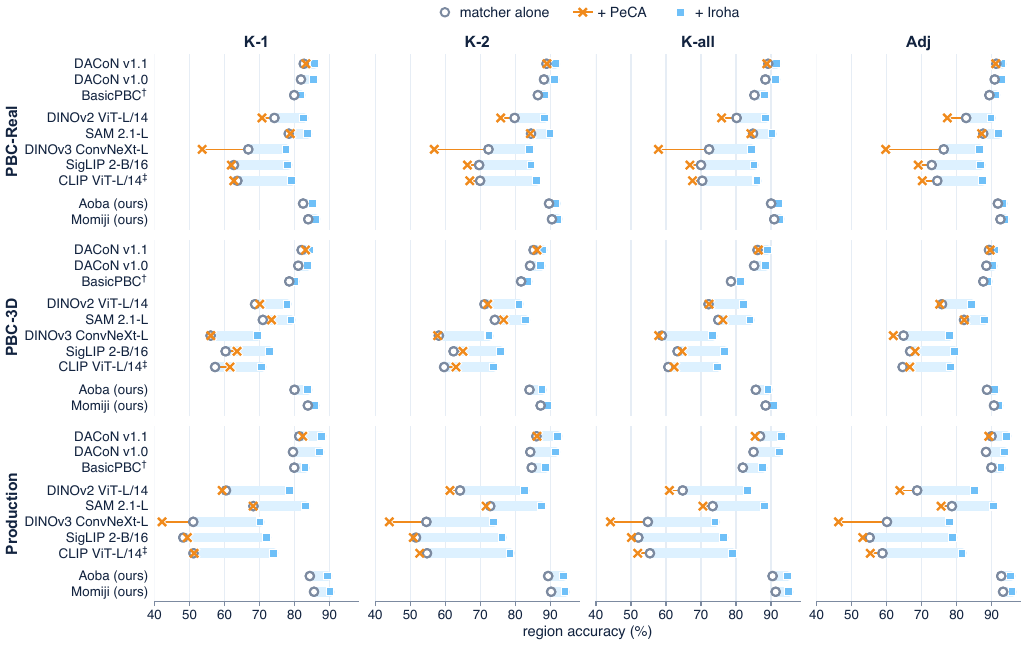}
\caption{\textbf{\rev{\method} on eight matchers, three datasets and four reference protocols.}
Each line of a panel is one matcher, in the order of \cref{tab:main}: open circle, \rev{the matcher alone; cross, with PeCA; square, with \method.
The last two lines are \rev{our region matchers}, whose squares are \oursD and \oursF.}
The PeCA release does not support DACoN v1.0 and BasicPBC. $^{\dagger}$, $^{\ddagger}$: see \cref{tab:main}.}
\label{fig:plug}
\end{figure*}

\paragraph{All settings and benchmark metrics.}
\Cref{fig:plug} shows every setting: three datasets, four protocols, eight matchers and our region matchers.
\Cref{tab:protocols} summarizes the settings by protocol, and \cref{tab:full-real,tab:full-char,tab:full-prod} list them all.{}
BasicPBC warps the colors of each reference to the target with optical flow, and large deformation makes the warped colors hard to align with the target~\cite{dai2024learning}.
Under \Kall a target is also matched to keyframes far from it, and BasicPBC alone is less accurate than under \Ktwo on all three datasets. \method improves it under every protocol.
\Cref{tab:metrics} lists the five metrics of the benchmark~\cite{dai2024learning} under \Kall.

\begin{table}[h]
\centering
\footnotesize
\setlength{\tabcolsep}{3.5pt}
\caption{\textbf{The four reference protocols} (\rev{region accuracy}, \%). \rev{X, +PeCA, +\oursR: mean over the six matchers that PeCA supports. \oursD, \oursF: our region matchers with \method.} \#tgt: target frames; wins: matchers, of eight, that +\oursR improves. Rows of a dataset reuse the same clips. Best of the three means and best of each row in bold.}
\label{tab:protocols}
\begin{tabular}{@{}llr ccc @{\hskip 9pt} cc @{\hskip 9pt} c@{}}
\toprule
 & & & \multicolumn{3}{c}{\rev{Mean of six matchers}} & & & \\
\cmidrule(r{9pt}){4-6}
 & & \#tgt & X & +PeCA & +\oursR & \rev{\oursD} & \rev{\oursF} & wins \\
\midrule
\multirow{4}{*}{\rotatebox{90}{\scriptsize \Real}} & \Kone & 142 & \num{real.k1.mean.B} & \num{real.k1.mean.P} & \best{\num{real.k1.mean.U}} & \num{real.k1.none.F} & \best{\num{real.k1.none.TF3}} & \num[x]{real.k1.wins}/8 \\
 & \Ktwo & 142 & \num{real.k2.mean.B} & \num{real.k2.mean.P} & \best{\num{real.k2.mean.U}} & \num{real.k2.none.F} & \best{\num{real.k2.none.TF3}} & \num[x]{real.k2.wins}/8 \\
 & \Kall & 142 & \num{real.kall.mean.B} & \num{real.kall.mean.P} & \best{\num{real.kall.mean.U}} & \num{real.kall.none.F} & \best{\num{real.kall.none.TF3}} & \num[x]{real.kall.wins}/8 \\
 & \Adj & 160 & \num{real.adj.mean.B} & \num{real.adj.mean.P} & \best{\num{real.adj.mean.U}} & \num{real.adj.none.F} & \best{\num{real.adj.none.TF3}} & \num[x]{real.adj.wins}/8 \\
\midrule
\multirow{4}{*}{\rotatebox{90}{\scriptsize \Char}} & \Kone & 2{,}250 & \num{char.k1.mean.B} & \num{char.k1.mean.P} & \best{\num{char.k1.mean.U}} & \num{char.k1.none.F} & \best{\num{char.k1.none.TF3}} & \num[x]{char.k1.wins}/8 \\
 & \Ktwo & 2{,}250 & \num{char.k2.mean.B} & \num{char.k2.mean.P} & \best{\num{char.k2.mean.U}} & \num{char.k2.none.F} & \best{\num{char.k2.none.TF3}} & \num[x]{char.k2.wins}/8 \\
 & \Kall & 2{,}250 & \num{char.kall.mean.B} & \num{char.kall.mean.P} & \best{\num{char.kall.mean.U}} & \num{char.kall.none.F} & \best{\num{char.kall.none.TF3}} & \num[x]{char.kall.wins}/8 \\
 & \Adj & 2{,}700 & \num{char.adj.mean.B} & \num{char.adj.mean.P} & \best{\num{char.adj.mean.U}} & \num{char.adj.none.F} & \best{\num{char.adj.none.TF3}} & \num[x]{char.adj.wins}/8 \\
\midrule
\multirow{4}{*}{\rotatebox{90}{\scriptsize \Prod}} & \Kone & \rev{797} & \num{prod.k1.mean.B} & \num{prod.k1.mean.P} & \best{\num{prod.k1.mean.U}} & \num{prod.k1.none.F} & \best{\num{prod.k1.none.TF3}} & \num[x]{prod.k1.wins}/8 \\
 & \Ktwo & \rev{797} & \num{prod.k2.mean.B} & \num{prod.k2.mean.P} & \best{\num{prod.k2.mean.U}} & \num{prod.k2.none.F} & \best{\num{prod.k2.none.TF3}} & \num[x]{prod.k2.wins}/8 \\
 & \Kall & \rev{797} & \num{prod.kall.mean.B} & \num{prod.kall.mean.P} & \best{\num{prod.kall.mean.U}} & \num{prod.kall.none.F} & \best{\num{prod.kall.none.TF3}} & \num[x]{prod.kall.wins}/8 \\
 & \Adj & \rev{943} & \num{prod.adj.mean.B} & \num{prod.adj.mean.P} & \best{\num{prod.adj.mean.U}} & \num{prod.adj.none.F} & \best{\num{prod.adj.none.TF3}} & \num[x]{prod.adj.wins}/8 \\
\bottomrule
\end{tabular}
\end{table}
\begin{table}[ht]
\centering
\footnotesize
\setlength{\tabcolsep}{4.6pt}
\caption{\textbf{Complete results on \Real} (region accuracy, \%) \rev{under the four reference protocols. Rows and columns as in \cref{tab:main}: every row is a matcher X, alone, with PeCA and with \method, and the \rev{last three rows are our region matchers}, so that +\oursR is \oursD and \oursF. \rev{Both \oursFh rows are trained on PaintBucket-Character only.} ``--'': not supported by the PeCA release. $^{\dagger}$, $^{\ddagger}$: see \cref{tab:main}. Best of each row and protocol in bold.}}
\label{tab:full-real}
\begin{tabular}{@{}l ccc @{\hskip 12pt} ccc @{\hskip 12pt} ccc @{\hskip 12pt} ccc@{}}
\toprule
 & \multicolumn{3}{c}{\Kone} & \multicolumn{3}{c}{\Ktwo} & \multicolumn{3}{c}{\Kall} & \multicolumn{3}{c}{\Adj} \\
\cmidrule(r{8pt}){2-4}\cmidrule(r{8pt}){5-7}\cmidrule(r{8pt}){8-10}\cmidrule{11-13}
Matcher X & X & +PeCA & +\oursR & X & +PeCA & +\oursR & X & +PeCA & +\oursR & X & +PeCA & +\oursR \\
\midrule
\multicolumn{13}{@{}l}{\emph{Trained for the task}}\\
DACoN v1.1 & \num{real.k1.dacon11.B} & \num{real.k1.dacon11.P} & \best{\num{real.k1.dacon11.U}} & \num{real.k2.dacon11.B} & \num{real.k2.dacon11.P} & \best{\num{real.k2.dacon11.U}} & \num{real.kall.dacon11.B} & \num{real.kall.dacon11.P} & \best{\num{real.kall.dacon11.U}} & \num{real.adj.dacon11.B} & \num{real.adj.dacon11.P} & \best{\num{real.adj.dacon11.U}} \\
DACoN v1.0 & \num{real.k1.dacon10.B} & -- & \best{\num{real.k1.dacon10.U}} & \num{real.k2.dacon10.B} & -- & \best{\num{real.k2.dacon10.U}} & \num{real.kall.dacon10.B} & -- & \best{\num{real.kall.dacon10.U}} & \num{real.adj.dacon10.B} & -- & \best{\num{real.adj.dacon10.U}} \\
BasicPBC$^{\dagger}$ & \num{real.k1.basicpbc.B} & -- & \best{\num{real.k1.basicpbc.U}} & \num{real.k2.basicpbc.B} & -- & \best{\num{real.k2.basicpbc.U}} & \num{real.kall.basicpbc.B} & -- & \best{\num{real.kall.basicpbc.U}} & \num{real.adj.basicpbc.B} & -- & \best{\num{real.adj.basicpbc.U}} \\
\addlinespace[2pt]\multicolumn{13}{@{}l}{\emph{Frozen backbones, mask-pooled region features}}\\
DINOv2 ViT-L/14 & \num{real.k1.dinov2.B} & \num{real.k1.dinov2.P} & \best{\num{real.k1.dinov2.U}} & \num{real.k2.dinov2.B} & \num{real.k2.dinov2.P} & \best{\num{real.k2.dinov2.U}} & \num{real.kall.dinov2.B} & \num{real.kall.dinov2.P} & \best{\num{real.kall.dinov2.U}} & \num{real.adj.dinov2.B} & \num{real.adj.dinov2.P} & \best{\num{real.adj.dinov2.U}} \\
SAM\,2.1-L & \num{real.k1.sam21.B} & \num{real.k1.sam21.P} & \best{\num{real.k1.sam21.U}} & \num{real.k2.sam21.B} & \num{real.k2.sam21.P} & \best{\num{real.k2.sam21.U}} & \num{real.kall.sam21.B} & \num{real.kall.sam21.P} & \best{\num{real.kall.sam21.U}} & \num{real.adj.sam21.B} & \num{real.adj.sam21.P} & \best{\num{real.adj.sam21.U}} \\
DINOv3 ConvNeXt-L & \num{real.k1.convnext.B} & \num{real.k1.convnext.P} & \best{\num{real.k1.convnext.U}} & \num{real.k2.convnext.B} & \num{real.k2.convnext.P} & \best{\num{real.k2.convnext.U}} & \num{real.kall.convnext.B} & \num{real.kall.convnext.P} & \best{\num{real.kall.convnext.U}} & \num{real.adj.convnext.B} & \num{real.adj.convnext.P} & \best{\num{real.adj.convnext.U}} \\
SigLIP\,2-B/16 & \num{real.k1.siglip2.B} & \num{real.k1.siglip2.P} & \best{\num{real.k1.siglip2.U}} & \num{real.k2.siglip2.B} & \num{real.k2.siglip2.P} & \best{\num{real.k2.siglip2.U}} & \num{real.kall.siglip2.B} & \num{real.kall.siglip2.P} & \best{\num{real.kall.siglip2.U}} & \num{real.adj.siglip2.B} & \num{real.adj.siglip2.P} & \best{\num{real.adj.siglip2.U}} \\
CLIP ViT-L/14$^{\ddagger}$ & \num{real.k1.clip.B} & \num{real.k1.clip.P} & \best{\num{real.k1.clip.U}} & \num{real.k2.clip.B} & \num{real.k2.clip.P} & \best{\num{real.k2.clip.U}} & \num{real.kall.clip.B} & \num{real.kall.clip.P} & \best{\num{real.kall.clip.U}} & \num{real.adj.clip.B} & \num{real.adj.clip.P} & \best{\num{real.adj.clip.U}} \\
\midrule
\multicolumn{13}{@{}l}{\emph{Proposed \rev{region matchers}}}\\
\oursDh (frozen DINOv3) & \num{real.k1.none.D} & -- & \best{\num{real.k1.none.F}} & \num{real.k2.none.D} & -- & \best{\num{real.k2.none.F}} & \num{real.kall.none.D} & -- & \best{\num{real.kall.none.F}} & \num{real.adj.none.D} & -- & \best{\num{real.adj.none.F}} \\
\rev{\oursFh (DINOv2 + LoRA)} & \num{real.k1.none.v2T} & -- & \best{\num{real.k1.none.v2TF3}} & \num{real.k2.none.v2T} & -- & \best{\num{real.k2.none.v2TF3}} & \num{real.kall.none.v2T} & -- & \best{\num{real.kall.none.v2TF3}} & \num{real.adj.none.v2T} & -- & \best{\num{real.adj.none.v2TF3}} \\
\oursFh (\rev{DINOv3} + LoRA) & \num{real.k1.none.T} & -- & \best{\num{real.k1.none.TF3}} & \num{real.k2.none.T} & -- & \best{\num{real.k2.none.TF3}} & \num{real.kall.none.T} & -- & \best{\num{real.kall.none.TF3}} & \num{real.adj.none.T} & -- & \best{\num{real.adj.none.TF3}} \\
\bottomrule
\end{tabular}
\end{table}

\begin{table}[ht]
\centering
\footnotesize
\setlength{\tabcolsep}{4.6pt}
\caption{\textbf{Complete results on \Char} (region accuracy, \%) \rev{under the four reference protocols. Rows, columns and symbols as in \cref{tab:full-real}.}}
\label{tab:full-char}
\begin{tabular}{@{}l ccc @{\hskip 12pt} ccc @{\hskip 12pt} ccc @{\hskip 12pt} ccc@{}}
\toprule
 & \multicolumn{3}{c}{\Kone} & \multicolumn{3}{c}{\Ktwo} & \multicolumn{3}{c}{\Kall} & \multicolumn{3}{c}{\Adj} \\
\cmidrule(r{8pt}){2-4}\cmidrule(r{8pt}){5-7}\cmidrule(r{8pt}){8-10}\cmidrule{11-13}
Matcher X & X & +PeCA & +\oursR & X & +PeCA & +\oursR & X & +PeCA & +\oursR & X & +PeCA & +\oursR \\
\midrule
\multicolumn{13}{@{}l}{\emph{Trained for the task}}\\
DACoN v1.1 & \num{char.k1.dacon11.B} & \num{char.k1.dacon11.P} & \best{\num{char.k1.dacon11.U}} & \num{char.k2.dacon11.B} & \num{char.k2.dacon11.P} & \best{\num{char.k2.dacon11.U}} & \num{char.kall.dacon11.B} & \num{char.kall.dacon11.P} & \best{\num{char.kall.dacon11.U}} & \num{char.adj.dacon11.B} & \num{char.adj.dacon11.P} & \best{\num{char.adj.dacon11.U}} \\
DACoN v1.0 & \num{char.k1.dacon10.B} & -- & \best{\num{char.k1.dacon10.U}} & \num{char.k2.dacon10.B} & -- & \best{\num{char.k2.dacon10.U}} & \num{char.kall.dacon10.B} & -- & \best{\num{char.kall.dacon10.U}} & \num{char.adj.dacon10.B} & -- & \best{\num{char.adj.dacon10.U}} \\
BasicPBC$^{\dagger}$ & \num{char.k1.basicpbc.B} & -- & \best{\num{char.k1.basicpbc.U}} & \num{char.k2.basicpbc.B} & -- & \best{\num{char.k2.basicpbc.U}} & \num{char.kall.basicpbc.B} & -- & \best{\num{char.kall.basicpbc.U}} & \num{char.adj.basicpbc.B} & -- & \best{\num{char.adj.basicpbc.U}} \\
\addlinespace[2pt]\multicolumn{13}{@{}l}{\emph{Frozen backbones, mask-pooled region features}}\\
DINOv2 ViT-L/14 & \num{char.k1.dinov2.B} & \num{char.k1.dinov2.P} & \best{\num{char.k1.dinov2.U}} & \num{char.k2.dinov2.B} & \num{char.k2.dinov2.P} & \best{\num{char.k2.dinov2.U}} & \num{char.kall.dinov2.B} & \num{char.kall.dinov2.P} & \best{\num{char.kall.dinov2.U}} & \num{char.adj.dinov2.B} & \num{char.adj.dinov2.P} & \best{\num{char.adj.dinov2.U}} \\
SAM\,2.1-L & \num{char.k1.sam21.B} & \num{char.k1.sam21.P} & \best{\num{char.k1.sam21.U}} & \num{char.k2.sam21.B} & \num{char.k2.sam21.P} & \best{\num{char.k2.sam21.U}} & \num{char.kall.sam21.B} & \num{char.kall.sam21.P} & \best{\num{char.kall.sam21.U}} & \num{char.adj.sam21.B} & \num{char.adj.sam21.P} & \best{\num{char.adj.sam21.U}} \\
DINOv3 ConvNeXt-L & \num{char.k1.convnext.B} & \num{char.k1.convnext.P} & \best{\num{char.k1.convnext.U}} & \num{char.k2.convnext.B} & \num{char.k2.convnext.P} & \best{\num{char.k2.convnext.U}} & \num{char.kall.convnext.B} & \num{char.kall.convnext.P} & \best{\num{char.kall.convnext.U}} & \num{char.adj.convnext.B} & \num{char.adj.convnext.P} & \best{\num{char.adj.convnext.U}} \\
SigLIP\,2-B/16 & \num{char.k1.siglip2.B} & \num{char.k1.siglip2.P} & \best{\num{char.k1.siglip2.U}} & \num{char.k2.siglip2.B} & \num{char.k2.siglip2.P} & \best{\num{char.k2.siglip2.U}} & \num{char.kall.siglip2.B} & \num{char.kall.siglip2.P} & \best{\num{char.kall.siglip2.U}} & \num{char.adj.siglip2.B} & \num{char.adj.siglip2.P} & \best{\num{char.adj.siglip2.U}} \\
CLIP ViT-L/14$^{\ddagger}$ & \num{char.k1.clip.B} & \num{char.k1.clip.P} & \best{\num{char.k1.clip.U}} & \num{char.k2.clip.B} & \num{char.k2.clip.P} & \best{\num{char.k2.clip.U}} & \num{char.kall.clip.B} & \num{char.kall.clip.P} & \best{\num{char.kall.clip.U}} & \num{char.adj.clip.B} & \num{char.adj.clip.P} & \best{\num{char.adj.clip.U}} \\
\midrule
\multicolumn{13}{@{}l}{\emph{Proposed \rev{region matchers}}}\\
\oursDh (frozen DINOv3) & \num{char.k1.none.D} & -- & \best{\num{char.k1.none.F}} & \num{char.k2.none.D} & -- & \best{\num{char.k2.none.F}} & \num{char.kall.none.D} & -- & \best{\num{char.kall.none.F}} & \num{char.adj.none.D} & -- & \best{\num{char.adj.none.F}} \\
\rev{\oursFh (DINOv2 + LoRA)} & \num{char.k1.none.v2T} & -- & \best{\num{char.k1.none.v2TF3}} & \num{char.k2.none.v2T} & -- & \best{\num{char.k2.none.v2TF3}} & \num{char.kall.none.v2T} & -- & \best{\num{char.kall.none.v2TF3}} & \num{char.adj.none.v2T} & -- & \best{\num{char.adj.none.v2TF3}} \\
\oursFh (\rev{DINOv3} + LoRA) & \num{char.k1.none.T} & -- & \best{\num{char.k1.none.TF3}} & \num{char.k2.none.T} & -- & \best{\num{char.k2.none.TF3}} & \num{char.kall.none.T} & -- & \best{\num{char.kall.none.TF3}} & \num{char.adj.none.T} & -- & \best{\num{char.adj.none.TF3}} \\
\bottomrule
\end{tabular}
\end{table}

\begin{table}[ht]
\centering
\footnotesize
\setlength{\tabcolsep}{4.6pt}
\caption{\textbf{Complete results on \Prod} (region accuracy, \%) \rev{under the four reference protocols. Rows, columns and symbols as in \cref{tab:full-real}.}}
\label{tab:full-prod}
\begin{tabular}{@{}l ccc @{\hskip 12pt} ccc @{\hskip 12pt} ccc @{\hskip 12pt} ccc@{}}
\toprule
 & \multicolumn{3}{c}{\Kone} & \multicolumn{3}{c}{\Ktwo} & \multicolumn{3}{c}{\Kall} & \multicolumn{3}{c}{\Adj} \\
\cmidrule(r{8pt}){2-4}\cmidrule(r{8pt}){5-7}\cmidrule(r{8pt}){8-10}\cmidrule{11-13}
Matcher X & X & +PeCA & +\oursR & X & +PeCA & +\oursR & X & +PeCA & +\oursR & X & +PeCA & +\oursR \\
\midrule
\multicolumn{13}{@{}l}{\emph{Trained for the task}}\\
DACoN v1.1 & \num{prod.k1.dacon11.B} & \num{prod.k1.dacon11.P} & \best{\num{prod.k1.dacon11.U}} & \num{prod.k2.dacon11.B} & \num{prod.k2.dacon11.P} & \best{\num{prod.k2.dacon11.U}} & \num{prod.kall.dacon11.B} & \num{prod.kall.dacon11.P} & \best{\num{prod.kall.dacon11.U}} & \num{prod.adj.dacon11.B} & \num{prod.adj.dacon11.P} & \best{\num{prod.adj.dacon11.U}} \\
DACoN v1.0 & \num{prod.k1.dacon10.B} & -- & \best{\num{prod.k1.dacon10.U}} & \num{prod.k2.dacon10.B} & -- & \best{\num{prod.k2.dacon10.U}} & \num{prod.kall.dacon10.B} & -- & \best{\num{prod.kall.dacon10.U}} & \num{prod.adj.dacon10.B} & -- & \best{\num{prod.adj.dacon10.U}} \\
BasicPBC$^{\dagger}$ & \num{prod.k1.basicpbc.B} & -- & \best{\num{prod.k1.basicpbc.U}} & \num{prod.k2.basicpbc.B} & -- & \best{\num{prod.k2.basicpbc.U}} & \num{prod.kall.basicpbc.B} & -- & \best{\num{prod.kall.basicpbc.U}} & \num{prod.adj.basicpbc.B} & -- & \best{\num{prod.adj.basicpbc.U}} \\
\addlinespace[2pt]\multicolumn{13}{@{}l}{\emph{Frozen backbones, mask-pooled region features}}\\
DINOv2 ViT-L/14 & \num{prod.k1.dinov2.B} & \num{prod.k1.dinov2.P} & \best{\num{prod.k1.dinov2.U}} & \num{prod.k2.dinov2.B} & \num{prod.k2.dinov2.P} & \best{\num{prod.k2.dinov2.U}} & \num{prod.kall.dinov2.B} & \num{prod.kall.dinov2.P} & \best{\num{prod.kall.dinov2.U}} & \num{prod.adj.dinov2.B} & \num{prod.adj.dinov2.P} & \best{\num{prod.adj.dinov2.U}} \\
SAM\,2.1-L & \num{prod.k1.sam21.B} & \num{prod.k1.sam21.P} & \best{\num{prod.k1.sam21.U}} & \num{prod.k2.sam21.B} & \num{prod.k2.sam21.P} & \best{\num{prod.k2.sam21.U}} & \num{prod.kall.sam21.B} & \num{prod.kall.sam21.P} & \best{\num{prod.kall.sam21.U}} & \num{prod.adj.sam21.B} & \num{prod.adj.sam21.P} & \best{\num{prod.adj.sam21.U}} \\
DINOv3 ConvNeXt-L & \num{prod.k1.convnext.B} & \num{prod.k1.convnext.P} & \best{\num{prod.k1.convnext.U}} & \num{prod.k2.convnext.B} & \num{prod.k2.convnext.P} & \best{\num{prod.k2.convnext.U}} & \num{prod.kall.convnext.B} & \num{prod.kall.convnext.P} & \best{\num{prod.kall.convnext.U}} & \num{prod.adj.convnext.B} & \num{prod.adj.convnext.P} & \best{\num{prod.adj.convnext.U}} \\
SigLIP\,2-B/16 & \num{prod.k1.siglip2.B} & \num{prod.k1.siglip2.P} & \best{\num{prod.k1.siglip2.U}} & \num{prod.k2.siglip2.B} & \num{prod.k2.siglip2.P} & \best{\num{prod.k2.siglip2.U}} & \num{prod.kall.siglip2.B} & \num{prod.kall.siglip2.P} & \best{\num{prod.kall.siglip2.U}} & \num{prod.adj.siglip2.B} & \num{prod.adj.siglip2.P} & \best{\num{prod.adj.siglip2.U}} \\
CLIP ViT-L/14$^{\ddagger}$ & \num{prod.k1.clip.B} & \num{prod.k1.clip.P} & \best{\num{prod.k1.clip.U}} & \num{prod.k2.clip.B} & \num{prod.k2.clip.P} & \best{\num{prod.k2.clip.U}} & \num{prod.kall.clip.B} & \num{prod.kall.clip.P} & \best{\num{prod.kall.clip.U}} & \num{prod.adj.clip.B} & \num{prod.adj.clip.P} & \best{\num{prod.adj.clip.U}} \\
\midrule
\multicolumn{13}{@{}l}{\emph{Proposed \rev{region matchers}}}\\
\oursDh (frozen DINOv3) & \num{prod.k1.none.D} & -- & \best{\num{prod.k1.none.F}} & \num{prod.k2.none.D} & -- & \best{\num{prod.k2.none.F}} & \num{prod.kall.none.D} & -- & \best{\num{prod.kall.none.F}} & \num{prod.adj.none.D} & -- & \best{\num{prod.adj.none.F}} \\
\rev{\oursFh (DINOv2 + LoRA)} & \num{prod.k1.none.v2T} & -- & \best{\num{prod.k1.none.v2TF3}} & \num{prod.k2.none.v2T} & -- & \best{\num{prod.k2.none.v2TF3}} & \num{prod.kall.none.v2T} & -- & \best{\num{prod.kall.none.v2TF3}} & \num{prod.adj.none.v2T} & -- & \best{\num{prod.adj.none.v2TF3}} \\
\oursFh (\rev{DINOv3} + LoRA) & \num{prod.k1.none.T} & -- & \best{\num{prod.k1.none.TF3}} & \num{prod.k2.none.T} & -- & \best{\num{prod.k2.none.TF3}} & \num{prod.kall.none.T} & -- & \best{\num{prod.kall.none.TF3}} & \num{prod.adj.none.T} & -- & \best{\num{prod.adj.none.TF3}} \\
\bottomrule
\end{tabular}
\end{table}
\begin{table}[ht]
\centering
\footnotesize
\setlength{\tabcolsep}{8pt}
\caption{\textbf{Results on Production-2} (region accuracy under \Kall, \%, pooled over all target regions). Production-2 consists of \num[xxx]{p2.all.seqs} sequences of the second production title, all outside its validation split, with \num[x{,}xxx]{p2.all.frames} target frames and \num[xxx{,}xxx]{p2.all.regions} target regions. No model of the table is trained on it. Columns as in \cref{tab:main}. ``--'': not supported by the PeCA release. $^{\dagger}$, $^{\ddagger}$: see \cref{tab:main}. Best of each row in bold.}
\label{tab:prod2}
\begin{tabular}{@{}l ccc@{}}
\toprule
Matcher X & X & +PeCA & +\oursR \\
\midrule
\multicolumn{4}{@{}l}{\emph{Trained for the task}}\\
DACoN v1.1 & \num{p2.all.dacon11.B} & \num{p2.all.dacon11.P} & \best{\num{p2.all.dacon11.U}} \\
DACoN v1.0 & \num{p2.all.dacon10.B} & -- & \best{\num{p2.all.dacon10.U}} \\
BasicPBC$^{\dagger}$ & \num{p2.all.basicpbc.B} & -- & \best{\num{p2.all.basicpbc.U}} \\
\addlinespace[2pt]\multicolumn{4}{@{}l}{\emph{Frozen backbones, mask-pooled region features}}\\
DINOv2 ViT-L/14 & \num{p2.all.dinov2.B} & \num{p2.all.dinov2.P} & \best{\num{p2.all.dinov2.U}} \\
SAM\,2.1-L & \num{p2.all.sam21.B} & \num{p2.all.sam21.P} & \best{\num{p2.all.sam21.U}} \\
DINOv3 ConvNeXt-L & \num{p2.all.convnext.B} & \num{p2.all.convnext.P} & \best{\num{p2.all.convnext.U}} \\
SigLIP\,2-B/16 & \num{p2.all.siglip2.B} & \num{p2.all.siglip2.P} & \best{\num{p2.all.siglip2.U}} \\
CLIP ViT-L/14$^{\ddagger}$ & \num{p2.all.clip.B} & \num{p2.all.clip.P} & \best{\num{p2.all.clip.U}} \\
\midrule
\multicolumn{4}{@{}l}{\emph{Proposed region matchers}}\\
\oursDh & \num{p2.all.aoba.dir} & -- & \best{\num{p2.all.aoba.upd}} \\
\oursFh & \num{p2.all.v3char.dir} & -- & \best{\num{p2.all.v3char.upd}} \\
\bottomrule
\end{tabular}
\end{table}
\begin{table}[p]
\centering
\footnotesize
\setlength{\tabcolsep}{3.2pt}
\caption{\textbf{All metrics of the benchmark under \rev{\Kall}} (\%), as defined by~\cite{dai2024learning}: region accuracy (Acc), region accuracy over the regions above ten pixels (Acc-Thres), pixel accuracy (Pix-Acc), pixel accuracy on the foreground (Pix-F-Acc) and background IoU (Pix-B-MIoU). \rev{Last four rows: \rev{our region matchers}, matched directly by \cref{eq:baseline} and with \method, which gives \oursD and \oursF.} Beyond the one outer background region of a frame, any background region split off or enclosed by the character is matched like the other regions and enters Pix-Acc and Pix-B-MIoU.}
\label{tab:metrics}
\begin{tabular}{@{}ll ccccc @{\hskip 12pt} ccccc@{}}
\toprule
 & & \multicolumn{5}{c}{\Real} & \multicolumn{5}{c}{\Char} \\
\cmidrule(r{8pt}){3-7}\cmidrule{8-12}
Matcher X & Configuration & Acc & Acc-Thres & Pix-Acc & Pix-F-Acc & Pix-B-MIoU & Acc & Acc-Thres & Pix-Acc & Pix-F-Acc & Pix-B-MIoU \\
\midrule
DACoN v1.1 & X & \num{bm.real.kall.dacon11.B} & \num{met.real.dacon11.B.thr} & \num{met.real.dacon11.B.pix} & \num{met.real.dacon11.B.fg} & \num{met.real.dacon11.B.bg} & \num{bm.char.kall.dacon11.B} & \num{met.char.dacon11.B.thr} & \num{met.char.dacon11.B.pix} & \num{met.char.dacon11.B.fg} & \num{met.char.dacon11.B.bg} \\
 & +PeCA & \num{bm.real.kall.dacon11.P} & \num{met.real.dacon11.P.thr} & \num{met.real.dacon11.P.pix} & \num{met.real.dacon11.P.fg} & \num{met.real.dacon11.P.bg} & \num{bm.char.kall.dacon11.P} & \num{met.char.dacon11.P.thr} & \num{met.char.dacon11.P.pix} & \num{met.char.dacon11.P.fg} & \num{met.char.dacon11.P.bg} \\
 & +\oursR & \num{bm.real.kall.dacon11.U} & \num{met.real.dacon11.U.thr} & \num{met.real.dacon11.U.pix} & \num{met.real.dacon11.U.fg} & \num{met.real.dacon11.U.bg} & \num{bm.char.kall.dacon11.U} & \num{met.char.dacon11.U.thr} & \num{met.char.dacon11.U.pix} & \num{met.char.dacon11.U.fg} & \num{met.char.dacon11.U.bg} \\
\addlinespace[2pt]
DACoN v1.0 & X & \num{bm.real.kall.dacon10.B} & \num{met.real.dacon10.B.thr} & \num{met.real.dacon10.B.pix} & \num{met.real.dacon10.B.fg} & \num{met.real.dacon10.B.bg} & \num{bm.char.kall.dacon10.B} & \num{met.char.dacon10.B.thr} & \num{met.char.dacon10.B.pix} & \num{met.char.dacon10.B.fg} & \num{met.char.dacon10.B.bg} \\
 & +\oursR & \num{bm.real.kall.dacon10.U} & \num{met.real.dacon10.U.thr} & \num{met.real.dacon10.U.pix} & \num{met.real.dacon10.U.fg} & \num{met.real.dacon10.U.bg} & \num{bm.char.kall.dacon10.U} & \num{met.char.dacon10.U.thr} & \num{met.char.dacon10.U.pix} & \num{met.char.dacon10.U.fg} & \num{met.char.dacon10.U.bg} \\
\addlinespace[2pt]
BasicPBC & X & \num{bm.real.kall.basicpbc.B} & \num{met.real.basicpbc.B.thr} & \num{met.real.basicpbc.B.pix} & \num{met.real.basicpbc.B.fg} & \num{met.real.basicpbc.B.bg} & \num{bm.char.kall.basicpbc.B} & \num{met.char.basicpbc.B.thr} & \num{met.char.basicpbc.B.pix} & \num{met.char.basicpbc.B.fg} & \num{met.char.basicpbc.B.bg} \\
 & +\oursR & \num{bm.real.kall.basicpbc.U} & \num{met.real.basicpbc.U.thr} & \num{met.real.basicpbc.U.pix} & \num{met.real.basicpbc.U.fg} & \num{met.real.basicpbc.U.bg} & \num{bm.char.kall.basicpbc.U} & \num{met.char.basicpbc.U.thr} & \num{met.char.basicpbc.U.pix} & \num{met.char.basicpbc.U.fg} & \num{met.char.basicpbc.U.bg} \\
\addlinespace[2pt]
DINOv2 ViT-L/14 & X & \num{bm.real.kall.dinov2.B} & \num{met.real.dinov2.B.thr} & \num{met.real.dinov2.B.pix} & \num{met.real.dinov2.B.fg} & \num{met.real.dinov2.B.bg} & \num{bm.char.kall.dinov2.B} & \num{met.char.dinov2.B.thr} & \num{met.char.dinov2.B.pix} & \num{met.char.dinov2.B.fg} & \num{met.char.dinov2.B.bg} \\
 & +PeCA & \num{bm.real.kall.dinov2.P} & \num{met.real.dinov2.P.thr} & \num{met.real.dinov2.P.pix} & \num{met.real.dinov2.P.fg} & \num{met.real.dinov2.P.bg} & \num{bm.char.kall.dinov2.P} & \num{met.char.dinov2.P.thr} & \num{met.char.dinov2.P.pix} & \num{met.char.dinov2.P.fg} & \num{met.char.dinov2.P.bg} \\
 & +\oursR & \num{bm.real.kall.dinov2.U} & \num{met.real.dinov2.U.thr} & \num{met.real.dinov2.U.pix} & \num{met.real.dinov2.U.fg} & \num{met.real.dinov2.U.bg} & \num{bm.char.kall.dinov2.U} & \num{met.char.dinov2.U.thr} & \num{met.char.dinov2.U.pix} & \num{met.char.dinov2.U.fg} & \num{met.char.dinov2.U.bg} \\
\addlinespace[2pt]
SAM\,2.1-L & X & \num{bm.real.kall.sam21.B} & \num{met.real.sam21.B.thr} & \num{met.real.sam21.B.pix} & \num{met.real.sam21.B.fg} & \num{met.real.sam21.B.bg} & \num{bm.char.kall.sam21.B} & \num{met.char.sam21.B.thr} & \num{met.char.sam21.B.pix} & \num{met.char.sam21.B.fg} & \num{met.char.sam21.B.bg} \\
 & +PeCA & \num{bm.real.kall.sam21.P} & \num{met.real.sam21.P.thr} & \num{met.real.sam21.P.pix} & \num{met.real.sam21.P.fg} & \num{met.real.sam21.P.bg} & \num{bm.char.kall.sam21.P} & \num{met.char.sam21.P.thr} & \num{met.char.sam21.P.pix} & \num{met.char.sam21.P.fg} & \num{met.char.sam21.P.bg} \\
 & +\oursR & \num{bm.real.kall.sam21.U} & \num{met.real.sam21.U.thr} & \num{met.real.sam21.U.pix} & \num{met.real.sam21.U.fg} & \num{met.real.sam21.U.bg} & \num{bm.char.kall.sam21.U} & \num{met.char.sam21.U.thr} & \num{met.char.sam21.U.pix} & \num{met.char.sam21.U.fg} & \num{met.char.sam21.U.bg} \\
\addlinespace[2pt]
DINOv3 ConvNeXt-L & X & \num{bm.real.kall.convnext.B} & \num{met.real.convnext.B.thr} & \num{met.real.convnext.B.pix} & \num{met.real.convnext.B.fg} & \num{met.real.convnext.B.bg} & \num{bm.char.kall.convnext.B} & \num{met.char.convnext.B.thr} & \num{met.char.convnext.B.pix} & \num{met.char.convnext.B.fg} & \num{met.char.convnext.B.bg} \\
 & +PeCA & \num{bm.real.kall.convnext.P} & \num{met.real.convnext.P.thr} & \num{met.real.convnext.P.pix} & \num{met.real.convnext.P.fg} & \num{met.real.convnext.P.bg} & \num{bm.char.kall.convnext.P} & \num{met.char.convnext.P.thr} & \num{met.char.convnext.P.pix} & \num{met.char.convnext.P.fg} & \num{met.char.convnext.P.bg} \\
 & +\oursR & \num{bm.real.kall.convnext.U} & \num{met.real.convnext.U.thr} & \num{met.real.convnext.U.pix} & \num{met.real.convnext.U.fg} & \num{met.real.convnext.U.bg} & \num{bm.char.kall.convnext.U} & \num{met.char.convnext.U.thr} & \num{met.char.convnext.U.pix} & \num{met.char.convnext.U.fg} & \num{met.char.convnext.U.bg} \\
\addlinespace[2pt]
SigLIP\,2-B/16 & X & \num{bm.real.kall.siglip2.B} & \num{met.real.siglip2.B.thr} & \num{met.real.siglip2.B.pix} & \num{met.real.siglip2.B.fg} & \num{met.real.siglip2.B.bg} & \num{bm.char.kall.siglip2.B} & \num{met.char.siglip2.B.thr} & \num{met.char.siglip2.B.pix} & \num{met.char.siglip2.B.fg} & \num{met.char.siglip2.B.bg} \\
 & +PeCA & \num{bm.real.kall.siglip2.P} & \num{met.real.siglip2.P.thr} & \num{met.real.siglip2.P.pix} & \num{met.real.siglip2.P.fg} & \num{met.real.siglip2.P.bg} & \num{bm.char.kall.siglip2.P} & \num{met.char.siglip2.P.thr} & \num{met.char.siglip2.P.pix} & \num{met.char.siglip2.P.fg} & \num{met.char.siglip2.P.bg} \\
 & +\oursR & \num{bm.real.kall.siglip2.U} & \num{met.real.siglip2.U.thr} & \num{met.real.siglip2.U.pix} & \num{met.real.siglip2.U.fg} & \num{met.real.siglip2.U.bg} & \num{bm.char.kall.siglip2.U} & \num{met.char.siglip2.U.thr} & \num{met.char.siglip2.U.pix} & \num{met.char.siglip2.U.fg} & \num{met.char.siglip2.U.bg} \\
\addlinespace[2pt]
CLIP ViT-L/14 & X & \num{bm.real.kall.clip.B} & \num{met.real.clip.B.thr} & \num{met.real.clip.B.pix} & \num{met.real.clip.B.fg} & \num{met.real.clip.B.bg} & \num{bm.char.kall.clip.B} & \num{met.char.clip.B.thr} & \num{met.char.clip.B.pix} & \num{met.char.clip.B.fg} & \num{met.char.clip.B.bg} \\
 & +PeCA & \num{bm.real.kall.clip.P} & \num{met.real.clip.P.thr} & \num{met.real.clip.P.pix} & \num{met.real.clip.P.fg} & \num{met.real.clip.P.bg} & \num{bm.char.kall.clip.P} & \num{met.char.clip.P.thr} & \num{met.char.clip.P.pix} & \num{met.char.clip.P.fg} & \num{met.char.clip.P.bg} \\
 & +\oursR & \num{bm.real.kall.clip.U} & \num{met.real.clip.U.thr} & \num{met.real.clip.U.pix} & \num{met.real.clip.U.fg} & \num{met.real.clip.U.bg} & \num{bm.char.kall.clip.U} & \num{met.char.clip.U.thr} & \num{met.char.clip.U.pix} & \num{met.char.clip.U.fg} & \num{met.char.clip.U.bg} \\
\midrule
\oursDh & direct & \num{bm.real.kall.none.D} & \num{met.real.none.D.thr} & \num{met.real.none.D.pix} & \num{met.real.none.D.fg} & \num{met.real.none.D.bg} & \num{bm.char.kall.none.D} & \num{met.char.none.D.thr} & \num{met.char.none.D.pix} & \num{met.char.none.D.fg} & \num{met.char.none.D.bg} \\
 & +\oursR & \num{bm.real.kall.none.F} & \num{met.real.none.F.thr} & \num{met.real.none.F.pix} & \num{met.real.none.F.fg} & \num{met.real.none.F.bg} & \num{bm.char.kall.none.F} & \num{met.char.none.F.thr} & \num{met.char.none.F.pix} & \num{met.char.none.F.fg} & \num{met.char.none.F.bg} \\
\addlinespace[2pt]
\oursFh & direct & \num{bm.real.kall.none.T} & \num{met.real.none.T.thr} & \num{met.real.none.T.pix} & \num{met.real.none.T.fg} & \num{met.real.none.T.bg} & \num{bm.char.kall.none.T} & \num{met.char.none.T.thr} & \num{met.char.none.T.pix} & \num{met.char.none.T.fg} & \num{met.char.none.T.bg} \\
 & +\oursR & \num{bm.real.kall.none.TF3} & \num{met.real.none.TF3.thr} & \num{met.real.none.TF3.pix} & \num{met.real.none.TF3.fg} & \num{met.real.none.TF3.bg} & \num{bm.char.kall.none.TF3} & \num{met.char.none.TF3.thr} & \num{met.char.none.TF3.pix} & \num{met.char.none.TF3.fg} & \num{met.char.none.TF3.bg} \\
\bottomrule
\end{tabular}
\end{table}

\paragraph{A second production title.}
\Cref{tab:prod2} evaluates the eight existing matchers, \oursDh and \oursFh (DINOv3) under \Kall on Production-2: every sequence of the second hand-drawn production title outside its validation cuts (\cref{sup:data}), except one sequence on which PeCA and DACoN exceed the GPU memory.
This sequence is left out for every method, so that all methods are evaluated on the same \num[xxx]{p2.all.seqs} sequences, with \num[x{,}xxx]{p2.all.frames} target frames and \num[xxx{,}xxx]{p2.all.regions} target regions.
\method improves each of the \num[xx]{p2.wins} existing matchers, by \num{p2.gain.min}--\num{p2.gain.max} points. PeCA lowers the accuracy of each of the \num[six]{p2.peca.n} matchers that it supports.
In direct matching, \oursDh and \oursFh both exceed DACoN\,v1.1.
\oursF reaches \num{p2.all.v3char.upd}\%, \num{p2.top.margin} points higher than DACoN\,v1.1 alone, the best existing matcher.

\paragraph{Configuration.}
For the six matchers that the PeCA release supports, we use the released PeCA pipeline for direct matching (X alone) and enable its three refinement modules for X\,+\,PeCA, with the method configuration of the release: 31 transformed views of the references are added to the reference set, color probabilities are aggregated over the 64 most similar reference regions at a temperature of 0.05, and the fusion across frames makes one bidirectional sweep with the cycle-consistency gate.
The release leaves the random seed unset. We fix it to 0, and every PeCA result is a single run.
Our evaluation script differs from the same-video evaluation script of the release in the grouping of the frames into references and targets, which follows the protocols of \cref{sup:data}, and in that it stores the region features and the output of every frame.

\paragraph{First-frame protocol.}
\Cref{tab:sparse} gives the results on PeCA's own first-frame protocol on \Real.
On the same extracted features, X alone and X\,+\,PeCA are computed by PeCA's released code and \rev{the +\oursR column} by our pipeline.
For the two backbones that were also run with the unmodified release, the two pipelines agree to within \num{sup.repro.runner.maxdiff} points.
Compared with the values reported in the PeCA paper, the gain of PeCA differs by at most \num{peca.repro.maxdiff} points. X alone is within \num{sup.repro.paper.x.dacon11} points of the paper for DACoN\,v1.1 and \num{sup.repro.paper.x.sam21} points higher for SAM\,2.1. The unmodified release gives nearly the same value for SAM\,2.1 (\num{peca.runner.ff.real.sam21.B}\%).

\begin{table}[h]
\centering
\footnotesize
\setlength{\tabcolsep}{5pt}
\caption{\textbf{The first-frame protocol of PeCA on \Real} (region accuracy, \%; 180 targets): only the first frame of a clip is \rev{a reference}. Left: all methods on the same extracted features; X and X\,+\,PeCA are computed by PeCA's released code. Middle: the released code run unmodified, with its own features. Right: values of the PeCA paper. ``--'': not reported in~\cite{lin2026peca} (right) or not run with the unmodified release (middle). Left: best of each row in bold.}
\label{tab:sparse}
\begin{tabular}{@{}l ccc @{\hskip 12pt} cc @{\hskip 12pt} cc@{}}
\toprule
 & \multicolumn{3}{c}{Same extracted features} & \multicolumn{2}{c}{Unmodified release} & \multicolumn{2}{c}{Reported~\cite{lin2026peca}} \\
\cmidrule(lr){2-4}\cmidrule(lr){5-6}\cmidrule(l){7-8}
Matcher X & X & +PeCA & +\oursR & X & +PeCA & X & +PeCA \\
\midrule
DACoN v1.1 & \num{real.ff.dacon11.B} & \num{real.ff.dacon11.P} & \best{\num{real.ff.dacon11.U}} & -- & -- & \num{peca.paper.ff.real.dacon11.B} & \num{peca.paper.ff.real.dacon11.P} \\
DINOv2 ViT-L/14 & \num{real.ff.dinov2.B} & \num{real.ff.dinov2.P} & \best{\num{real.ff.dinov2.U}} & \num{peca.runner.ff.real.dinov2.B} & \num{peca.runner.ff.real.dinov2.P} & -- & -- \\
SAM\,2.1-L & \num{real.ff.sam21.B} & \num{real.ff.sam21.P} & \best{\num{real.ff.sam21.U}} & \num{peca.runner.ff.real.sam21.B} & \num{peca.runner.ff.real.sam21.P} & \num{peca.paper.ff.real.sam21.B} & \num{peca.paper.ff.real.sam21.P} \\
DINOv3 ConvNeXt-L & \num{real.ff.convnext.B} & \num{real.ff.convnext.P} & \best{\num{real.ff.convnext.U}} & -- & -- & -- & -- \\
SigLIP\,2-B/16 & \num{real.ff.siglip2.B} & \num{real.ff.siglip2.P} & \best{\num{real.ff.siglip2.U}} & -- & -- & -- & -- \\
CLIP ViT-L/14 & \num{real.ff.clip.B} & \num{real.ff.clip.P} & \best{\num{real.ff.clip.U}} & -- & -- & -- & -- \\
\bottomrule
\end{tabular}
\end{table}

\paragraph{Distance to the reference.}
\rev{\Cref{tab:dist} groups the targets of \cref{tab:sparse} by the number of frames between a target and its reference and gives the gains in region accuracy pooled over the regions of each distance bin.}
One frame from the reference, PeCA lowers the accuracy of \num[xxxx]{sup.dist.peca.neg1} of the six matchers. Six to ten frames away it raises all six.
The gain of +\oursR is positive in all \num[xx]{sup.dist.ours.cells} cells of the table, between \num{sup.dist.ours.min} and \num{sup.dist.ours.max} points.

\FloatBarrier   %
\begin{table}[H]
\centering
\footnotesize
\setlength{\tabcolsep}{6pt}
\caption{\textbf{Gain by distance to the reference on PeCA's first-frame protocol} (\Real; points of region accuracy over X alone; the targets of \cref{tab:sparse}, grouped by the number of frames between a target and the first frame of its clip). +PeCA: released code, default settings. +\oursR: five rounds on the features of X only. $^{\ddagger}$: see \cref{tab:main}.}
\label{tab:dist}
\begin{tabular}{@{}l l rrrrr@{}}
\toprule
 & & \multicolumn{5}{c}{Frames between target and reference} \\
\cmidrule{3-7}
Matcher X & Gain of & 1 & 2 & 3--5 & 6--10 & 11--19 \\
\midrule
\multicolumn{2}{@{}l}{Targets} & \num{sup.dist.n.0} & \num{sup.dist.n.1} & \num{sup.dist.n.2} & \num{sup.dist.n.3} & \num{sup.dist.n.4} \\
\midrule
DACoN v1.1 & +PeCA & \num{sup.dist.dacon11.peca.0} & \num{sup.dist.dacon11.peca.1} & \num{sup.dist.dacon11.peca.2} & \num{sup.dist.dacon11.peca.3} & \num{sup.dist.dacon11.peca.4} \\
 & +\oursR & \num{sup.dist.dacon11.ours.0} & \num{sup.dist.dacon11.ours.1} & \num{sup.dist.dacon11.ours.2} & \num{sup.dist.dacon11.ours.3} & \num{sup.dist.dacon11.ours.4} \\
DINOv2 ViT-L/14 & +PeCA & \num{sup.dist.dinov2.peca.0} & \num{sup.dist.dinov2.peca.1} & \num{sup.dist.dinov2.peca.2} & \num{sup.dist.dinov2.peca.3} & \num{sup.dist.dinov2.peca.4} \\
 & +\oursR & \num{sup.dist.dinov2.ours.0} & \num{sup.dist.dinov2.ours.1} & \num{sup.dist.dinov2.ours.2} & \num{sup.dist.dinov2.ours.3} & \num{sup.dist.dinov2.ours.4} \\
SAM\,2.1-L & +PeCA & \num{sup.dist.sam21.peca.0} & \num{sup.dist.sam21.peca.1} & \num{sup.dist.sam21.peca.2} & \num{sup.dist.sam21.peca.3} & \num{sup.dist.sam21.peca.4} \\
 & +\oursR & \num{sup.dist.sam21.ours.0} & \num{sup.dist.sam21.ours.1} & \num{sup.dist.sam21.ours.2} & \num{sup.dist.sam21.ours.3} & \num{sup.dist.sam21.ours.4} \\
DINOv3 ConvNeXt-L & +PeCA & \num{sup.dist.convnext.peca.0} & \num{sup.dist.convnext.peca.1} & \num{sup.dist.convnext.peca.2} & \num{sup.dist.convnext.peca.3} & \num{sup.dist.convnext.peca.4} \\
 & +\oursR & \num{sup.dist.convnext.ours.0} & \num{sup.dist.convnext.ours.1} & \num{sup.dist.convnext.ours.2} & \num{sup.dist.convnext.ours.3} & \num{sup.dist.convnext.ours.4} \\
SigLIP\,2-B/16 & +PeCA & \num{sup.dist.siglip2.peca.0} & \num{sup.dist.siglip2.peca.1} & \num{sup.dist.siglip2.peca.2} & \num{sup.dist.siglip2.peca.3} & \num{sup.dist.siglip2.peca.4} \\
 & +\oursR & \num{sup.dist.siglip2.ours.0} & \num{sup.dist.siglip2.ours.1} & \num{sup.dist.siglip2.ours.2} & \num{sup.dist.siglip2.ours.3} & \num{sup.dist.siglip2.ours.4} \\
CLIP ViT-L/14$^{\ddagger}$ & +PeCA & \num{sup.dist.clip.peca.0} & \num{sup.dist.clip.peca.1} & \num{sup.dist.clip.peca.2} & \num{sup.dist.clip.peca.3} & \num{sup.dist.clip.peca.4} \\
 & +\oursR & \num{sup.dist.clip.ours.0} & \num{sup.dist.clip.ours.1} & \num{sup.dist.clip.ours.2} & \num{sup.dist.clip.ours.3} & \num{sup.dist.clip.ours.4} \\
\bottomrule
\end{tabular}
\end{table}

\FloatBarrier
\begin{table}[H]
\centering
\footnotesize
\setlength{\tabcolsep}{9pt}
\caption{\textbf{Run time} on \Real under \Ktwo with DACoN\,v1.1 as X (\num[xxx]{sup.time.frames} frames, \num[xxx]{sup.time.targets} targets in \num[xx]{sup.time.groups} groups, each made of two references and the targets between them). CPU rows use one thread of an Intel Xeon 6521P, GPU rows one NVIDIA RTX PRO 6000 Blackwell. The contact graph is computed from the region map and the line-type map of a frame. Times are means over the frames or groups. The times exclude loading the models.}
\label{tab:time}
\begin{tabular}{@{}l l l r@{}}
\toprule
Stage & Device & Unit & Time \\
\midrule
Contact graph & CPU & frame & \num{sup.time.graph.frame}\,ms \\
Five rounds of \oursR & CPU & group & \num{sup.time.upd.u.group}\,ms \\
\oursR, total added to X & CPU & target frame & \num{sup.time.ir.added}\,s \\
PeCA, total added to X & GPU & target frame & \num{sup.time.peca.added}\,s \\
\midrule
\multicolumn{4}{@{}l}{\emph{For comparison}}\\
Direct matching on the features of X & CPU & group & \num{sup.time.read.x.group}\,ms \\
X alone in PeCA's evaluation script & GPU & target frame & \num{sup.time.x.target}\,s \\
\bottomrule
\end{tabular}
\end{table}

\paragraph{Run time.}
\label{sup:time}
\Cref{tab:time} gives the run time on \Real under \Ktwo (\num[xxx]{sup.time.frames} frames with \num[xx]{sup.time.regions.frame} regions on average), with DACoN\,v1.1 as X, on an otherwise idle machine.
The \rev{refinement} is light: the five rounds take \num{sup.time.upd.u.group}\,ms per group on one CPU thread, and the contact graph \num{sup.time.graph.frame}\,ms per frame, computed for all \num[xxx]{sup.time.frames} frames.
Attached to a matcher, \oursR therefore adds \num{sup.time.ir.added}\,s per target frame and needs no GPU. In PeCA's evaluation script with the same matcher, the three modules of PeCA add \num{sup.time.peca.added}\,s per target frame on the GPU, \num[xx]{sup.time.ratio} times as much.
\rev{The timed runs produce the exact region-level predictions evaluated in the \Ktwo columns of \cref{tab:full-real}.}

\section{Line-type ablations and error analysis}
\label{sup:analysis}

\paragraph{Typed versus merged channels.}
Merging the four channels lowers Acc in all \num[xx]{sup.typed.pairs} pairs of \cref{tab:typed}, which repeats the line-type ablation of \cref{sec:exp-ablation} for the five matchers with a configuration in the PeCA release.
\rev{The loss} ranges from \num{sup.typed.u.lo.min}--\num{sup.typed.u.lo.max} points for DACoN\,v1.1, the one matcher of the five that is trained for this task, to \num{sup.typed.u.hi.min}--\num{sup.typed.u.hi.max} points for DINOv3 ConvNeXt-L.
A second control sums the contact weights $W^\ell$ over the line types before the normalization of \cref{eq:contact}, so that a neighbor is weighted by its share of the whole boundary of the region. It lowers Acc by \num{sup.typed.total.u.min}--\num{sup.typed.total.u.max} points in the same \num[xx]{sup.typed.pairs} pairs.
A third control replaces the contact graph itself: along every row and column of the frame, a run of line pixels joins the two regions at its ends, with the number of pixels of the run as weight and its most frequent line type as type, so that a contact is weighted by ink area instead of by the length of the interface.
Under \Ktwo it gives \num{abl.real.views.scan} and \num{abl.real.dacon.scan} on \Real and \num{abl.char.views.scan} and \num{abl.char.dacon.scan} on \Char (\oursD and DACoN\,v1.1\,+\,\oursR), \num{abl.contact.min}--\num{abl.contact.max} points below the interface contacts in the four cases \rev{(\Ktwo columns of \cref{tab:full-real,tab:full-char})}.

\begin{table}[h]
\centering
\footnotesize
\setlength{\tabcolsep}{5pt}
\caption{\textbf{Typed versus merged neighbor colors} (\rev{X\,+\,\oursR;} region accuracy, \%). Merged: \rev{the neighbor color distributions $P^\ell_i$ are added over the line types $\ell$ into one distribution} before $\bh_i$ of \cref{eq:star} is formed, with the same contacts and neighbor weights $B^\ell$. The typed columns repeat \rev{\cref{tab:full-real,tab:full-char}}. Rows: the five matchers with a configuration in the PeCA release. Better of each pair in bold.}
\label{tab:typed}
\begin{tabular}{@{}l cc cc @{\hskip 10pt} cc cc@{}}
\toprule
 & \multicolumn{4}{c}{\Real} & \multicolumn{4}{c}{\Char} \\
\cmidrule(r{10pt}){2-5}\cmidrule{6-9}
 & \multicolumn{2}{c}{\Ktwo} & \multicolumn{2}{c}{\Kall} & \multicolumn{2}{c}{\Ktwo} & \multicolumn{2}{c}{\Kall} \\
\cmidrule(lr){2-3}\cmidrule(r{10pt}){4-5}\cmidrule(lr){6-7}\cmidrule(l){8-9}
Matcher X & typed & merged & typed & merged & typed & merged & typed & merged \\
\midrule
DACoN v1.1 & \best{\num{sup.typed.u.real.k2.dacon11.t}} & \num{sup.typed.u.real.k2.dacon11.m} & \best{\num{sup.typed.u.real.kall.dacon11.t}} & \num{sup.typed.u.real.kall.dacon11.m} & \best{\num{sup.typed.u.char.k2.dacon11.t}} & \num{sup.typed.u.char.k2.dacon11.m} & \best{\num{sup.typed.u.char.kall.dacon11.t}} & \num{sup.typed.u.char.kall.dacon11.m} \\
DINOv2 ViT-L/14 & \best{\num{sup.typed.u.real.k2.dinov2.t}} & \num{sup.typed.u.real.k2.dinov2.m} & \best{\num{sup.typed.u.real.kall.dinov2.t}} & \num{sup.typed.u.real.kall.dinov2.m} & \best{\num{sup.typed.u.char.k2.dinov2.t}} & \num{sup.typed.u.char.k2.dinov2.m} & \best{\num{sup.typed.u.char.kall.dinov2.t}} & \num{sup.typed.u.char.kall.dinov2.m} \\
SAM\,2.1-L & \best{\num{sup.typed.u.real.k2.sam21.t}} & \num{sup.typed.u.real.k2.sam21.m} & \best{\num{sup.typed.u.real.kall.sam21.t}} & \num{sup.typed.u.real.kall.sam21.m} & \best{\num{sup.typed.u.char.k2.sam21.t}} & \num{sup.typed.u.char.k2.sam21.m} & \best{\num{sup.typed.u.char.kall.sam21.t}} & \num{sup.typed.u.char.kall.sam21.m} \\
DINOv3 ConvNeXt-L & \best{\num{sup.typed.u.real.k2.convnext.t}} & \num{sup.typed.u.real.k2.convnext.m} & \best{\num{sup.typed.u.real.kall.convnext.t}} & \num{sup.typed.u.real.kall.convnext.m} & \best{\num{sup.typed.u.char.k2.convnext.t}} & \num{sup.typed.u.char.k2.convnext.m} & \best{\num{sup.typed.u.char.kall.convnext.t}} & \num{sup.typed.u.char.kall.convnext.m} \\
SigLIP\,2-B/16 & \best{\num{sup.typed.u.real.k2.siglip2.t}} & \num{sup.typed.u.real.k2.siglip2.m} & \best{\num{sup.typed.u.real.kall.siglip2.t}} & \num{sup.typed.u.real.kall.siglip2.m} & \best{\num{sup.typed.u.char.k2.siglip2.t}} & \num{sup.typed.u.char.k2.siglip2.m} & \best{\num{sup.typed.u.char.kall.siglip2.t}} & \num{sup.typed.u.char.kall.siglip2.m} \\
\bottomrule
\end{tabular}
\end{table}

\begin{figure*}[t]
\centering
\includegraphics{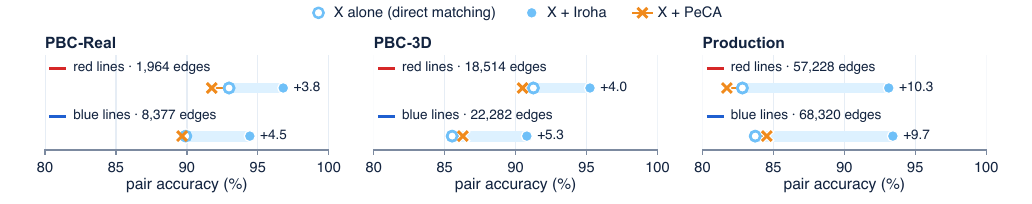}
\caption{\textbf{Color pairs across color lines} (X = DACoN\,v1.1, \Ktwo).
Share of contact edges across red and blue lines whose two regions are both colored correctly, \rev{for X alone (ring) and X\,+\,\oursR (dot)}, with the gain in points. Cross: X\,+\,PeCA.}
\label{fig:linepair}
\end{figure*}

\paragraph{Color pairs across color lines.}
For every contact edge of a target frame that crosses a red or a blue line, we ask whether both of its regions are colored correctly (\cref{fig:linepair}).
This pair accuracy rises in all \num[xx]{pair.cells} cells, by \num{pair.rise.min}--\num{pair.rise.max} points, and PeCA stays within \num[x.x]{pair.peca.absmax} points of the matcher alone.

\paragraph{Errors of the matchers used alone.}
\Cref{tab:anatomy} gives the numbers behind \cref{fig:anatomy}, for the eight existing matchers alone under \Kall (the X columns of \cref{tab:full-real,tab:full-char,tab:full-prod}).{}
A wrongly colored target region \emph{takes the color of a touching region} if its predicted color is the true color of a target region with which it shares an edge of the contact graph (\cref{sec:contacts}). The confusion is \emph{across a color line} if, for at least one such region, red and blue lines carry at least half of the contact.
The chance level is the probability that a wrong match that ignores adjacency takes the color of a touching region. Such a match takes the true color of a region drawn uniformly from the regions of the frame with another true color, and the probability is averaged over the wrongly colored regions of the run.
It is \num{sup.anat.chance.min}--\num{sup.anat.chance.max}\%, against \num{sup.anat.touch.min}--\num{sup.anat.touch.max}\% observed: on every dataset, every matcher confuses a region with one it touches \num[x.x]{sup.anat.ratio.min} to \num[x.x]{sup.anat.ratio.max} times as often as chance.
For a wrong color drawn uniformly from the other colors of the frame the chance level is lower, \num{sup.anat.chancec.min}--\num{sup.anat.chancec.max}\%.

\begin{table}[h]
\centering
\footnotesize
\setlength{\tabcolsep}{5pt}
\caption{\textbf{Errors of the eight existing matchers X used alone} under \Kall (the X columns of \cref{tab:full-real,tab:full-char,tab:full-prod}, as in \cref{fig:anatomy}, shares in \%). Touching: share of the wrongly colored target regions whose predicted color is the true color of a region they touch in the contact graph. Chance: the same share for a wrong match that ignores adjacency, \ie the true color of a region drawn uniformly from the regions of the frame with another true color. Color line: share of the touching confusions in which red and blue lines carry at least half of the contact with that region.}
\label{tab:anatomy}
\begin{tabular}{@{}l ccc @{\hskip 12pt} ccc @{\hskip 12pt} ccc@{}}
\toprule
 & \multicolumn{3}{c}{\Real} & \multicolumn{3}{c}{\Char} & \multicolumn{3}{c}{\Prod} \\
\cmidrule(r{12pt}){2-4}\cmidrule(r{12pt}){5-7}\cmidrule{8-10}
 & \multicolumn{2}{c}{\% of wrong regions} & \% of touching & \multicolumn{2}{c}{\% of wrong regions} & \% of touching & \multicolumn{2}{c}{\% of wrong regions} & \% of touching \\
Matcher X & Touching & Chance & Color line & Touching & Chance & Color line & Touching & Chance & Color line \\
\midrule
DACoN v1.1 & \num{sup.anat.real.dacon11.touch} & \num{sup.anat.real.dacon11.chance} & \num{sup.anat.real.dacon11.cline} & \num{sup.anat.char.dacon11.touch} & \num{sup.anat.char.dacon11.chance} & \num{sup.anat.char.dacon11.cline} & \num{sup.anat.prod.dacon11.touch} & \num{sup.anat.prod.dacon11.chance} & \num{sup.anat.prod.dacon11.cline} \\
DACoN v1.0 & \num{sup.anat.real.dacon10.touch} & \num{sup.anat.real.dacon10.chance} & \num{sup.anat.real.dacon10.cline} & \num{sup.anat.char.dacon10.touch} & \num{sup.anat.char.dacon10.chance} & \num{sup.anat.char.dacon10.cline} & \num{sup.anat.prod.dacon10.touch} & \num{sup.anat.prod.dacon10.chance} & \num{sup.anat.prod.dacon10.cline} \\
BasicPBC & \num{sup.anat.real.basicpbc.touch} & \num{sup.anat.real.basicpbc.chance} & \num{sup.anat.real.basicpbc.cline} & \num{sup.anat.char.basicpbc.touch} & \num{sup.anat.char.basicpbc.chance} & \num{sup.anat.char.basicpbc.cline} & \num{sup.anat.prod.basicpbc.touch} & \num{sup.anat.prod.basicpbc.chance} & \num{sup.anat.prod.basicpbc.cline} \\
\addlinespace[2pt]
DINOv2 ViT-L/14 & \num{sup.anat.real.dinov2.touch} & \num{sup.anat.real.dinov2.chance} & \num{sup.anat.real.dinov2.cline} & \num{sup.anat.char.dinov2.touch} & \num{sup.anat.char.dinov2.chance} & \num{sup.anat.char.dinov2.cline} & \num{sup.anat.prod.dinov2.touch} & \num{sup.anat.prod.dinov2.chance} & \num{sup.anat.prod.dinov2.cline} \\
SAM\,2.1-L & \num{sup.anat.real.sam21.touch} & \num{sup.anat.real.sam21.chance} & \num{sup.anat.real.sam21.cline} & \num{sup.anat.char.sam21.touch} & \num{sup.anat.char.sam21.chance} & \num{sup.anat.char.sam21.cline} & \num{sup.anat.prod.sam21.touch} & \num{sup.anat.prod.sam21.chance} & \num{sup.anat.prod.sam21.cline} \\
DINOv3 ConvNeXt-L & \num{sup.anat.real.convnext.touch} & \num{sup.anat.real.convnext.chance} & \num{sup.anat.real.convnext.cline} & \num{sup.anat.char.convnext.touch} & \num{sup.anat.char.convnext.chance} & \num{sup.anat.char.convnext.cline} & \num{sup.anat.prod.convnext.touch} & \num{sup.anat.prod.convnext.chance} & \num{sup.anat.prod.convnext.cline} \\
SigLIP\,2-B/16 & \num{sup.anat.real.siglip2.touch} & \num{sup.anat.real.siglip2.chance} & \num{sup.anat.real.siglip2.cline} & \num{sup.anat.char.siglip2.touch} & \num{sup.anat.char.siglip2.chance} & \num{sup.anat.char.siglip2.cline} & \num{sup.anat.prod.siglip2.touch} & \num{sup.anat.prod.siglip2.chance} & \num{sup.anat.prod.siglip2.cline} \\
CLIP ViT-L/14 & \num{sup.anat.real.clip.touch} & \num{sup.anat.real.clip.chance} & \num{sup.anat.real.clip.cline} & \num{sup.anat.char.clip.touch} & \num{sup.anat.char.clip.chance} & \num{sup.anat.char.clip.cline} & \num{sup.anat.prod.clip.touch} & \num{sup.anat.prod.clip.chance} & \num{sup.anat.prod.clip.cline} \\
\bottomrule
\end{tabular}
\end{table}

\paragraph{Errors removed by the \rev{refinement}.}
\Cref{tab:fix} takes the wrongly colored regions of \cref{tab:anatomy}\ and gives the share of them that the refinement corrects when it starts from the same matcher.
With \oursR, which adds no feature, confusions across a color line have the highest correction rate in all \num[xx]{fix.runs} runs. \oursR corrects \num{sup.fix.u.cline.min}--\num{sup.fix.u.cline.max}\% of them, \num{sup.fix.u.black.min}--\num{sup.fix.u.black.max}\% of the confusions across a black line and \num{sup.fix.u.other.min}--\num{sup.fix.u.other.max}\% of the other errors.
For the seven matchers with region features, \oursR corrects \num{sup.fix.u7.cline.min}--\num{sup.fix.u7.cline.max}\% of the color-line confusions. For BasicPBC, whose \rev{refinement} receives matching scores and has no temporal links, \oursR corrects \num{sup.fix.pbc.cline.min}--\num{sup.fix.pbc.cline.max}\%.
Averaged over the eight matchers, the three shares are \num[xx]{sup.fix.real.u.cline.mean}, \num[xx]{sup.fix.real.u.black.mean} and \num[xx]{sup.fix.real.u.other.mean}\% on \Real, \num[xx]{sup.fix.char.u.cline.mean}, \num[xx]{sup.fix.char.u.black.mean} and \num[xx]{sup.fix.char.u.other.mean}\% on \Char, and \num[xx]{sup.fix.prod.u.cline.mean}, \num[xx]{sup.fix.prod.u.black.mean} and \num[xx]{sup.fix.prod.u.other.mean}\% on \Prod.
On the six matchers that PeCA supports, the mean share of corrected color-line confusions per dataset is \num[xx--xx]{fix.six.p.cline.phrase}\% with PeCA and \num[xx--xx]{fix.six.u.cline.phrase}\% with \oursR.
Over all kinds, PeCA corrects \num{sup.fix.p.min}--\num{sup.fix.p.max}\% of the errors of each kind, and in all \num[xx]{sup.fix.new.runs} runs it turns more correctly colored regions wrong than \oursR, by a factor of \num[x.x]{sup.fix.new.ratio.min} to \num[x.x]{sup.fix.new.ratio.max}.

\begin{table}[h]
\centering
\footnotesize
\setlength{\tabcolsep}{4.5pt}
\caption{\textbf{Errors of X removed by the \rev{refinement}, by kind} (\Kall; the wrongly colored regions of \cref{tab:anatomy}). Share (\%) of the regions of each kind colored wrongly by X alone that (a) X\,+\,\oursR and (b) X\,+\,PeCA color correctly. Color, Black: the region had the color of a touching region, across a color line or a black line. Other: any other wrong color. New: number of regions that X alone colors correctly and that become wrong.}
\label{tab:fix}
\begin{tabular}{@{}l cccr @{\hskip 14pt} cccr @{\hskip 14pt} cccr@{}}
\toprule
 & \multicolumn{4}{c}{\Real} & \multicolumn{4}{c}{\Char} & \multicolumn{4}{c}{\Prod} \\
\cmidrule(r{14pt}){2-5}\cmidrule(r{14pt}){6-9}\cmidrule{10-13}
Matcher X & Color & Black & Other & New & Color & Black & Other & New & Color & Black & Other & New \\
\midrule
\multicolumn{13}{@{}l}{\emph{(a) X\,+\,\oursR: five rounds on the features of X only}} \\
DACoN v1.1 & \num{sup.fix.real.dacon11.u.cline} & \num{sup.fix.real.dacon11.u.black} & \num{sup.fix.real.dacon11.u.other} & \num{sup.fix.real.dacon11.u.new} & \num{sup.fix.char.dacon11.u.cline} & \num{sup.fix.char.dacon11.u.black} & \num{sup.fix.char.dacon11.u.other} & \num{sup.fix.char.dacon11.u.new} & \num{sup.fix.prod.dacon11.u.cline} & \num{sup.fix.prod.dacon11.u.black} & \num{sup.fix.prod.dacon11.u.other} & \num{sup.fix.prod.dacon11.u.new} \\
DACoN v1.0 & \num{sup.fix.real.dacon10.u.cline} & \num{sup.fix.real.dacon10.u.black} & \num{sup.fix.real.dacon10.u.other} & \num{sup.fix.real.dacon10.u.new} & \num{sup.fix.char.dacon10.u.cline} & \num{sup.fix.char.dacon10.u.black} & \num{sup.fix.char.dacon10.u.other} & \num{sup.fix.char.dacon10.u.new} & \num{sup.fix.prod.dacon10.u.cline} & \num{sup.fix.prod.dacon10.u.black} & \num{sup.fix.prod.dacon10.u.other} & \num{sup.fix.prod.dacon10.u.new} \\
BasicPBC & \num{sup.fix.real.basicpbc.u.cline} & \num{sup.fix.real.basicpbc.u.black} & \num{sup.fix.real.basicpbc.u.other} & \num{sup.fix.real.basicpbc.u.new} & \num{sup.fix.char.basicpbc.u.cline} & \num{sup.fix.char.basicpbc.u.black} & \num{sup.fix.char.basicpbc.u.other} & \num{sup.fix.char.basicpbc.u.new} & \num{sup.fix.prod.basicpbc.u.cline} & \num{sup.fix.prod.basicpbc.u.black} & \num{sup.fix.prod.basicpbc.u.other} & \num{sup.fix.prod.basicpbc.u.new} \\
\addlinespace[2pt]
DINOv2 ViT-L/14 & \num{sup.fix.real.dinov2.u.cline} & \num{sup.fix.real.dinov2.u.black} & \num{sup.fix.real.dinov2.u.other} & \num{sup.fix.real.dinov2.u.new} & \num{sup.fix.char.dinov2.u.cline} & \num{sup.fix.char.dinov2.u.black} & \num{sup.fix.char.dinov2.u.other} & \num{sup.fix.char.dinov2.u.new} & \num{sup.fix.prod.dinov2.u.cline} & \num{sup.fix.prod.dinov2.u.black} & \num{sup.fix.prod.dinov2.u.other} & \num{sup.fix.prod.dinov2.u.new} \\
SAM\,2.1-L & \num{sup.fix.real.sam21.u.cline} & \num{sup.fix.real.sam21.u.black} & \num{sup.fix.real.sam21.u.other} & \num{sup.fix.real.sam21.u.new} & \num{sup.fix.char.sam21.u.cline} & \num{sup.fix.char.sam21.u.black} & \num{sup.fix.char.sam21.u.other} & \num{sup.fix.char.sam21.u.new} & \num{sup.fix.prod.sam21.u.cline} & \num{sup.fix.prod.sam21.u.black} & \num{sup.fix.prod.sam21.u.other} & \num{sup.fix.prod.sam21.u.new} \\
DINOv3 ConvNeXt-L & \num{sup.fix.real.convnext.u.cline} & \num{sup.fix.real.convnext.u.black} & \num{sup.fix.real.convnext.u.other} & \num{sup.fix.real.convnext.u.new} & \num{sup.fix.char.convnext.u.cline} & \num{sup.fix.char.convnext.u.black} & \num{sup.fix.char.convnext.u.other} & \num{sup.fix.char.convnext.u.new} & \num{sup.fix.prod.convnext.u.cline} & \num{sup.fix.prod.convnext.u.black} & \num{sup.fix.prod.convnext.u.other} & \num{sup.fix.prod.convnext.u.new} \\
SigLIP\,2-B/16 & \num{sup.fix.real.siglip2.u.cline} & \num{sup.fix.real.siglip2.u.black} & \num{sup.fix.real.siglip2.u.other} & \num{sup.fix.real.siglip2.u.new} & \num{sup.fix.char.siglip2.u.cline} & \num{sup.fix.char.siglip2.u.black} & \num{sup.fix.char.siglip2.u.other} & \num{sup.fix.char.siglip2.u.new} & \num{sup.fix.prod.siglip2.u.cline} & \num{sup.fix.prod.siglip2.u.black} & \num{sup.fix.prod.siglip2.u.other} & \num{sup.fix.prod.siglip2.u.new} \\
CLIP ViT-L/14 & \num{sup.fix.real.clip.u.cline} & \num{sup.fix.real.clip.u.black} & \num{sup.fix.real.clip.u.other} & \num{sup.fix.real.clip.u.new} & \num{sup.fix.char.clip.u.cline} & \num{sup.fix.char.clip.u.black} & \num{sup.fix.char.clip.u.other} & \num{sup.fix.char.clip.u.new} & \num{sup.fix.prod.clip.u.cline} & \num{sup.fix.prod.clip.u.black} & \num{sup.fix.prod.clip.u.other} & \num{sup.fix.prod.clip.u.new} \\
\midrule
\multicolumn{13}{@{}l}{\emph{(b) X\,+\,PeCA}} \\
DACoN v1.1 & \num{sup.fix.real.dacon11.p.cline} & \num{sup.fix.real.dacon11.p.black} & \num{sup.fix.real.dacon11.p.other} & \num{sup.fix.real.dacon11.p.new} & \num{sup.fix.char.dacon11.p.cline} & \num{sup.fix.char.dacon11.p.black} & \num{sup.fix.char.dacon11.p.other} & \num{sup.fix.char.dacon11.p.new} & \num{sup.fix.prod.dacon11.p.cline} & \num{sup.fix.prod.dacon11.p.black} & \num{sup.fix.prod.dacon11.p.other} & \num{sup.fix.prod.dacon11.p.new} \\
DINOv2 ViT-L/14 & \num{sup.fix.real.dinov2.p.cline} & \num{sup.fix.real.dinov2.p.black} & \num{sup.fix.real.dinov2.p.other} & \num{sup.fix.real.dinov2.p.new} & \num{sup.fix.char.dinov2.p.cline} & \num{sup.fix.char.dinov2.p.black} & \num{sup.fix.char.dinov2.p.other} & \num{sup.fix.char.dinov2.p.new} & \num{sup.fix.prod.dinov2.p.cline} & \num{sup.fix.prod.dinov2.p.black} & \num{sup.fix.prod.dinov2.p.other} & \num{sup.fix.prod.dinov2.p.new} \\
SAM\,2.1-L & \num{sup.fix.real.sam21.p.cline} & \num{sup.fix.real.sam21.p.black} & \num{sup.fix.real.sam21.p.other} & \num{sup.fix.real.sam21.p.new} & \num{sup.fix.char.sam21.p.cline} & \num{sup.fix.char.sam21.p.black} & \num{sup.fix.char.sam21.p.other} & \num{sup.fix.char.sam21.p.new} & \num{sup.fix.prod.sam21.p.cline} & \num{sup.fix.prod.sam21.p.black} & \num{sup.fix.prod.sam21.p.other} & \num{sup.fix.prod.sam21.p.new} \\
DINOv3 ConvNeXt-L & \num{sup.fix.real.convnext.p.cline} & \num{sup.fix.real.convnext.p.black} & \num{sup.fix.real.convnext.p.other} & \num{sup.fix.real.convnext.p.new} & \num{sup.fix.char.convnext.p.cline} & \num{sup.fix.char.convnext.p.black} & \num{sup.fix.char.convnext.p.other} & \num{sup.fix.char.convnext.p.new} & \num{sup.fix.prod.convnext.p.cline} & \num{sup.fix.prod.convnext.p.black} & \num{sup.fix.prod.convnext.p.other} & \num{sup.fix.prod.convnext.p.new} \\
SigLIP\,2-B/16 & \num{sup.fix.real.siglip2.p.cline} & \num{sup.fix.real.siglip2.p.black} & \num{sup.fix.real.siglip2.p.other} & \num{sup.fix.real.siglip2.p.new} & \num{sup.fix.char.siglip2.p.cline} & \num{sup.fix.char.siglip2.p.black} & \num{sup.fix.char.siglip2.p.other} & \num{sup.fix.char.siglip2.p.new} & \num{sup.fix.prod.siglip2.p.cline} & \num{sup.fix.prod.siglip2.p.black} & \num{sup.fix.prod.siglip2.p.other} & \num{sup.fix.prod.siglip2.p.new} \\
CLIP ViT-L/14 & \num{sup.fix.real.clip.p.cline} & \num{sup.fix.real.clip.p.black} & \num{sup.fix.real.clip.p.other} & \num{sup.fix.real.clip.p.new} & \num{sup.fix.char.clip.p.cline} & \num{sup.fix.char.clip.p.black} & \num{sup.fix.char.clip.p.other} & \num{sup.fix.char.clip.p.new} & \num{sup.fix.prod.clip.p.cline} & \num{sup.fix.prod.clip.p.black} & \num{sup.fix.prod.clip.p.other} & \num{sup.fix.prod.clip.p.new} \\
\bottomrule
\end{tabular}
\end{table}

\paragraph{Region size.}
\Cref{tab:size} splits the target regions of \Prod under \Ktwo by their area, for X = DACoN\,v1.1.
Regions of at most 100 pixels are \num{sup.size.small.reg}\% of the regions.
The matcher alone is weakest on them, and they are where the \rev{refinement} gains most: \oursR adds \num{sup.size.gain.s1} points on regions of at most ten pixels and \num{sup.size.gain.s5} points on regions above 10{,}000 pixels, and its gain falls from each size class to the next.

\begin{table}[h]
\centering
\footnotesize
\setlength{\tabcolsep}{6pt}
\caption{\textbf{Accuracy by region size on \Prod} (X = DACoN\,v1.1, \Ktwo, as in \cref{fig:linepair}; region accuracy, \%). The area of a region is its number of pixels at the native resolution of the frame (1{,}872\,$\times$\,1{,}320 for most sequences)\rev{. Line} pixels belong to no region. X is matched directly by \cref{eq:baseline}. Best of each row in bold.}
\label{tab:size}
\begin{tabular}{@{}l r @{\hskip 14pt} cc@{}}
\toprule
Region area (pixels) & Regions (\%) & X & +\oursR \\
\midrule
$\le 10$ & \num{sup.size.s1.reg} & \num{sup.size.s1.B0} & \best{\num{sup.size.s1.U}} \\
11--100 & \num{sup.size.s2.reg} & \num{sup.size.s2.B0} & \best{\num{sup.size.s2.U}} \\
101--1{,}000 & \num{sup.size.s3.reg} & \num{sup.size.s3.B0} & \best{\num{sup.size.s3.U}} \\
1{,}001--10{,}000 & \num{sup.size.s4.reg} & \num{sup.size.s4.B0} & \best{\num{sup.size.s4.U}} \\
$> 10{,}000$ & \num{sup.size.s5.reg} & \num{sup.size.s5.B0} & \best{\num{sup.size.s5.U}} \\
\midrule
All & 100 & \num{sup.size.all.B0} & \best{\num{sup.size.all.U}} \\
\bottomrule
\end{tabular}
\end{table}

\section{Matcher ablations and transfer}
\label{sup:transfer}

\paragraph{Views of \oursDh.}
\Cref{tab:views} evaluates the two frozen views of \oursDh individually.
The two views are complementary: the whole-image view is stronger on \Char, and the crop view is stronger on \Real and \Prod.
Combining both views improves over the better single view by \num{sup.views.gain.dir.min}--\num{sup.views.gain.dir.max} points in direct matching and gives the highest accuracy in all \num[xx]{sup.views.cols} columns.

\begin{table}[h]
\centering
\footnotesize
\setlength{\tabcolsep}{3.6pt}
\caption{\textbf{The two views of \oursDh} (region accuracy, \%; dir.: direct matching by \cref{eq:baseline}, \plusref: after the refinement). Each row uses the frozen DINOv3 ViT-L/16 with the region pooling of \cref{sup:impl}. Best per column in bold.}
\label{tab:views}
\begin{tabular}{@{}l cc cc @{\hskip 9pt} cc cc @{\hskip 9pt} cc cc@{}}
\toprule
 & \multicolumn{4}{c}{\Real} & \multicolumn{4}{c}{\Char} & \multicolumn{4}{c}{\Prod} \\
\cmidrule(r{9pt}){2-5}\cmidrule(r{9pt}){6-9}\cmidrule{10-13}
 & \multicolumn{2}{c}{\Ktwo} & \multicolumn{2}{c}{\Kall} & \multicolumn{2}{c}{\Ktwo} & \multicolumn{2}{c}{\Kall} & \multicolumn{2}{c}{\Ktwo} & \multicolumn{2}{c}{\Kall} \\
Frozen DINOv3 ViT-L/16 & dir. & \plusref & dir. & \plusref & dir. & \plusref & dir. & \plusref & dir. & \plusref & dir. & \plusref \\
\midrule
Whole-image view only & \num{sup.views.real.k2.g.dir} & \num{sup.views.real.k2.g.ref} & \num{sup.views.real.kall.g.dir} & \num{sup.views.real.kall.g.ref} & \num{sup.views.char.k2.g.dir} & \num{sup.views.char.k2.g.ref} & \num{sup.views.char.kall.g.dir} & \num{sup.views.char.kall.g.ref} & \num{sup.views.prod.k2.g.dir} & \num{sup.views.prod.k2.g.ref} & \num{sup.views.prod.kall.g.dir} & \num{sup.views.prod.kall.g.ref} \\
Crop view only & \num{sup.views.real.k2.l.dir} & \num{sup.views.real.k2.l.ref} & \num{sup.views.real.kall.l.dir} & \num{sup.views.real.kall.l.ref} & \num{sup.views.char.k2.l.dir} & \num{sup.views.char.k2.l.ref} & \num{sup.views.char.kall.l.dir} & \num{sup.views.char.kall.l.ref} & \num{sup.views.prod.k2.l.dir} & \num{sup.views.prod.k2.l.ref} & \num{sup.views.prod.kall.l.dir} & \num{sup.views.prod.kall.l.ref} \\
Both views (\oursDh) & \best{\num{real.k2.none.D}} & \best{\num{real.k2.none.F}} & \best{\num{real.kall.none.D}} & \best{\num{real.kall.none.F}} & \best{\num{char.k2.none.D}} & \best{\num{char.k2.none.F}} & \best{\num{char.kall.none.D}} & \best{\num{char.kall.none.F}} & \best{\num{prod.k2.none.D}} & \best{\num{prod.k2.none.F}} & \best{\num{prod.kall.none.D}} & \best{\num{prod.kall.none.F}} \\
\bottomrule
\end{tabular}
\end{table}

\paragraph{Backbone and training data.}
\rev{\Cref{tab:ourmatchers} gives \oursFh on the backbone of DACoN (DINOv2) under all twelve settings, trained on PaintBucket-Character only, next to DACoN\,v1.1.{}
With the backbone and the training set of DACoN, \oursFh exceeds DACoN\,v1.1 in \num[all xx]{bb.v2.dacon.dir.phrase} settings, by \num{bb.v2.dacon.dir.min}--\num{bb.v2.dacon.dir.max} points in direct matching and by \num{bb.v2.dacon.upd.min}--\num{bb.v2.dacon.upd.max} points after the refinement.
\Cref{tab:ftfull} lists the frozen views and \oursFh on DINOv3 on the two PaintBucket benchmarks, including a third frozen view.}
The row ``Frozen, three views'' is the control of \cref{sec:exp-ft}: removing the two trained parts (LoRA and attention pooling) from the fine-tuned view gives its third view, which is the starting point of training.
Replacing this third view with the fine-tuned view (\oursFh, trained on PaintBucket-Character only) improves direct matching by \num{sup.ft.ctl.dir.min}--\num{sup.ft.ctl.dir.max} points and the accuracy after the refinement by \num{sup.ft.ctl.upd.min}--\num{sup.ft.ctl.upd.max} points.

\begin{table}[h]
\centering
\footnotesize
\setlength{\tabcolsep}{4.5pt}
\caption{\textbf{\oursFh on the backbone of DACoN} (region accuracy, \%; dir.: direct matching by \cref{eq:baseline}, \plusref: after the refinement). DINOv2 ViT-L/14 is the backbone of DACoN. \oursFh: the two frozen views and a view fine-tuned with LoRA on PaintBucket-Character only, the training set of DACoN. DACoN\,v1.1 is the released model, refined on its own features. Best per column and dataset in bold.}
\label{tab:ourmatchers}
\begin{tabular}{@{}l cc cc cc cc@{}}
\toprule
 & \multicolumn{2}{c}{\Kone} & \multicolumn{2}{c}{\Ktwo} & \multicolumn{2}{c}{\Kall} & \multicolumn{2}{c}{\Adj} \\
\cmidrule(lr){2-3}\cmidrule(lr){4-5}\cmidrule(lr){6-7}\cmidrule(l){8-9}
Matcher & dir. & \plusref & dir. & \plusref & dir. & \plusref & dir. & \plusref \\
\midrule
\multicolumn{9}{@{}l}{\emph{\Real}}\\
DACoN v1.1 & \num{real.k1.dacon11.B} & \num{real.k1.dacon11.U} & \num{real.k2.dacon11.B} & \num{real.k2.dacon11.U} & \num{real.kall.dacon11.B} & \num{real.kall.dacon11.U} & \num{real.adj.dacon11.B} & \num{real.adj.dacon11.U} \\
\oursFh (DINOv2) & \best{\num{real.k1.none.v2T}} & \best{\num{real.k1.none.v2TF3}} & \best{\num{real.k2.none.v2T}} & \best{\num{real.k2.none.v2TF3}} & \best{\num{real.kall.none.v2T}} & \best{\num{real.kall.none.v2TF3}} & \best{\num{real.adj.none.v2T}} & \best{\num{real.adj.none.v2TF3}} \\
\midrule
\multicolumn{9}{@{}l}{\emph{\Char}}\\
DACoN v1.1 & \num{char.k1.dacon11.B} & \num{char.k1.dacon11.U} & \num{char.k2.dacon11.B} & \num{char.k2.dacon11.U} & \num{char.kall.dacon11.B} & \num{char.kall.dacon11.U} & \num{char.adj.dacon11.B} & \num{char.adj.dacon11.U} \\
\oursFh (DINOv2) & \best{\num{char.k1.none.v2T}} & \best{\num{char.k1.none.v2TF3}} & \best{\num{char.k2.none.v2T}} & \best{\num{char.k2.none.v2TF3}} & \best{\num{char.kall.none.v2T}} & \best{\num{char.kall.none.v2TF3}} & \best{\num{char.adj.none.v2T}} & \best{\num{char.adj.none.v2TF3}} \\
\midrule
\multicolumn{9}{@{}l}{\emph{\Prod}}\\
DACoN v1.1 & \num{prod.k1.dacon11.B} & \num{prod.k1.dacon11.U} & \num{prod.k2.dacon11.B} & \num{prod.k2.dacon11.U} & \num{prod.kall.dacon11.B} & \num{prod.kall.dacon11.U} & \num{prod.adj.dacon11.B} & \num{prod.adj.dacon11.U} \\
\oursFh (DINOv2) & \best{\num{prod.k1.none.v2T}} & \best{\num{prod.k1.none.v2TF3}} & \best{\num{prod.k2.none.v2T}} & \best{\num{prod.k2.none.v2TF3}} & \best{\num{prod.kall.none.v2T}} & \best{\num{prod.kall.none.v2TF3}} & \best{\num{prod.adj.none.v2T}} & \best{\num{prod.adj.none.v2TF3}} \\
\bottomrule
\end{tabular}
\end{table}
\begin{table}[h]
\centering
\footnotesize
\setlength{\tabcolsep}{4.5pt}
\caption{\textbf{Fine-tuning on DINOv3 ViT-L/16} (region accuracy, \%; dir.: direct matching by \cref{eq:baseline}, \plusref: after the refinement). The LoRA row uses the fine-tuned view next to the two frozen views (whole-image and crop). It is trained for 4{,}000 steps with the recipe of \cref{sec:ft}; Step: the selected checkpoint. Best per column in bold.}
\label{tab:ftfull}
\begin{tabular}{@{}l r @{\hskip 10pt} cc cc @{\hskip 10pt} cc cc@{}}
\toprule
 & & \multicolumn{4}{c}{\Real} & \multicolumn{4}{c}{\Char} \\
\cmidrule(r{10pt}){3-6}\cmidrule{7-10}
 & & \multicolumn{2}{c}{\Ktwo} & \multicolumn{2}{c}{\Kall} & \multicolumn{2}{c}{\Ktwo} & \multicolumn{2}{c}{\Kall} \\
\cmidrule(lr){3-4}\cmidrule(r{10pt}){5-6}\cmidrule(lr){7-8}\cmidrule(l){9-10}
 & Step & dir. & \plusref & dir. & \plusref & dir. & \plusref & dir. & \plusref \\
\midrule
Frozen, two views & -- & \num{sup.ft.v3frozen.real.k2.dir} & \num{sup.ft.v3frozen.real.k2.upd} & \num{sup.ft.v3frozen.real.kall.dir} & \num{sup.ft.v3frozen.real.kall.upd} & \num{sup.ft.v3frozen.char.k2.dir} & \num{sup.ft.v3frozen.char.k2.upd} & \num{sup.ft.v3frozen.char.kall.dir} & \num{sup.ft.v3frozen.char.kall.upd} \\
Frozen, three views & -- & \num{sup.ft.v3frozen3.real.k2.dir} & \num{sup.ft.v3frozen3.real.k2.upd} & \num{sup.ft.v3frozen3.real.kall.dir} & \num{sup.ft.v3frozen3.real.kall.upd} & \num{sup.ft.v3frozen3.char.k2.dir} & \num{sup.ft.v3frozen3.char.k2.upd} & \num{sup.ft.v3frozen3.char.kall.dir} & \num{sup.ft.v3frozen3.char.kall.upd} \\
LoRA, PaintBucket-Character only \rev{(\oursFh)} & \num{sup.ft.v3char.step} & \best{\num{sup.ft.v3char.real.k2.dir}} & \best{\num{sup.ft.v3char.real.k2.upd3}} & \best{\num{sup.ft.v3char.real.kall.dir}} & \best{\num{sup.ft.v3char.real.kall.upd3}} & \best{\num{sup.ft.v3char.char.k2.dir}} & \best{\num{sup.ft.v3char.char.k2.upd3}} & \best{\num{sup.ft.v3char.char.kall.dir}} & \best{\num{sup.ft.v3char.char.kall.upd3}} \\
\bottomrule
\end{tabular}
\end{table}

\Cref{tab:ftprod} starts from \oursDh, the same backbone without fine-tuning. Its last row adds 113 training cuts of the second production title (1{,}418 frames) to the training data of \oursFh, and this model is tested on \Prod alone. On \Prod, whose title is absent from both training sets, fine-tuning on PaintBucket-Character alone (\oursFh) raises the result after the refinement by \num{ft.studio.aoba.min}--\num{ft.studio.aoba.max} points under the four protocols, and the added cuts raise it by a further \num{ft.studio.pa.min}--\num{ft.studio.pa.max} points.

\begin{table}[h]
\centering
\footnotesize
\setlength{\tabcolsep}{4.5pt}
\caption{\textbf{Transfer to \Prod} (region accuracy, \%; dir.: direct matching by \cref{eq:baseline}, \plusref: after the refinement). \oursDh: the two frozen views of DINOv3 ViT-L/16. \oursFh (DINOv3): the recipe of \cref{sec:ft}, trained on PaintBucket-Character only, as in the paper, or with the 113 cuts of the second production title (1{,}418 frames) added. \Prod comes from a title absent from both training sets. Best per column in bold.}
\label{tab:ftprod}
\begin{tabular}{@{}l cc cc cc cc@{}}
\toprule
 & \multicolumn{2}{c}{\Kone} & \multicolumn{2}{c}{\Ktwo} & \multicolumn{2}{c}{\Kall} & \multicolumn{2}{c}{\Adj} \\
\cmidrule(lr){2-3}\cmidrule(lr){4-5}\cmidrule(lr){6-7}\cmidrule(l){8-9}
Training data & dir. & \plusref & dir. & \plusref & dir. & \plusref & dir. & \plusref \\
\midrule
None (\oursDh) & \num{prod.k1.none.D} & \num{prod.k1.none.F} & \num{prod.k2.none.D} & \num{prod.k2.none.F} & \num{prod.kall.none.D} & \num{prod.kall.none.F} & \num{prod.adj.none.D} & \num{prod.adj.none.F} \\
PaintBucket-Character only (\oursFh) & \num{prod.k1.none.T} & \num{prod.k1.none.TF3} & \num{prod.k2.none.T} & \num{prod.k2.none.TF3} & \num{prod.kall.none.T} & \num{prod.kall.none.TF3} & \num{prod.adj.none.T} & \num{prod.adj.none.TF3} \\
+ second production title & \best{\num{prod.k1.none.Tmix}} & \best{\num{prod.k1.none.TF3mix}} & \best{\num{prod.k2.none.Tmix}} & \best{\num{prod.k2.none.TF3mix}} & \best{\num{prod.kall.none.Tmix}} & \best{\num{prod.kall.none.TF3mix}} & \best{\num{prod.adj.none.Tmix}} & \best{\num{prod.adj.none.TF3mix}} \\
\bottomrule
\end{tabular}
\end{table}

\section{Qualitative figures}\label{sup:qual}
\paragraph{Drawing of the figures.}In the bottom row of \cref{fig:teaser}\ only the black lines are drawn: every pixel of a color line takes the color of the nearest region, in the keyframes and in the in-betweens alike.
In the result rows of \cref{fig:qual}\ only the black lines are drawn, as in \cref{fig:teaser}, so that red marks wrong regions only.

\begin{figure*}[p]
\centering
\credited{\creditPOT}{\includegraphics{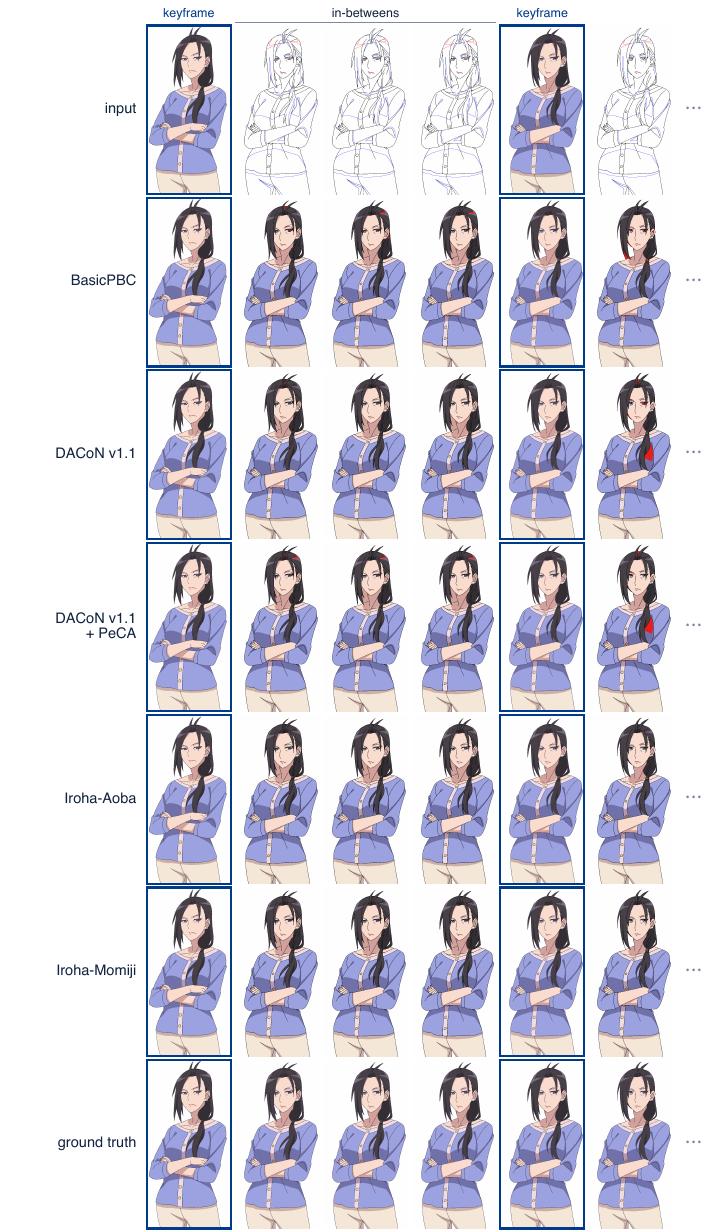}}
\caption{\textbf{Additional example 1 on \Prod} (\Kall), composed as in \cref{fig:qual}.
Columns: six consecutive frames of a cut, two reference keyframes (framed) and four in-betweens.
Rows: input, three baselines, \oursD, \oursF, and ground truth.
Miscolored regions are shown in red.}
\label{fig:qual-suppl}
\end{figure*}

\begin{figure*}[p]
\centering
\credited{\creditPOT}{\includegraphics{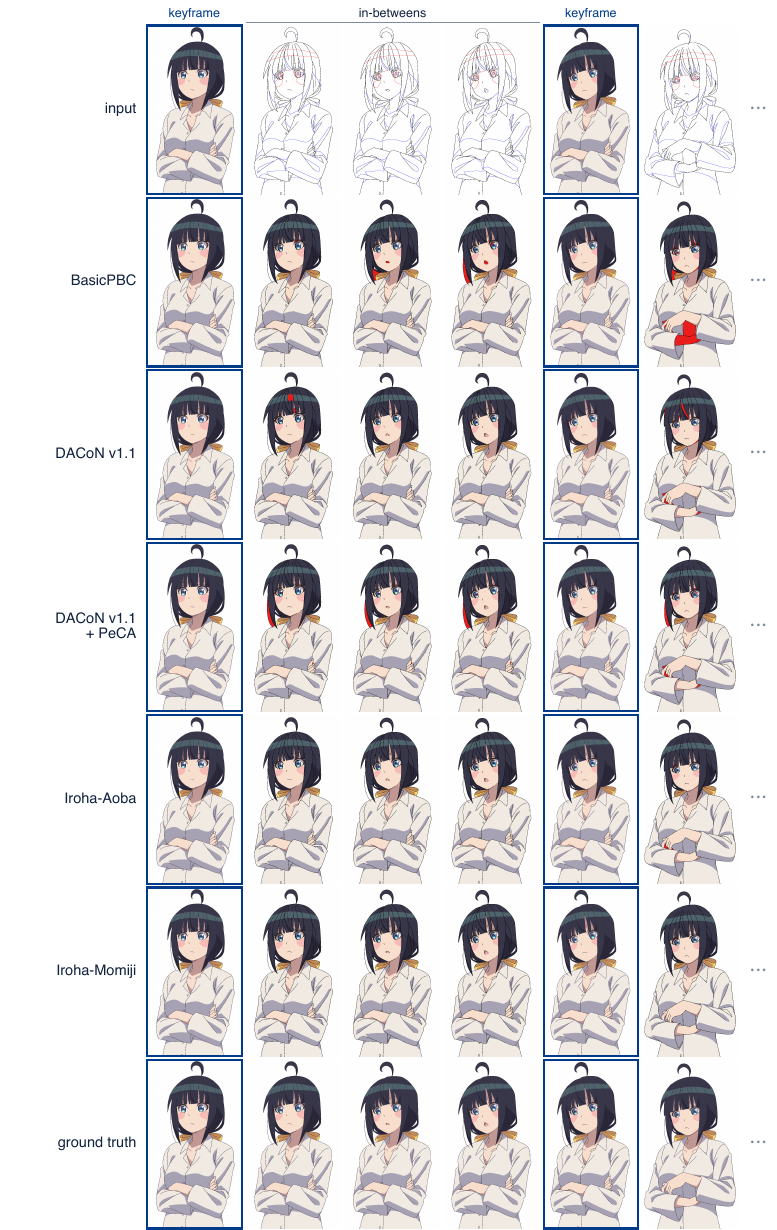}}
\caption{\textbf{Additional example 2 on \Prod} (\Kall), composed as in \cref{fig:qual}.
Columns: six consecutive frames of a cut, two reference keyframes (framed) and four in-betweens.
Rows: input, three baselines, \oursD, \oursF, and ground truth.
Miscolored regions are shown in red.}
\label{fig:qual-suppl-b}
\end{figure*}

\begin{figure*}[p]
\centering
\credited{\creditPOT}{\includegraphics{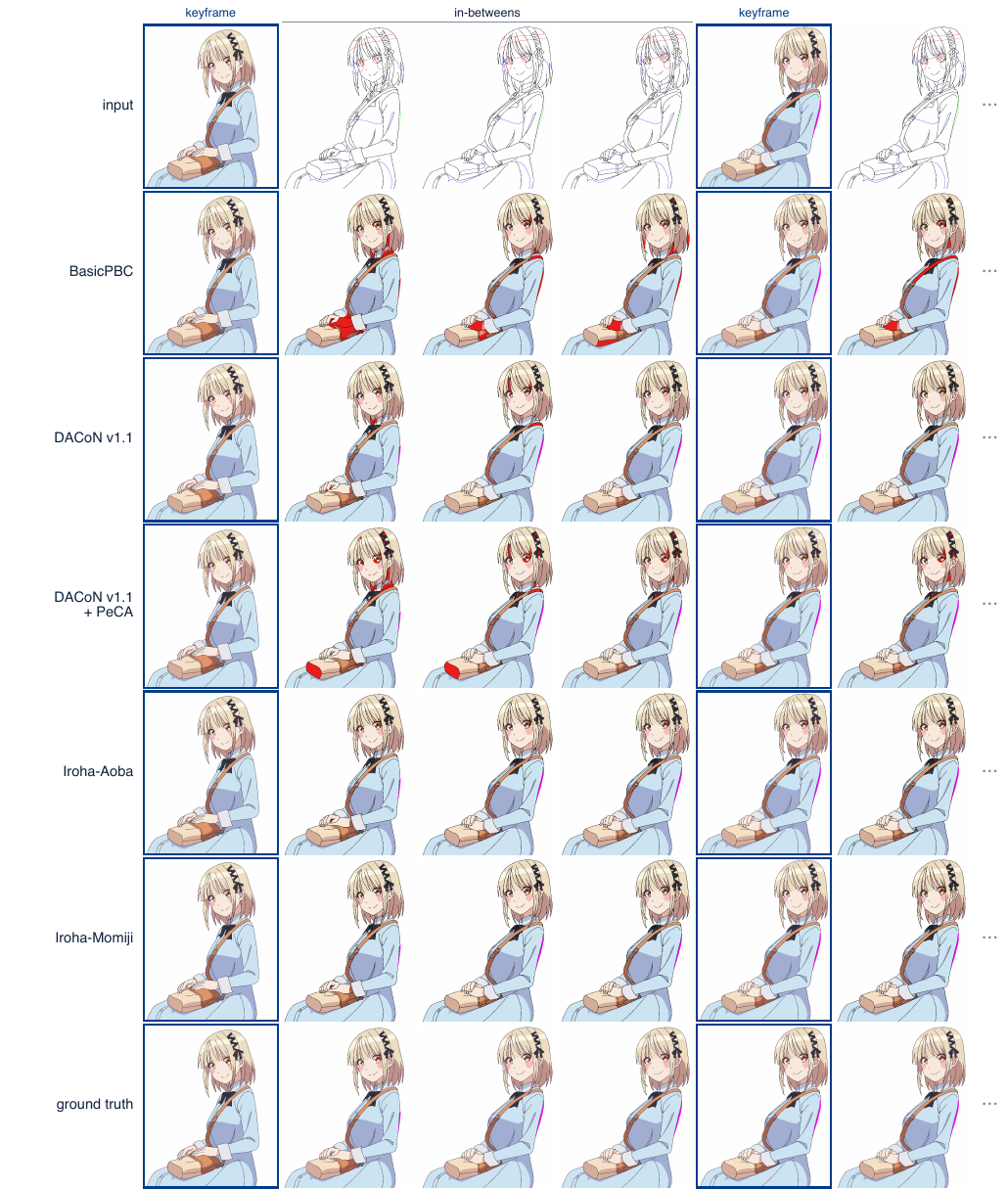}}
\caption{\textbf{Additional example 3 on \Prod} (\Kall), composed as in \cref{fig:qual}.
Columns: six consecutive frames of a cut, two reference keyframes (framed) and four in-betweens.
Rows: input, three baselines, \oursD, \oursF, and ground truth.
Miscolored regions are shown in red.}
\label{fig:qual-more-a}
\end{figure*}

\begin{figure*}[p]
\centering
\credited{\creditPOT}{\includegraphics{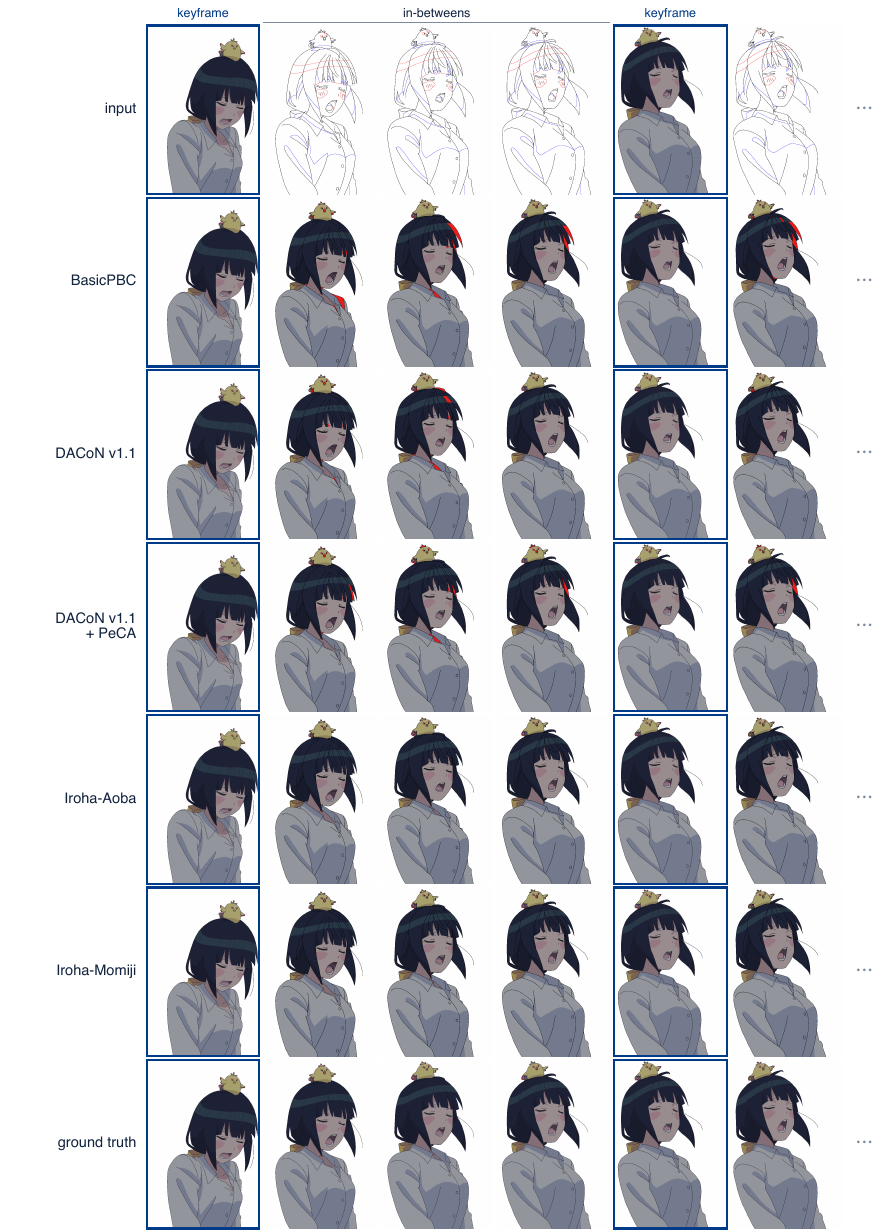}}
\caption{\textbf{Additional example 4 on \Prod} (\Kall), composed as in \cref{fig:qual}.
Columns: six consecutive frames of a cut, two reference keyframes (framed) and four in-betweens.
Rows: input, three baselines, \oursD, \oursF, and ground truth.
Miscolored regions are shown in red.}
\label{fig:qual-more-d}
\end{figure*}

\begin{figure*}[p]
\centering
\credited{\creditPOT}{\includegraphics{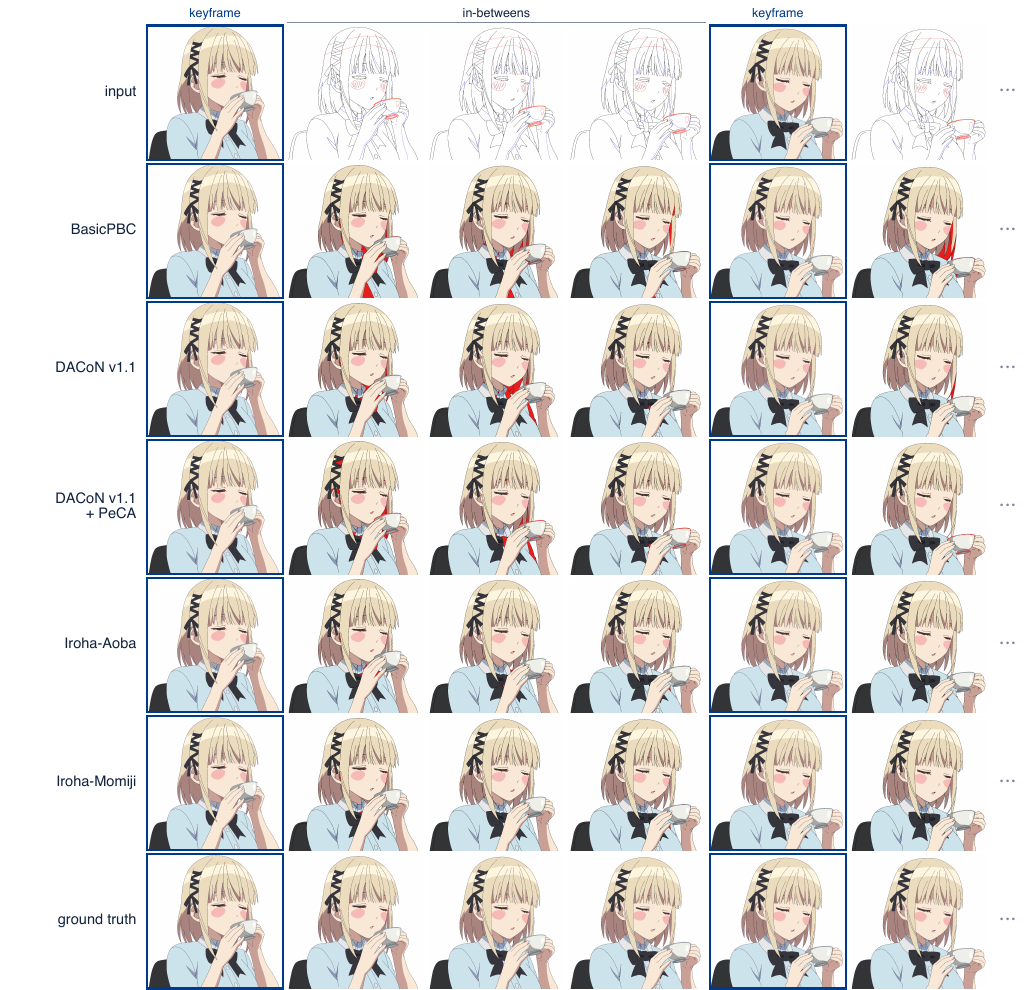}}
\caption{\textbf{Additional example 5 on \Prod} (\Kall), composed as in \cref{fig:qual}.
Columns: six consecutive frames of a cut, two reference keyframes (framed) and four in-betweens.
Rows: input, three baselines, \oursD, \oursF, and ground truth.
Miscolored regions are shown in red.}
\label{fig:qual-more-e}
\end{figure*}

\begin{figure*}[p]
\centering
\credited{\creditIST}{\includegraphics{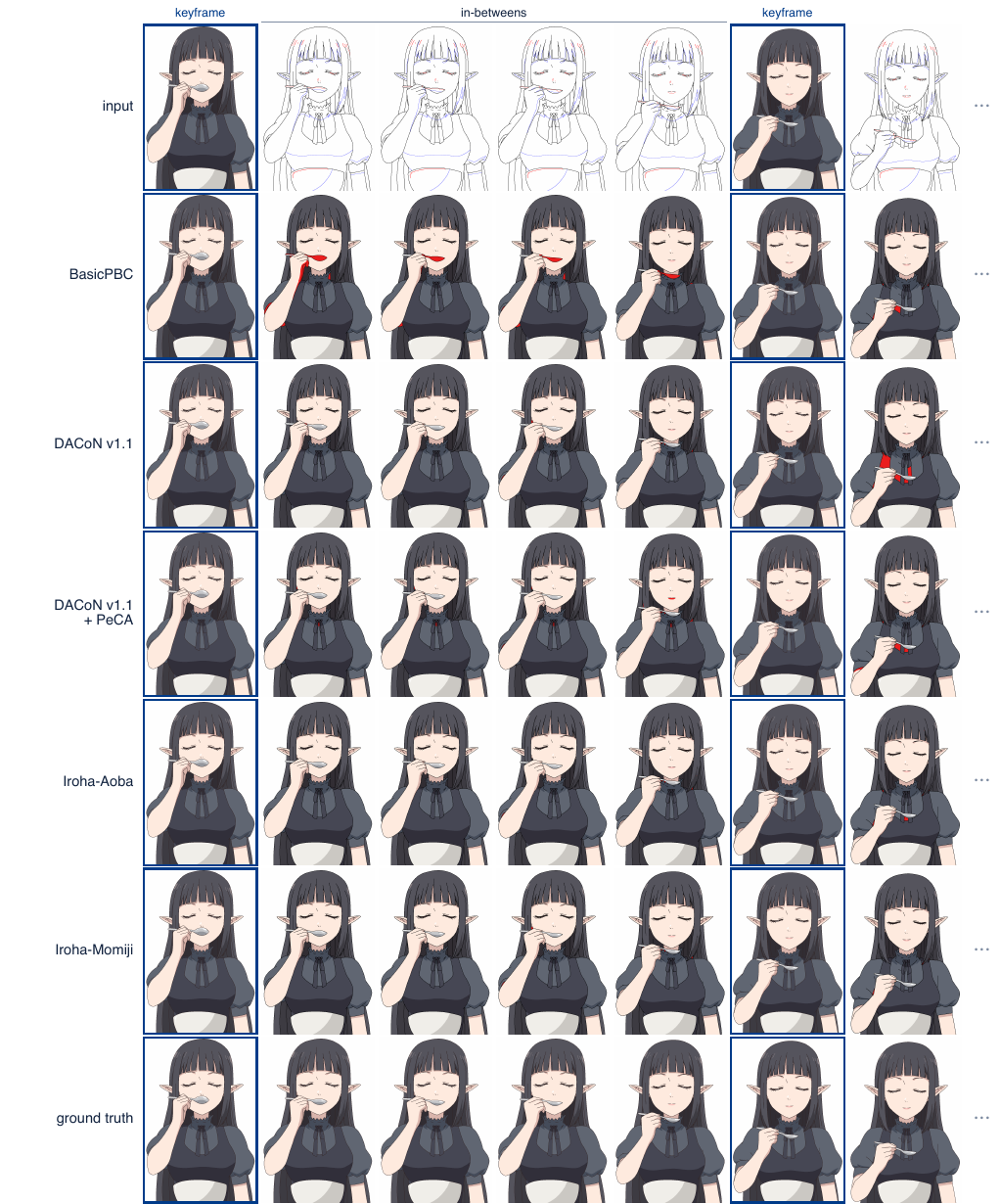}}   %
\caption{\textbf{An example on Production-2} (\Kall), composed as in \cref{fig:qual}.
Columns: seven consecutive frames of a cut, two reference keyframes (framed) and five in-betweens.
Rows: input, three baselines, \oursD, \oursF, and ground truth.
Miscolored regions are shown in red.}
\label{fig:qual-p2}
\end{figure*}

\begin{figure*}[p]
\centering
\credited{\creditIST}{\includegraphics{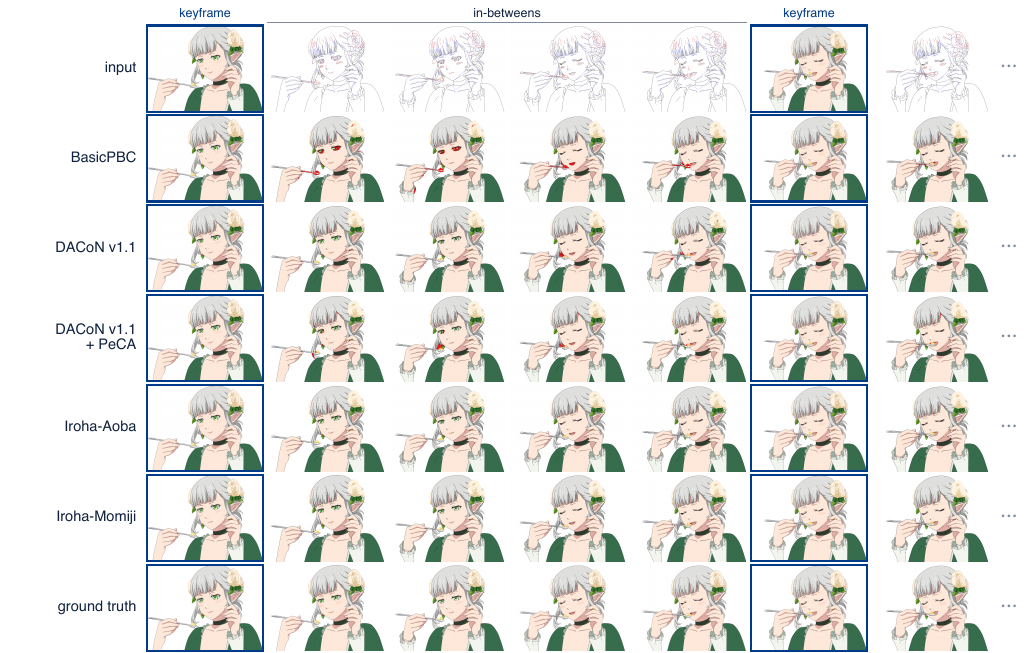}}   %
\caption{\textbf{A second example on Production-2} (\Kall), composed as in \cref{fig:qual}.
Columns: seven consecutive frames of a cut, two reference keyframes (framed) and five in-betweens.
Rows: input, three baselines, \oursD, \oursF, and ground truth.
Miscolored regions are shown in red.}
\label{fig:qual-p2b}
\end{figure*}

\Cref{fig:qual-suppl,fig:qual-suppl-b,fig:qual-more-a,fig:qual-more-d,fig:qual-more-e} show five more windows of \Prod, and \cref{fig:qual-p2,fig:qual-p2b} show two windows of Production-2 (\cref{sup:full}), all{} drawn as in \cref{fig:qual}.

\end{document}